%% file: main.tex
\documentclass{article} 

\input{preamble}

\title{Learn in Space: On-Policy Distillation via Spatial Divergence for Vision-Centric Reasoning}

\author{Yangfu Li$^{1,6}$, Yuqian Li$^{2}$, Yiming Cheng$^{2}$, Qiming Peng$^{6}$, Rui Huang$^{2,6}$, Fang Yu$^{1}$, \\ \bfseries Teng Li$^{3}$, Yuanhuiyi Lyu$^{3}$, Yuning Gong$^{6}$,  Yu Li$^{4}$, Ziyun Dai$^{5}$, Zihao Li$^{2}$, \\ \bfseries  Hongjian Zhan$^{1}$, Dajian Zhong$^{1}$, Yue Lu$^{1,}\thanks{Corresponding author.}$
\\
$^1$ECNU, $^2$THU, $^3$HKUST, $^4$PKU, $^5$FDU, $^6$Tencent Hy Team
}

\iclrfinalcopy 

\begin{document}

\maketitle

\begin{abstract}
Nearly identical image regions can be serialized into distinct coordinate token sequences. Typical on-policy distillation (OPD) formulations treat them as separate outcomes. When the teacher model spreads probability mass over visually equivalent serializations, a student grounding proposal can be heavily penalized even if it localizes the intended evidence. This mismatch limits OPD for vision-centric reasoning. In this paper, we introduce MixOPD, which uses spatial agreement to calibrate the token-level supervision. For each grounding proposal in a student rollout, MixOPD estimates a teacher-supported box distribution through \emph{Teacher-forced Constrained Search} and reweights the distillation loss on the grounding tokens by the \emph{Spatial Divergence} between the proposal and this distribution. Our analysis shows that this calibration attenuates local gradients on valid proposals while preserving supervision on localization errors. Plugged into both standard and entropy-aware OPD, MixOPD consistently improves grounding and visual reasoning across model families and scales. On TreeBench with Qwen3-VL-8B, it raises mIoU from $0.28$ to $0.46$ and accuracy from $50.0\%$ to $53.3\%$ over standard OPD. MixOPD also outperforms representative post-training baselines and recent alternatives, with favorable inference latency and stable training dynamics.
\end{abstract}

\input{sections/1_intro}
\input{sections/2_preliminary}
\input{sections/3_method}
\input{sections/4_exp}

\input{sections/5_conclusion}

\clearpage

\bibliography{mybib}
\bibliographystyle{iclr2027_conference}

\clearpage
\appendix

\input{sections/apps/app_intro}
\input{sections/apps/app_a/app_a}
\input{sections/apps/app_b/app_b}

\input{sections/apps/app_c/app_c}
\input{sections/apps/app_d/app_d}
\input{sections/apps/app_e/app_e}

\input{sections/apps/app_f/app_f}

\end{document}

%% file: preamble.tex
\usepackage{iclr2027_conference,times}

\input{math_commands.tex}

\usepackage{hyperref}
\usepackage{url}
\usepackage{tikz}
\usetikzlibrary{positioning,arrows.meta,fit,shapes.geometric}

\usepackage{amsmath,amssymb,mathtools,bm}
\usepackage{amsthm}
\usepackage{enumitem}
\usepackage{booktabs}
\usepackage{amsfonts}
\usepackage{nicefrac}
\usepackage{microtype}
\usepackage[table]{xcolor}
\usepackage{subcaption}
\usepackage{multirow}
\usepackage{pifont}
\usepackage{caption}
\usepackage{float}
\usepackage{wrapfig}
\usepackage{placeins}
\usepackage[most]{tcolorbox}
\usepackage{algorithm}
\usepackage{longtable}
\usepackage{etoolbox}

\definecolor{groundDigit}{HTML}{FF7E0D} 
\definecolor{groundSep}{HTML}{E7E6E6}   
\definecolor{groundTag}{HTML}{FFE699}   

\newcommand{\groundToken}[3]{%
  \tikz[baseline=(tok.base)]{%
    \node[fill=#1, text=black, rounded corners=1.3pt,
          inner sep=0pt, outer sep=0pt,
          minimum width=#2, minimum height=8pt,
          text height=4.6pt, text depth=1.1pt,
          font=\scriptsize\ttfamily] (tok) {#3};%
  }\kern0.7pt\relax}

\newcommand{\groundDigits}[1]{%
  \foreach \digit in {#1}{\groundToken{groundDigit!65}{8pt}{\digit}}}

\newcommand{\figTwoCoords}[1]{%
  \groundDigits{2,4,7}#1\groundDigits{3,0,5}#1%
  \groundDigits{3,7,6}#1\groundDigits{4,3,7}}

\hypersetup{
    colorlinks=true,
    linkcolor =[rgb]{0,0,0.6},
    citecolor =[rgb]{0,0,0.6},
    filecolor =[rgb]{0,0,0.6},
    urlcolor  =[rgb]{0,0,0.6}
}

\newcommand{\nev}{\neg e}

\newcommand{\eg}{\emph{e.g.}}
\newcommand{\ie}{\emph{i.e.}}

\newtheorem{theorem}{Theorem}[section]
\newtheorem{proposition}[theorem]{Proposition}
\newtheorem{lemma}[theorem]{Lemma}
\newtheorem{corollary}[theorem]{Corollary}
\newtheorem{definition}[theorem]{Definition}
\newtheorem{assumption}[theorem]{Assumption}
\newtheorem{remark}[theorem]{Remark}

\newenvironment{tightEq}[1][6pt]{%
  \begingroup
  \setlength{\abovedisplayskip}{#1}%
  \setlength{\belowdisplayskip}{#1}%
  \setlength{\abovedisplayshortskip}{#1}%
  \setlength{\belowdisplayshortskip}{#1}%
  \ignorespaces
}{%
  \endgroup\ignorespacesafterend
}

\definecolor{InsightPurple}{HTML}{E6D6F2}
\newtcolorbox{insightbox}{
  enhanced,
  breakable,
  colback=InsightPurple,
  colframe=black!70,
  boxrule=0.7pt,
  arc=2.2mm,
  left=5mm,right=5mm,top=4mm,bottom=4mm,
  title=\textbf{Takeaway},
  colbacktitle=black!85,
  coltitle=white,
  fonttitle=\bfseries\ttfamily\footnotesize,
  attach boxed title to top left={xshift=5mm,yshift=-2mm},
  boxed title style={
    boxrule=0pt,
    arc=1.2mm,
    left=2.2mm,right=2.2mm,top=1mm,bottom=1mm
  }
}

\usepackage{listings}
\definecolor{codeblue}{rgb}{0.25,0.5,0.5}
\lstdefinestyle{torchcode}{
  language=Python,
  backgroundcolor=\color{white},
  basicstyle=\fontsize{8pt}{9.2pt}\ttfamily\selectfont,
  commentstyle=\color{codeblue},
  keywordstyle=\relax,
  columns=fullflexible,
  breaklines=true,
  showstringspaces=false,
  escapeinside={(*@}{@*)},
  aboveskip=4pt,
  belowskip=0pt
}

\newcommand{\ovpanelhead}[1]{%
  \par\addvspace{11pt}%
  \noindent{\bfseries\scshape #1}\par\nobreak\vspace{4.5pt}\nobreak}
\newtcolorbox{ovpanel}{
  enhanced,
  breakable,
  colback=black!4,
  frame hidden,
  boxrule=0pt,
  arc=3pt,
  left=10pt,
  right=10pt,
  top=6pt,
  bottom=6pt,
  before skip=0pt,
  after skip=2pt
}

\newtcolorbox{systempromptbox}{
  enhanced,
  breakable,
  colback=gray!8,
  frame hidden,
  boxrule=0pt,
  arc=2.2mm,
  left=5mm,
  right=5mm,
  top=4mm,
  bottom=4mm
}

%% file: math_commands.tex
\usepackage{amsmath,amsfonts,bm}

\def\eqref#1{equation~\ref{#1}}
\def\Eqref#1{Equation~\ref{#1}}

\def\1{\bm{1}}

\DeclareMathAlphabet{\mathsfit}{\encodingdefault}{\sfdefault}{m}{sl}
\SetMathAlphabet{\mathsfit}{bold}{\encodingdefault}{\sfdefault}{bx}{n}



%% file: sections/1_intro.tex
\begin{figure*}[h]
	\centering
	\includegraphics[width=1\linewidth]{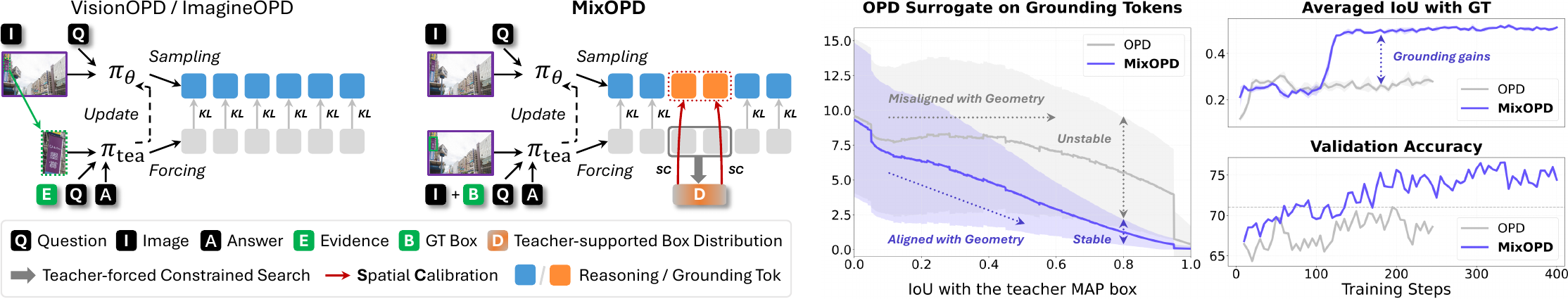}
	\caption{MixOPD brings explicit spatial credit assignment to OPD-based vision-centric reasoning. 
    \emph{Left:} Existing methods distill evidence-aware reasoning from a teacher $\pi_{\rm tea}$ conditioned on a zoomed-in view into the student policy $\pi_{\theta}$ via token-level divergence, whereas MixOPD interleaves explicit grounding with reasoning, uses \emph{Teacher-forced Constrained Search} to construct a teacher-supported box distribution for each student grounding proposal, and calibrates the local surrogate at coordinate-bearing positions using the \emph{Spatial Divergence} between the proposal and this distribution. \emph{Right:} Unlike standard OPD, spatial calibration aligns the grounding-token surrogate with geometry: as student--teacher spatial agreement improves, its mean decreases smoothly and monotonically while its variance contracts, translating into higher grounding precision and validation accuracy.
    }
	\label{fig:1}
\end{figure*}

\vspace{-2mm}
\section{Introduction}
\vspace{-2mm}
Large Vision-Language Models (LVLMs) achieve remarkable performance across diverse visual tasks~\cite{bai2511qwen3,bai2025qwen25vl,liu2024llavanext}; however, they still face challenges with interpretability and hallucination, particularly in complex scenarios, \eg, fine-grained visual understanding. 
To address these challenges, prior works~\cite{wang2025traceable,wang2025vgr,liu2025visual,li2026perceptual} rely on reinforcement learning, \eg, GRPO~\cite{guo2025deepseekr1}, to train LVLMs to predict evidence coordinates as visual anchors for grounding intermediate thoughts. However, most of these methods suffer from sparse sequence-level rewards, restricting data utilization and optimization efficiency. 

\vspace{-0.5mm}
Recent advances, \eg, VisionOPD~\cite{yuan2026vision} and ImagineOPD~\cite{cai2026thinking}, adopt On-Policy Distillation (OPD)~\cite{lu2025onpolicydistillation} to provide fine-grained supervision for visual reasoning in LVLMs. They use the detached reverse-KL signal from a fixed privileged teacher $\pi_{\rm tea}$ as a \emph{token-level} advantage within a PPO-clipped surrogate, efficiently transferring evidence-aware reasoning into the student policy $\pi_\theta$, as shown in Figure~\ref{fig:1} (\emph{left}). Despite these advances, they leave evidence selection implicit: the student may improve the distributional agreement by exploiting shortcuts or distractors rather than learning the intended grounding behavior, leading to weak visual credit assignment.

\vspace{-0.5mm}
A natural direction is to interleave explicit grounding with reasoning, thereby extending the dense supervision provided by OPD to both. However, this strategy faces a fundamental mismatch: typical OPD provides \emph{token-wise} supervision at coordinate-bearing positions, whereas grounding quality is determined jointly by \emph{span-level} geometry. Intuitively, the same visual evidence may admit many spatially equivalent yet numerically distinct realizations. When the teacher spreads probability mass across these valid realizations, OPD's token-level advantages become serialization-sensitive rather than geometry-aligned: a geometrically better proposal need not receive a higher aggregate advantage, while proposals of comparable geometric quality can receive markedly different advantages.

\vspace{-0.5mm}
To address this mismatch, we present MixOPD, a spatially aware OPD framework built on \emph{span-to-token} calibration. For each well-formed grounding proposal, MixOPD first estimates a teacher-supported box distribution via \emph{Teacher-forced Constrained Search}, and then measures the geometric discrepancy between the proposal and this distribution with \emph{Spatial Divergence}. The resulting span-level coefficient is broadcast to all coordinate-bearing positions in the span to reweight the full local surrogate. 
Empirically, this calibration aligns the grounding-token surrogate with proposal geometry, yielding higher grounding precision and validation accuracy, as illustrated in Figure~\ref{fig:1} (\emph{right}). The same construction applies to different OPD formulations, including standard OPD and entropy-aware OPD (EOPD), and admits a direct theoretical guarantee (Theorem~\ref{thm:1}).

\vspace{-0.5mm}
By introducing spatial calibration into the joint optimization of grounding and reasoning, MixOPD achieves state-of-the-art performance across diverse visual tasks. On fine-grained benchmarks such as V$^*$ Bench~\cite{wu2024vstar} and HR-Bench~\cite{wang2025hrbench}, it outperforms the base models by $3.6$--$14.9$ percentage points at both scales (4B / 8B), and further demonstrates strong out-of-distribution generalization to general-purpose VQA benchmarks, including MME-RealWorld-CN/EN~\cite{zhang2025mme}, MMStar~\cite{chen2024we}, and CV-Bench~\cite{tong2024cambrian}. These gains remain consistent and substantial under both standard OPD~\cite{lu2025onpolicydistillation} and EOPD~\cite{jin2026entropy} formulations and are accompanied by more stable training dynamics.

%% file: sections/2_preliminary.tex
\vspace{-2mm}
\section{Background}
\vspace{-2mm}

\subsection{Related Work}
\vspace{-1.5mm}

\textbf{Vision-centric reasoning} (\emph{a.k.a.} o1-style thinking with images) seeks to improve the capabilities and reliability of LVLMs in VQA by incorporating explicit evidence localization as visual anchors into the reasoning process. Specifically, DeepEyes series~\cite{zheng2025deepeyes,hong2025deepeyesv2} and Thyme~\cite{zhang2025thyme} explore evidence localization through sandboxed tool use and code execution, respectively. Another line of work~\cite{wang2025traceable,liu2025visual,shen2025vlm,li2026perceptual,luo2025gui} treats self-generated evidence coordinates as intermediate visual thoughts and optimizes policies by enforcing geometric consistency between predicted coordinates and spatial priors. More recent studies~\cite{luthinking,zhang2026thinking} further establish visual grounding as a primitive for vision-centric reasoning. Despite these advances, existing methods largely rely on sparse rewards that separately measure grounding precision and reasoning correctness. Such a paradigm provides limited credit for whether a particular grounding behavior actually supports the following reasoning. To address this, MixOPD provides interdependent token-level supervision at both grounding and reasoning positions, thereby delivering more effective joint optimization.

\vspace{-0.5mm}
\textbf{On-policy distillation} (OPD)~\cite{agarwal2024policy,lu2025onpolicydistillation} has emerged as an effective post-training paradigm for LLMs, combining on-policy rollouts with dense token-level supervision. Prior work advances OPD along several dimensions. REOPOLD~\cite{ko2026scaling}, BRTS~\cite{zhang2026policy}, and EDGE-OPD~\cite{lazaridis2026edge} refine supervision through relaxed imitation, best-of-$N$ selection, and evidence-guided masking, respectively. OPSD~\cite{zhao2026self} removes the dependency on an external teacher through privileged-context self-distillation, while EOPD~\cite{jin2026entropy} introduces entropy-aware divergence selection for more robust optimization at token positions with multimodal supervision. VisionOPD~\cite{yuan2026vision} and ImagineOPD~\cite{cai2026thinking} instantiate OPSD in the visual domain, using zoomed-in evidence as privileged context to internalize evidence-aware reasoning. These methods improve how visual evidence informs reasoning but do not explicitly supervise evidence localization. IoU-PD~\cite{zhu2026ioupd} introduces GT-based geometric weighting for visual grounding. However, in vision-centric reasoning, intermediate evidence regions can vary across valid reasoning trajectories, making spatial supervision difficult to specify. MixOPD instead derives a spatial supervision proxy from teacher-forced predictions to calibrate distillation on intermediate grounding proposals, improving interpretability and reasoning performance.

\begin{figure*}[t]
	\centering
	\includegraphics[width=1\linewidth]{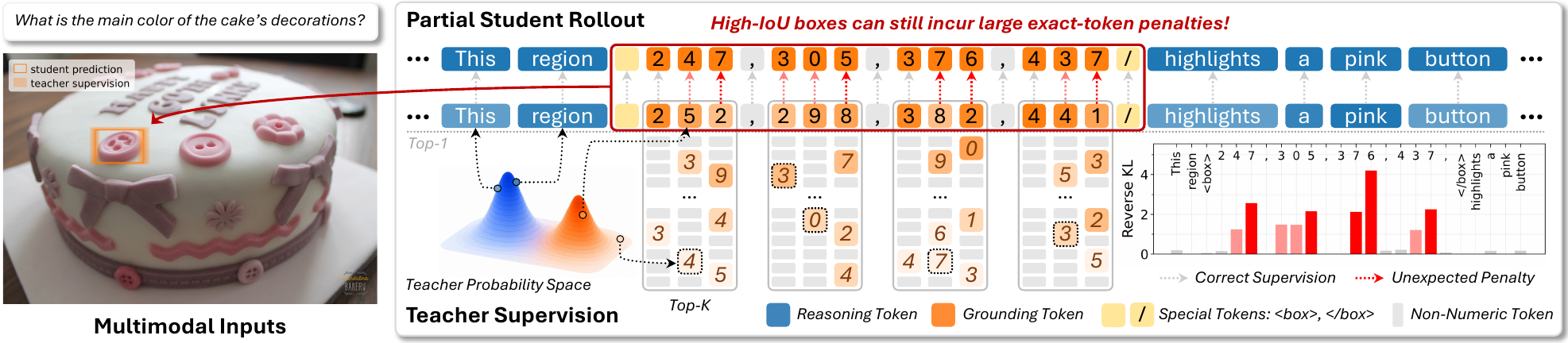}
	\caption{Illustration of token-level KL limitation in vision-centric reasoning. The teacher distributes probability mass across spatially neighboring serializations rather than concentrating it on the student’s exact grounding span, imposing spurious per-token penalties on spatially valid grounding behaviors.}
	\label{fig:2}
    \vspace{-2mm}
\end{figure*}

\vspace{-1mm}
\subsection{Preliminary}
\label{sec:2.2}
\vspace{-1mm}

On-policy distillation (OPD)~\cite{agarwal2024policy} trains a student on its own rollouts using dense teacher signals. For \(\mathbf q\sim\mathcal Q\), set \(\pi_{\theta_{\rm old}}=\operatorname{sg}(\pi_\theta)\), sample \(\mathbf x=(x_1,\ldots,x_T)\sim\pi_{\theta_{\rm old}}(\cdot\mid\mathbf q)\), and define the student context \(\mathbf c_t=(\mathbf q,\mathbf x_{<t})\) and privileged teacher context \(\widetilde{\mathbf c}_t\). Standard OPD~\cite{lu2025onpolicydistillation} uses the detached sampled reverse-KL signal as a token-level advantage:
\begin{tightEq}
\[
\textstyle
\widehat A_t
=
\operatorname{sg}\!\left[
\operatorname{clip}\!\left(
\log\frac{\pi_{\rm tea}(x_t\mid\widetilde{\mathbf c}_t)}
{\pi_{\theta_{\rm old}}(x_t\mid\mathbf c_t)},-C_A,C_A
\right)\right],
\qquad
\varrho_t(\theta)
=
\frac{\pi_\theta(x_t\mid\mathbf c_t)}
{\pi_{\theta_{\rm old}}(x_t\mid\mathbf c_t)}.
\]
\end{tightEq}
For a minibatch \(\mathcal M\) with token mask \(m_t\), it
minimizes the globally token-averaged PPO surrogate
\begin{tightEq}
\begin{equation}
\label{equ:1}
\textstyle
\mathcal L_{\rm OPD}(\theta)
\!=\!
\mathbb E_{\mathcal M}
\left[
\frac{
\sum_{\mathcal M}m_t\ell_t^{\rm OPD}(\theta)
}{
\sum_{\mathcal M}m_t
}
\right]\!,
\
\
\ell_t^{\rm OPD}
\!=\!
\max\!\left\{
-\varrho_t\widehat A_t,\,
-\operatorname{clip}
(\varrho_t,1\mbox{-}\epsilon_{\rm clip},1\mbox{+}\epsilon_{\rm clip})
\widehat A_t
\right\}\!.
\end{equation}
\end{tightEq}
Here \(C_A>0\) and \(\epsilon_{\rm clip}\in(0,1)\) are the sampled-log-ratio and PPO clipping radii. At \(\theta=\theta_{\rm old}\), when the former is inactive on the rollout-policy support, the expected semi-gradient matches reverse KL. 
\begin{definition}[Reverse and Forward KL Divergence]
\label{def:1}
For \(p_t=\pi_\theta(\cdot\mid\mathbf c_t)\) and \(q_t=\pi_{\rm tea}(\cdot\mid\widetilde{\mathbf c}_t)\),
\begin{tightEq}
\[
\textstyle
\mathcal D_{\rm RKL}(p_t,q_t)
=
\mathbb E_{x\sim p_t}
\!\left[
\log\frac{p_t(x)}{q_t(x)}
\right],
\qquad
\mathcal D_{\rm FKL}(q_t,p_t)
=
\mathbb E_{x\sim q_t}
\!\left[
\log\frac{q_t(x)}{p_t(x)}
\right].
\]
\end{tightEq}
\end{definition}
\vspace{-2mm}
\begin{remark}
The two KL directions induce distinct learning dynamics. Reverse KL penalizes student probability mass assigned to low-probability regions of the teacher and therefore favors its dominant modes; forward KL penalizes missing teacher-supported modes and encourages broader coverage.
\end{remark}
\vspace{-2mm}
EOPD~\cite{jin2026entropy} retains \(\ell_t^{\rm OPD}\) and adds forward KL at high-entropy teacher positions. With \(g_t=\mathbf1[H(q_t)>\eta_H]\) and \(\bar q_t^{\,L}\) denoting \(q_t\) renormalized over its Top-\(L\) support, define
\(
S_t^{(\lambda_{\rm F})}(\theta)
=
\ell_t^{\rm OPD}(\theta)
+
\lambda_{\rm F}g_t
\mathcal D_{\rm FKL}(\bar q_t^{\,L},p_t).
\)
Here, \(\lambda_{\rm F}\!=\!0\) recovers standard OPD, whereas \(\lambda_{\rm F}\!>\!0\) yields EOPD.

\textbf{Notation.}
Let \(\mathcal B\) be the finite space of quantized positive-area boxes
in the normalized image plane. A deterministic mapping serializes
each \(b\in\mathcal B\) into a span \(\mathcal{T}(b)\), with a coordinate-decision trace \(\tau(b)\). Consider a trajectory \(\mathbf x\) containing \(J\)
well-formed grounding spans \(\{\mathcal{T}(b_j)\}_{j=1}^{J}\). For span \(j\), let \(a_j\) be the index of its beginning tag, \(\mathbf c_{a_j}\) be the context, and \(\mathcal I(b_j)\) be the positions occupied by
\(\tau(b_j)\) in \(\mathbf x\).

\par\nobreak\vspace{2pt}
\input{table/tab_notation}

%% file: table/tab_notation.tex
\begingroup
  \footnotesize
  \noindent
  \begin{tabular*}{\linewidth}{@{\extracolsep{\fill}}lll@{}}
    \toprule
    \textbf{Notation} & \textbf{Meaning} & \textbf{Example from Figure~\ref{fig:2}} \\
    \midrule
    \(b_j\)
    & Quantized box coordinates
    & \((247,305,376,437)\) \\
    \(\mathcal{T}( b_j)\)
    & Full grounding span
    & \groundToken{groundTag}{21pt}{<box>}%
    \figTwoCoords{\groundToken{groundSep}{8pt}{,}}%
    \groundToken{groundTag}{25pt}{</box>} \\
    \(\tau(b_j)\)
    & Coordinate tokens in generation order
    & \figTwoCoords{\kern1.3pt} \\
    \(\mathcal I(b_j)\)
    & Positions of the coordinate tokens in \(\mathbf x\)
    & \(a_j+\{1,2,3,5,6,7,9,10,11,13,14,15\}\) \\
    \bottomrule
  \end{tabular*}\par
\endgroup%

%% file: sections/3_method.tex
\begin{figure*}[t]
    \centering
    \includegraphics[width=\linewidth]{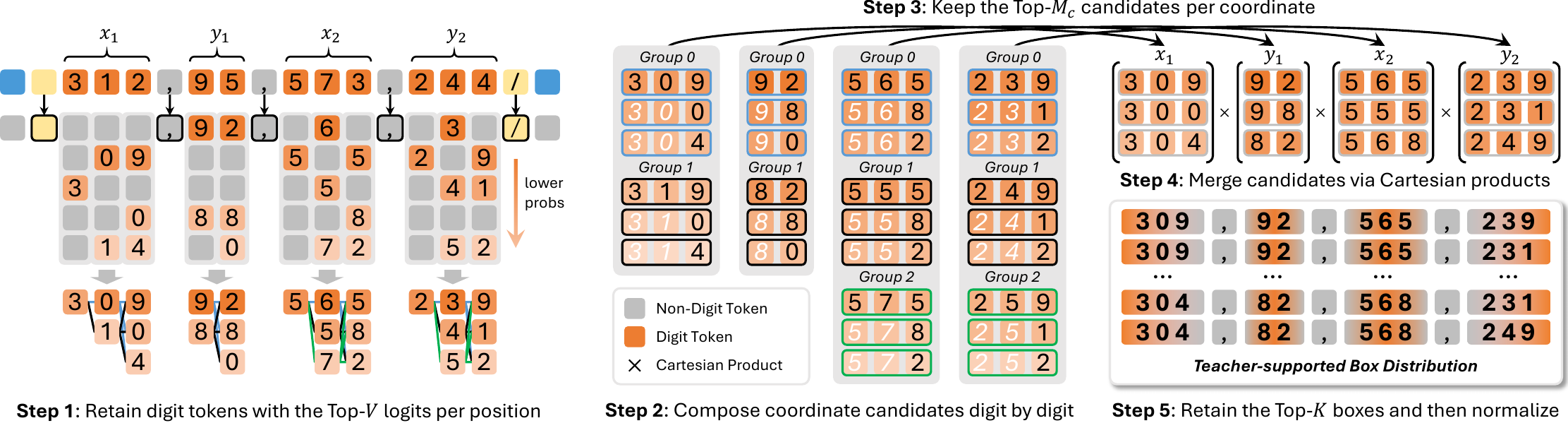}
    \caption{Overall pipeline of the proposed teacher-forced constrained search (detailed in Algorithm~\ref{alg:app1}). The Top-\(M_c\) and Top-\(K\) selections in Steps 3 and 5 rank coordinate candidates and boxes by their \emph{factorized scores}, computed by summing the cached \emph{log-probabilities} of their constituent digits.}
    \label{fig:3}
    \vspace{-2mm}
\end{figure*}

\vspace{-0.5mm}
\section{Methodology}
\vspace{-0.5mm}

\vspace{-1.mm}
\subsection{Limitations of On-Policy Distillation in Vision-Centric Reasoning}
\vspace{-1.mm}
\label{sec:3.1}

Within a grounding span, OPD applies a separate KL term to each coordinate token, but the span validity is determined by all of them jointly. This mismatch leads OPD to treat visually equivalent spans as separate outcomes. As a result, a student grounding proposal can receive a spurious penalty even when it localizes the same evidence as the teacher, as shown in Figure~\ref{fig:2}. To formalize this, we first lift token probabilities to whole boxes (Def.~\ref{def:2}), then divide boxes by their validity (Def.~\ref{def:3}), and finally isolate the term in the KL divergence that penalizes spatially equivalent spans (Prop.~\ref{prop:1}).

\begin{definition}[Box-Level Probability]
\label{def:2}
Fix a grounding span with context \(\mathbf c\), and consider all boxes the policy $\pi_u$ could predict there. 
To score a candidate \(b\!\in\!\mathcal B\), we take the full-vocabulary next-token distribution \(K_{u,\ell}^{\mathbf c}\) of \(\pi_u\) at the \(\ell\)-th digit of
\(\tau(b)\); candidates whose coordinates do not match the digit counts of the span receive zero probability. 
We write \(\bot\) for any span that does not parse into a box \(b\!\in\!\mathcal B\). The per-digit distributions give a law \(P_u^{\mathcal I}\) on the outcome space \(\Omega_{\mathbf c}=\tau(\mathcal B)\cup\{\bot\}\):
\begin{tightEq}
\[
\textstyle
P_u^{\mathcal I}(\tau(b)\mid\mathbf c)
=
\prod_{\ell=1}^{|\tau(b)|}
K_{u,\ell}^{\mathbf c}
(\tau(b)_\ell\mid\tau(b)_{<\ell}),
\qquad
P_u^{\mathcal I}(\bot\mid\mathbf c)
=
1-
\sum_{b\in\mathcal B}
P_u^{\mathcal I}(\tau(b)\mid\mathbf c).
\]
\end{tightEq}
The probability of a box is thus a product over its digit positions. For the realized \(b_j\), the student--teacher log-ratio of the box equals the sum of the per-token log-ratios over \(\mathcal I(b_j)\).
\end{definition}
\begin{definition}[Grounding Validity]
\label{def:3}
Fix \(\mathbf c\), let \(e(\mathbf c)\) be the targeted visual evidence, and define 
\[
\mathcal B_{\rm val}(\mathbf c)
=
\{b\in\mathcal B:
b\text{ visually grounds }e(\mathbf c)\}
\quad \textrm{and}\quad
\mathcal B_{\rm inv}(\mathbf c)
=
\mathcal B\setminus\mathcal B_{\rm val}(\mathbf c).
\]
Suppose
\(
\mathcal B_{\rm val}(\mathbf c) \ne\varnothing.
\)
To separate grounding validity from the choice of exact coordinates, we
collapse \(\Omega_{\mathbf c}\) into two outcomes:
\(
\kappa_{\mathbf c}:
\Omega_{\mathbf c}\to
\mathcal Z(\mathbf c)
=
\{e(\mathbf c),\nev(\mathbf c)\}
\)
maps \(\tau(b)\) to \(e(\mathbf c)\) iff
\(b\in\mathcal B_{\rm val}(\mathbf c)\), and maps invalid traces and
\(\bot\) to \(\nev(\mathbf c)\). Pushing \(P_u^{\mathcal I}\) through
\(\kappa_{\mathbf c}\) gives
\[
\textstyle
P_u^{\mathcal Z}(e\mid\mathbf c)
=
\sum_{b\in\mathcal B_{\rm val}(\mathbf c)}
P_u^{\mathcal I}(\tau(b)\mid\mathbf c),
\qquad
P_u^{\mathcal Z}(\nev\mid\mathbf c)
=
1-P_u^{\mathcal Z}(e\mid\mathbf c).
\]
\end{definition}
\vspace{-2mm}
Applying the KL chain rule to the partition induced by \(\kappa_{\mathbf c}\) gives the following proposition.
\begin{proposition}[Validity–Serialization Decomposition]
\label{prop:1}
For \(z\in\mathcal Z(\mathbf c)\) with
\(P_u^{\mathcal Z}(z\mid\mathbf c)>0\), define
\(
P_u^{\mathcal I}(s\mid z,\mathbf c)
=
P_u^{\mathcal I}(s\mid\mathbf c)
/
P_u^{\mathcal Z}(z\mid\mathbf c),
\)
where
\(
\kappa_{\mathbf c}(s)=z.
\)
For \(P_u^{\mathcal I}\!\ll\! P_v^{\mathcal I}\), we suppress \(\mathbf c\) and have
\[
D_{\rm KL}
(P_u^{\mathcal I}\|P_v^{\mathcal I})
\!=\!
D_{\rm KL}
(P_u^{\mathcal Z}\|P_v^{\mathcal Z})
+
\mathbb E_{z\sim P_u^{\mathcal Z}}
\!\left[
D_{\rm KL}\!\left(
P_u^{\mathcal I}(\cdot\mid z)
\middle\|
P_v^{\mathcal I}(\cdot\mid z)
\right)
\right].
\]
\end{proposition}
\begin{remark}
The first term measures disagreement in grounding validity, while the second captures residual disagreement among exact coordinate serializations once grounding validity $z$ is fixed. This reveals that coordinate-level matching used in OPD can even penalize spatially equivalent behavior.
\end{remark}
\vspace{-4.5mm}
\begin{proof}
This result follows from Prop.~\ref{prop:app1}; supporting empirical evidence is presented in~\S\ref{app:A1}.
\end{proof}

\begin{figure*}[t]
	\centering
	\includegraphics[width=1\linewidth]{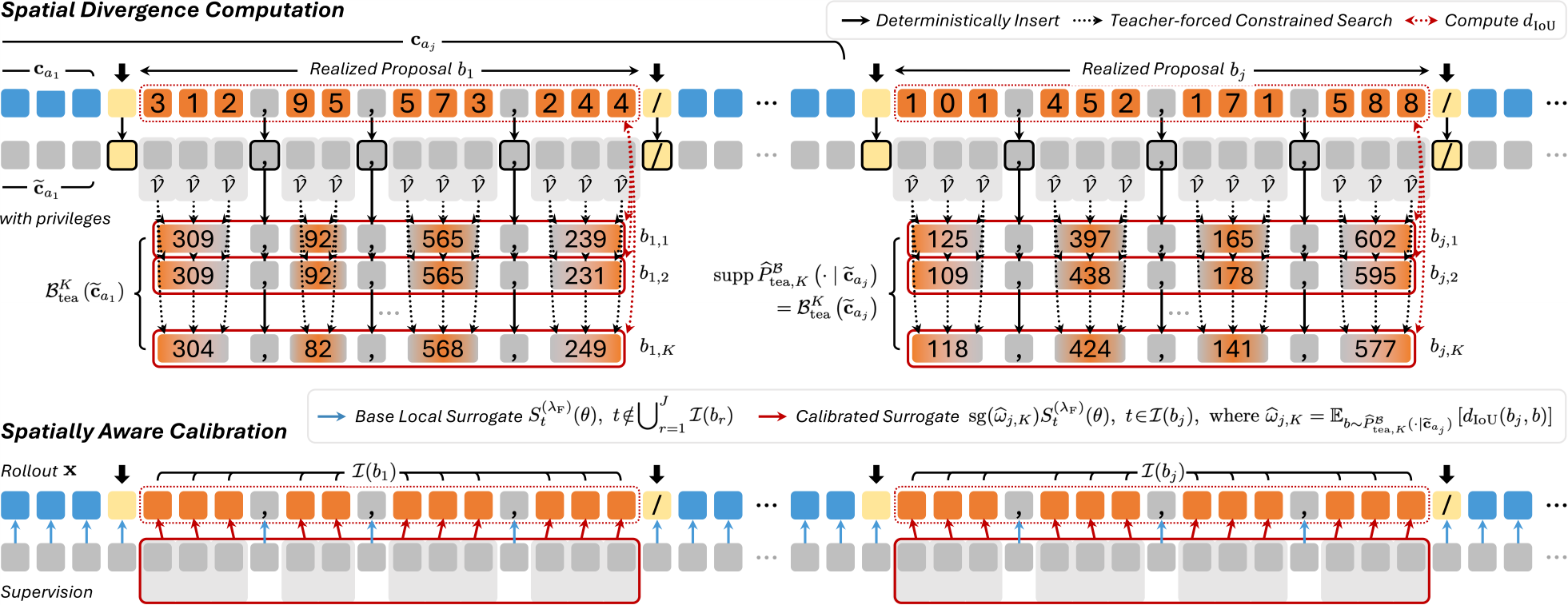}
	\caption{MixOPD estimates the spatial supervision for each proposal via a \emph{Teacher-forced Constrained Search}, then calibrates the implemented local surrogate \(S_t^{(\lambda_{\rm F})}\) at coordinate-bearing positions via their \emph{Spatial Divergence}. Here, \(\widehat{\mathcal V}\!\subseteq\!\mathcal V\) denotes the set of tokens corresponding to the Top-\(V\) logits.}
	\label{fig:4}
    \vspace{-2.mm}
\end{figure*}

\vspace{-2.mm}
\subsection{Calibration with Spatial Divergence}
\label{sec:3.2}
\vspace{-1.mm}

Proposition~\ref{prop:1} suggests a natural solution: modulating the token-level supervision on each grounding proposal by its geometry. However, the span-aligned valid set \(\mathcal B_{\rm val}(\mathbf c_{a_j})\) is unavailable on-policy: a span may focus on indirect evidence outside the annotations, and multiple annotations leave its correspondence ambiguous. The key idea of MixOPD is to replace the annotations with the teacher-supported box distribution
\(P_{\rm tea}^{\mathcal B}(b\mid\widetilde{\mathbf c}_{a_j})
\propto P_{\rm tea}^{\mathcal I}(\tau(b)\mid\widetilde{\mathbf c}_{a_j})\)
as the spatial supervision for each proposal. 
We estimate it by teacher-forced constrained search, measure the geometric discrepancy between each proposal and this distribution with a Spatial Divergence, and use this discrepancy to calibrate the local surrogate at the proposal's coordinate-bearing positions.

\textbf{Teacher-forced Constrained Search.}
Since enumerating the support of \(P_{\rm tea}^{\mathcal B}(\cdot\mid\widetilde{\mathbf c}_{a_j})\) is intractable, an intuitive alternative is to consider a small subset of it with the highest scores. This subset can be directly found by constrained \emph{beam search}; however, it requires expensive candidate-conditioned sequential decoding for every grounding span. Teacher-forced constrained search instead operates on the position-wise scores cached in a single teacher-forcing pass, as shown in Fig.~\ref{fig:3}. For a grounding span $\mathcal{T}(b_j)$, it first retains the digit tokens within the Top-$V$ logits at each position. Then, it extends each coordinate digit by digit and keeps the Top-$M_c$ partial values after each extension. The four coordinate lists are then merged in two stages: $(x_1,x_2)$ and $(y_1,y_2)$ are first paired along each axis with $x_2-x_1,\,y_2-y_1\!\geq\!s_{\rm min}$, and the resulting pairs are combined into boxes via Cartesian products, yielding at most $K$ admissible boxes $\mathcal{B}_{\mathrm{tea}}^{K}(\widetilde{\mathbf{c}}_{a_j})$, each with a factorized score $u_j(b)$. Finally, normalizing these scores over the retained boxes gives the practical teacher-supported box distribution:
\begin{tightEq}
\begin{equation}
\label{equ:2}
\textstyle
\widehat P_{{\rm tea},K}^{\mathcal B}
(b\mid\widetilde{\mathbf c}_{a_j})
=
\exp u_j(b)
/
\sum_{\widetilde b\in
\mathcal B_{\rm tea}^{K}
(\widetilde{\mathbf c}_{a_j})}
\exp u_j(\widetilde b)
,
\qquad
b\in
\mathcal B_{\rm tea}^{K}
(\widetilde{\mathbf c}_{a_j}).
\end{equation}
\end{tightEq}
Empirically, the proposed teacher-forced constrained search exhibits substantial end-to-end agreement with width-$128$ constrained beam search (\ie, $0.759$ Concordance Correlation Coefficient), while the measured span-wise computational overhead is reduced by more than three orders of magnitude (see~\S\ref{app:A2}). If the search fails, the tokens within this span are treated as ordinary reasoning tokens.

\textbf{Spatial Divergence.}
A reliable measure of the discrepancy between \(b_j\) and \(\widehat P_{{\rm tea},K}^{\mathcal B}(\cdot\mid\widetilde{\mathbf c}_{a_j})\) should use two pieces of information: which boxes the teacher proposes, and how much probability mass the teacher assigns to each. Two natural formulations use only one of them. The first compares \(b_j\) with the most probable box alone, and fails when that box is misplaced. The second compares \(b_j\) with all the proposed boxes equally, and fails when the most probable box is accurate, diluting it with the long tail (detailed in \S\ref{app:A3}). We therefore propose \emph{Spatial Divergence}, which keeps both and exhibits robustness in either case. It measures the discrepancy as an expected \emph{point-to-distribution} risk:
\begin{tightEq}
\[
\mathcal D_{\rm spa}\big(\delta_{b_j},\widehat P_{{\rm tea},K}^{\mathcal B}
(\cdot\mid\widetilde{\mathbf c}_{a_j})\big)
:=
\mathbb E_{\widetilde b\sim \widehat P_{{\rm tea},K}^{\mathcal B}
(\cdot\mid\widetilde{\mathbf c}_{a_j})}
\big[1-\operatorname{IoU}(b_j,\widetilde b)\big].
\]
\end{tightEq}

\vspace{-2.5mm}
\textbf{Spatial Calibration.}
Let $\mathcal J_{\rm suc}\subseteq\{1,\ldots,J\}$ index the well-formed student grounding spans for which the search succeeds, whose coordinate-bearing position sets $\{\mathcal I(b_j)\}_{j\in\mathcal J_{\rm suc}}$ are pairwise disjoint. MixOPD applies the detached coefficient of each such span to all of its coordinate-bearing positions:
\begin{tightEq}
\begin{equation}
\label{equ:3}
\begin{aligned}
\mathcal L_{\rm MixOPD}^{(\lambda_{\rm F})}(\theta)
&=
\mathbb E_{\mathcal M}
\left[
\frac{
\sum_{\mathcal M}m_t w_t S_t^{(\lambda_{\rm F})}(\theta)
}{
\sum_{\mathcal M}m_t
}
\right],
\
w_t\!=\!
\begin{cases}
\operatorname{sg}(\widehat\omega_{j,K}),
& t\in\mathcal I(b_j),\ j\in\mathcal J_{\rm suc},\\
1, & \text{otherwise},
\end{cases}
\end{aligned}
\end{equation}
\end{tightEq}
where
\(
\widehat\omega_{j,K}
\!=\!
\mathcal D_{\rm spa}\big(
\delta_{b_j},
\widehat P_{{\rm tea},K}^{\mathcal B}
(\cdot\mid\widetilde{\mathbf c}_{a_j})
\big)
\).
As illustrated in Figure~\ref{fig:4}, MixOPD thus rescales the base local gradient by $\widehat\omega_{j,K}\!\in\![0,1]$ at the coordinate-bearing positions of each successfully searched, well-formed grounding span, while reducing exactly to the base surrogate $S_t^{(\lambda_{\rm F})}$ at all other positions.

\vspace{-1mm}
\subsection{Theoretical Analysis}
\label{sec:3.3}
\vspace{-1mm}

Proposition~\ref{prop:1} shows that standard OPD can penalize even valid grounding. 
We first quantify this penalty: it grows logarithmically with the number of valid boxes over which the teacher spreads its probability (Lemma~\ref{lem:1}). 
We then show that MixOPD shrinks this spurious penalty while retaining the correction of clear errors (Theorem~\ref{thm:1}). 
For brevity, we fix one grounding span and write \(\mathbf c\) and \(\widetilde{\mathbf c}\) for its student and teacher contexts \(\mathbf c_{a_j}\) and \(\widetilde{\mathbf c}_{a_j}\), \(b\) for its box \(b_j\), and \(\widehat\omega\) for its coefficient \(\widehat\omega_{j,K}\).

\begin{assumption}[Bounded Probability Dilution]
\label{ass:1}
The teacher assigns total mass
\(\rho\!>\!0\)
to \(M\!\ge\!2\) valid boxes
\(
\{b_{m}\}_{m=1}^{M}
\!\subseteq\!
\mathcal B_{\rm val}(\mathbf c),
\) 
and each box receives mass within a factor \(\Gamma\) of the uniform share \(\rho/M\): for fixed \(\delta\!\in\!(0,1)\) and \(1\!\le\!\Gamma\!\le\! M^{1-\delta}\), the box-level probability (Def.~\ref{def:2}) of each \(b_m\) satisfies
\begin{tightEq}
\[
\textstyle
\frac{\rho}{\Gamma\, M}
\le
P_{\rm tea}^{\mathcal I}
(\tau(b_{m})\mid\widetilde{\mathbf c})
\le
\frac{\rho\,\Gamma}{M},
\
m=1,\ldots,M.
\]
\end{tightEq}
Here \(\Gamma\) controls non-uniformity, and \(\Gamma\!\le\! M^{1-\delta}\) ensures that the mass does not concentrate on only a few boxes. Figures~\ref{fig:6},~\ref{fig:app11} and~\ref{fig:app12} provide empirical evidence consistent with this assumption.
\end{assumption}
\begin{lemma}[Dilution-Induced Penalty]
\label{lem:1}
Under Assumption~\ref{ass:1}, let the student's proposal \(b\) be one of the valid boxes \(\{b_m\}_{m=1}^{M}\), with box-level probability \(p\!=\!P_{\theta_{\rm old}}^{\mathcal I}(\tau(b)\mid\mathbf c)\). By Definition~\ref{def:2}, we have
\begin{tightEq}
\[
\textstyle
\log\frac{p}{P_{\rm tea}^{\mathcal I}(\tau(b)\mid\widetilde{\mathbf c})}
=
\sum_{t\in\mathcal I(b)}
\log\frac{\pi_{\theta_{\rm old}}(x_t\mid\mathbf c_t)}{\pi_{\rm tea}(x_t\mid\widetilde{\mathbf c}_t)}.
\]
\end{tightEq}
Bounding the teacher's box-level probability on the left with Assump.~\ref{ass:1}, we show that the \textbf{unclipped OPD surrogate} at \(\theta=\theta_{\rm old}\) summed over the digit tokens of \(b\) (\ie, the right-hand side) satisfies
\begin{tightEq}
\[
\textstyle
\delta\log M+\log p
\le
\sum_{t\in\mathcal I(b)}
\log\frac{\pi_{\theta_{\rm old}}(x_t\mid\mathbf c_t)}{\pi_{\rm tea}(x_t\mid\widetilde{\mathbf c}_t)}
\le
(2-\delta)\log M+\log\frac1{\rho}.
\]
\end{tightEq}
\end{lemma}
\begin{remark}
When the teacher spreads its probability over \(M\) valid boxes, the unclipped penalty on a student proposal among them scales with \(\log M\).
Clipping bounds this penalty, but does not remove it. It caps each token's contribution while keeping its sign, so the valid tokens can still be penalized. 
\end{remark}
\vspace{-2mm}
Theorem~\ref{thm:1} further characterizes how MixOPD acts on the actual surrogate used in training. 
Define
\begin{tightEq}
\[
\textstyle
d_{\rm val}(b)
=
\inf_{b'\in\mathcal B_{\rm val}(\mathbf c)}
[1-\operatorname{IoU}(b,b')]
\quad \text{and}\quad
\varepsilon
=
\sup_{b',b''\in\mathcal B_{\rm val}(\mathbf c)}
[1-\operatorname{IoU}(b',b'')]
\]
\end{tightEq}
as the Jaccard distance from $b$ to the valid set $\mathcal B_{\rm val}(\mathbf c)$ and its Jaccard diameter, respectively. Let 
\begin{tightEq}
\[
\textstyle
S^{(\lambda_{\rm F})}(\theta)
=
\sum_{t\in\mathcal I(b)}
S_t^{(\lambda_{\rm F})}(\theta)
\quad \text{and}\quad
\widetilde S^{(\lambda_{\rm F})}(\theta)
=
\operatorname{sg}(\widehat\omega)
S^{(\lambda_{\rm F})}(\theta)
\]
\end{tightEq}
be the OPD surrogate on the digit tokens of \(b\) and its MixOPD counterpart.
For the clean statement, we assume \emph{valid support}: every box retained by the teacher-forced constrained search is valid, \ie, \(\mathcal B_{\rm tea}^{K}
(\widetilde{\mathbf c})\subseteq\mathcal B_{\rm val}(\mathbf c)\); the general case is treated in Lemmas~\ref{lem:app9} and~\ref{lem:app10}.
\begin{theorem}[Geometry-Selective Gradient Scaling]
\label{thm:1}
Under valid support, fix the rollout and all detached teacher- and search-side quantities. For any local (sub)gradient
\(
G\in
\partial_\theta
S^{(\lambda_{\rm F})}
\)
selected by the implemented surrogate, its MixOPD counterpart satisfies
\(
\widetilde G=\widehat\omega\ G
\)
and
\(
\|\widetilde G\|=\widehat\omega\ \|G\|.
\)
We have

\vspace{-0.5mm}
\textnormal{$\diamondsuit$ \textbf{Valid-proposal attenuation.}}
If \(b\in\mathcal B_{\rm val}(\mathbf c)\), then
\(
0\le\widehat\omega\le\varepsilon
\)
and
\(
\|\widetilde G\|
\le
\varepsilon\|G\|.
\)
Thus calibration retains at most an \(\varepsilon\)-fraction of the local semi-gradient magnitude on a spatially valid proposal, suppressing at least a \((1-\varepsilon)\) fraction of the potentially spurious penalty. 

\vspace{-0.5mm}
\textnormal{$\diamondsuit$ \textbf{Separated-error retention.}}
For \(\Delta\!\in\![0,1]\), if \(b\!\in\!\mathcal B_{\rm inv}(\mathbf c)\) and
\(d_{\rm val}(b)\!\ge\!\Delta\),
then
\(
\Delta\!\le\!\widehat\omega\!\le\!1
\)
and
\(
\|\widetilde G\|
\!\ge\!
\Delta\|G\|.
\)
Thus, if \(\Delta\!>\!\varepsilon\), the scaling factor of every \(\Delta\)-separated error exceeds that of any valid proposal by at least \(\Delta-\varepsilon\). These hold for each term of the surrogate in standard OPD and EOPD.
\end{theorem}
\vspace{-3.5mm}
\begin{proof}[Proofs]
Lem~\ref{lem:1} follows from Lem~\ref{lem:app3} as a special case; Thm~\ref{thm:1} is proved in Thm~\ref{thm:app1}.
\end{proof}

%% file: sections/4_exp.tex
\vspace{-3.5mm}
\section{Experiment}
\vspace{-1.5mm}

We evaluate MixOPD under two representative OPD formulations: standard OPD~\cite{lu2025onpolicydistillation} and EOPD~\cite{jin2026entropy}. Student policies are initialized from Qwen3-VL-4B/8B~\cite{bai2511qwen3} and InternVL3.5-8B~\cite{wang2025internvl3} without a \emph{cold-start} stage. We employ Qwen3-VL-32B and InternVL3.5-14B as teachers for corresponding students.
Our training data is curated from \emph{TreeVGR-RL-37K}~\cite{wang2025traceable} and \emph{ZwZ-RL-VQA}~\cite{wei2026zooming}. Following recent work~\cite{yuan2026vision}, we condition the teacher on highlighted evidence regions as visual privileges and ground-truth answers as logical privileges. Training is conducted on $16\times$ H800 80GB. We compare MixOPD with recent alternatives and typical post-training baselines across both fine-grained and general-purpose visual tasks. Further implementation and evaluation details are provided in Appx.~\ref{app:B} and~\ref{app:C}.

\input{table/tab1}

\vspace{-1.5mm}
\subsection{Comparison with SOTA LVLMs}
\label{sec:4.1}
\vspace{-0.5mm}

\textbf{Main Results.} As shown in Table~\ref{tab:1}, MixOPD brings consistent gains over the base models across various visual tasks, which improves Qwen3-VL-4B/8B by 5.61$pp$ and 4.99$pp$, respectively. MixOPD delivers an impressive performance--parameter trade-off. At the 4B scale, MixOPD reaches performance comparable to the 106B GLM-4.6V on $7/8$ benchmarks. At the 8B scale, MixOPD further closes the gap to private LVLMs and achieves results comparable to the 1T-parameter Kimi-K2.6 on most fine-grained benchmarks. MixOPD also compares favorably with strong vision-centric reasoning frameworks (\eg, DeepEyes, Thyme), and distillation-based alternatives (\eg, VisionOPD, ImagineOPD). Against these baselines under comparable model scales, MixOPD achieves stronger overall performance, especially on fine-grained visual tasks, empirically validating its competitiveness.

\begin{figure*}[t]
    \centering
    \includegraphics[width=\linewidth]{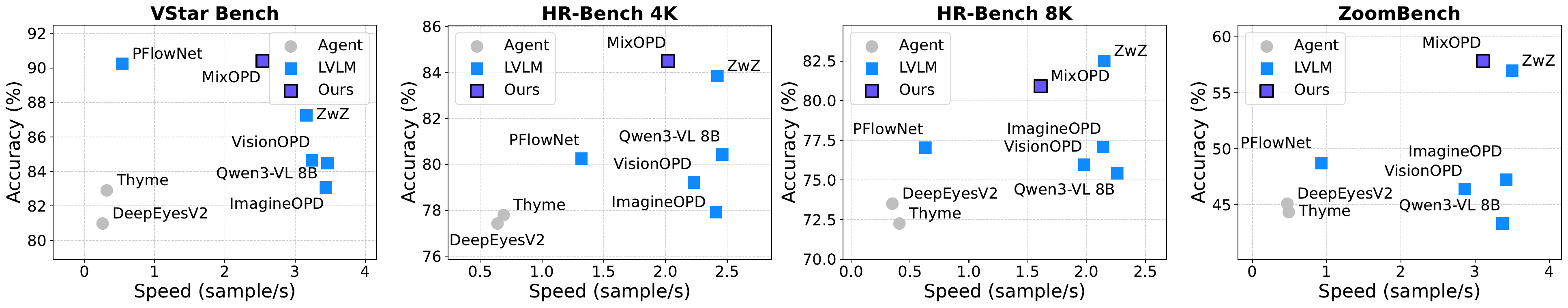}
    \captionsetup{skip=2pt}
    \caption{Performance–latency analysis of alternatives at the 8B scale across four benchmarks.}
    \label{fig:5}
    \vspace{-3mm}
\end{figure*}

\textbf{Performance--Latency Analysis.} As shown in Figure~\ref{fig:5}, MixOPD achieves a favorable performance--latency trade-off across challenging benchmarks. Compared with agentic frameworks, MixOPD jointly localizes visual evidence and performs evidence-aware reasoning within a single generation, without additional inference-time costs, \eg, search procedures or tool calls. In evaluation, this yields substantially lower latency yet even higher accuracy, corresponding to approximately $3\times$--$9\times$ faster inference. Each grounding span adds only a small number of output tokens while providing explicit visual anchors for fine-grained reasoning. Consequently, MixOPD also outperforms distillation-based baselines that internalize evidence selection implicitly at comparable inference speed.

\input{table/tab2}

\vspace{-2mm}
\subsection{Comparison with Post-training Baselines}
\vspace{-1mm}

As shown in Table~\ref{tab:2}, the spatially calibrated variants achieve the strongest overall performance across the evaluated benchmarks, involving both fine-grained visual understanding and general-purpose VQA. GRPO and DAPO substantially improve \emph{mIoU} through accuracy-plus-dual-IoU rewards, but their reasoning gains are smaller and less consistent, suggesting that sparse sequence-level rewards do not couple localization and reasoning as effectively as dense teacher supervision. Standard OPD yields broader accuracy gains yet reduces \emph{mIoU} at both scales, a pattern consistent with the pre-clipping serialization-sensitive coordinate pressure diagnosed in Lemma~\ref{lem:1}. EOPD improves both grounding and reasoning, consistent with its entropy-gated forward-KL term protecting retained teacher-supported modes that are under-covered by the student. 
Spatial calibration further improves almost every reported metric under both standard OPD and EOPD formulations, with particularly pronounced gains on fine-grained tasks, where localized evidence plays a more central role. Notably, these improvements extend across the evaluated model families and parameter scales, covering Qwen3-VL-4B/8B and InternVL3.5-8B.
This empirical division of labor mirrors the theory: Theorem~\ref{thm:1} establishes proposal-local scaling of the implemented local (sub)gradient according to geometry, while Corollary~\ref{cor:app3} formalizes its composition with EOPD.

\vspace{-2mm}
\subsection{Ablation Study}
\vspace{-1mm}

\vspace{-1mm}
\input{table/tab3}

\textbf{Search Hyperparameters.} Table~\ref{tab:3} examines how the three key hyperparameters affect teacher-forced constrained search. Aggressive truncation at $V\!=\!32$ is consistently inferior to $V\!=\!64$, while $V\!=\!64$ outperforms $V\!=\!128$ in 6/8 cases at lower cost. At fixed $V\!=\!64$ and $K\!=\!128$, $M_{\rm c}\!=\!64$ performs best among the tested widths in 7/8 pairs. It retains useful partial coordinate-value paths after each digit extension; further widening mainly retains lower-probability, near-tied paths and yields limited gains. At fixed $V\!=\!M_{\rm c}\!=\!64$, the better of $K\!=\!64$ and $K\!=\!128$ outperforms $K\!=\!32$ on every metric. This matches the finite-candidate analysis (Lem.~\ref{lem:app9}; Rem.~\ref{rem:app6}): $V$, $M_{\rm c}$, and $K$ fix which candidates are retained, while approximation quality tracks retained teacher mass, candidate validity, and the frozen-context factorization gap. Enlarging a cutoff displaces candidates and moves these three quantities in different directions, and $V\!=\!M_{\rm c}\!=\!64$ with $K\!=\!128$ balances them.

\input{table/tab4}

\textbf{Teacher-side Privilege.} Table~\ref{tab:4} shows that visual and logical privileges provide complementary benefits. Visual privilege gives the teacher direct access to task-relevant regions when scoring student rollouts and constructing the searched box distribution. Accordingly, \texttt{Priv}$_{\rm V}$ yields the larger \emph{mIoU} gain under both formulations, supporting the value of evidence-focused teacher guidance for spatial calibration. \texttt{Priv}$_{\rm T}$ conditions the teacher on the ground-truth answer, refining its token distribution toward decision-relevant reasoning; its larger accuracy benefit under EOPD suggests that EOPD's entropy-gated forward-KL term benefits from this refined distribution. Combining both privileges consistently performs best. Because only the teacher receives privileged inputs during training, these results show that complementary visual and logical information can be transferred into a student that operates on standard inputs and even outperforms the teacher evaluated under those inputs.

\vspace{-2mm}
\subsection{In-depth Analysis}
\label{sec:analysis}
\vspace{-2mm}

\begin{figure}[h]
\centering
\begin{minipage}[t]{0.66\linewidth}
\centering
\vspace{0pt}
\captionof{figure}{Token-level entropy distributions (\emph{left}); the fraction and composition of FKL-activated tokens across threshold $\eta_H$ (\emph{right}).}
\vspace{-2mm}
\label{fig:6}
\includegraphics[width=\linewidth]{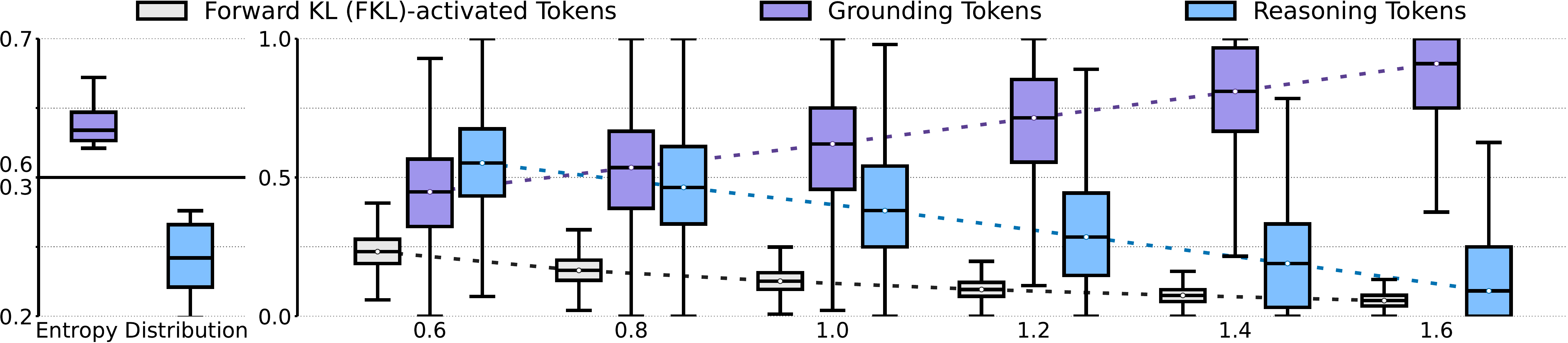}
\end{minipage}
\hfill
\input{table/tab5}
\vspace{-3mm}
\end{figure}

\textbf{Effectiveness of EOPD in Visual Reasoning.}
Figure~\ref{fig:6} explains why EOPD outperforms standard OPD in visual reasoning: teacher entropy is far higher on grounding tokens than on reasoning tokens, consistent with the dilution in Assump.~\ref{ass:1}. At these positions, the reverse KL of OPD can penalize valid grounding proposals. EOPD adds a mode-covering term, keeping the student mass on the other teacher boxes (Lem.~\ref{lem:app7}; Cor.~\ref{cor:app1}). Raising $\eta_H$ routes the mode-covering term to these positions: from $\eta_H\!=\!0.6$ to $1.6$, the activated fraction of FKL drops from $\!\sim\!22\%$ to $\!\sim\!5\%$, while the grounding share rises from $\!\sim\!45\%$ to $\!\sim\!90\%$. Accordingly, mIoU improves steadily up to $\eta_H\!=\!1.4$ (Table~\ref{tab:5}). However, accuracy peaks at $1.2$ and drops at $1.6$, where nearly all FKL supervision goes to grounding tokens, leaving a smaller share for the high-entropy reasoning tokens that largely shape the final answer.
This reveals a trade-off between grounding and reasoning, controlled by $\eta_H$. These results also clarify how EOPD and MixOPD compose: both act on the same grounding decisions, but EOPD adds an FKL term that keeps student mass on the teacher's alternatives, whereas MixOPD applies a multiplicative Spatial Divergence that shrinks the penalty on a valid student proposal (Cor.~\ref{cor:app3}).

\begin{figure*}[h]
	\centering
	\includegraphics[width=1\linewidth]{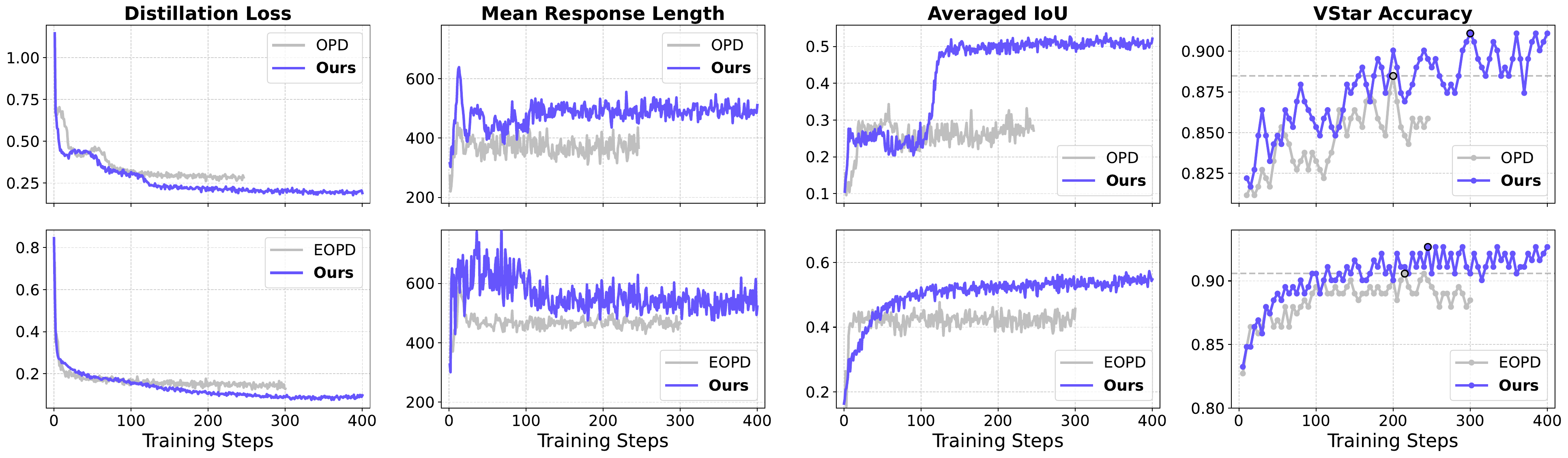}
    \captionsetup{skip=2pt}
	\caption{Training dynamics of MixOPD on Qwen3-VL-8B under standard OPD and EOPD formulations, where \emph{Averaged IoU} measures the spatial consistency between student-predicted grounding boxes and ground-truth annotations across all rollouts, using sequence-level dual IoU.
    }
	\label{fig:7}
    \vspace{-4mm}
\end{figure*}

\textbf{Training Dynamics under Different Formulations.} Figure~\ref{fig:7} reveals a separation between token-level optimization and spatial learning. Under standard OPD, the sampled token-level surrogate continues to decrease while averaged IoU remains low, showing that better optimization of the sampled objective need not improve localization. Spatial calibration changes this trajectory: after a brief warm-up, IoU rises sharply to a higher plateau alongside continued gains in VStar accuracy. A plausible interpretation is an on-policy bootstrap: as parseable grounding proposals become more frequent, complete-proposal geometry can reweight the local surrogate at more coordinate-bearing positions. This is consistent with Theorem~\ref{thm:app1}, which attenuates local gradients on valid proposals while retaining a separation-dependent fraction for spatially separated errors. EOPD improves IoU and accuracy earlier, consistent with its entropy-gated forward-KL term supplying recovery signals to retained teacher-supported modes under-covered by the student, but its uncalibrated IoU soon saturates. Spatial calibration continues to improve both metrics, indicating that token-level uncertainty alone does not determine the geometric validity of a complete proposal. Both calibrated variants settle into longer yet stable responses after an early transient, alongside sustained improvements in performance. Overall, EOPD improves mode coverage in token space, whereas MixOPD calibrates coordinate-level learning through complete-proposal geometry in image space.

\begin{figure*}[h]
    \centering
    \includegraphics[width=\linewidth]{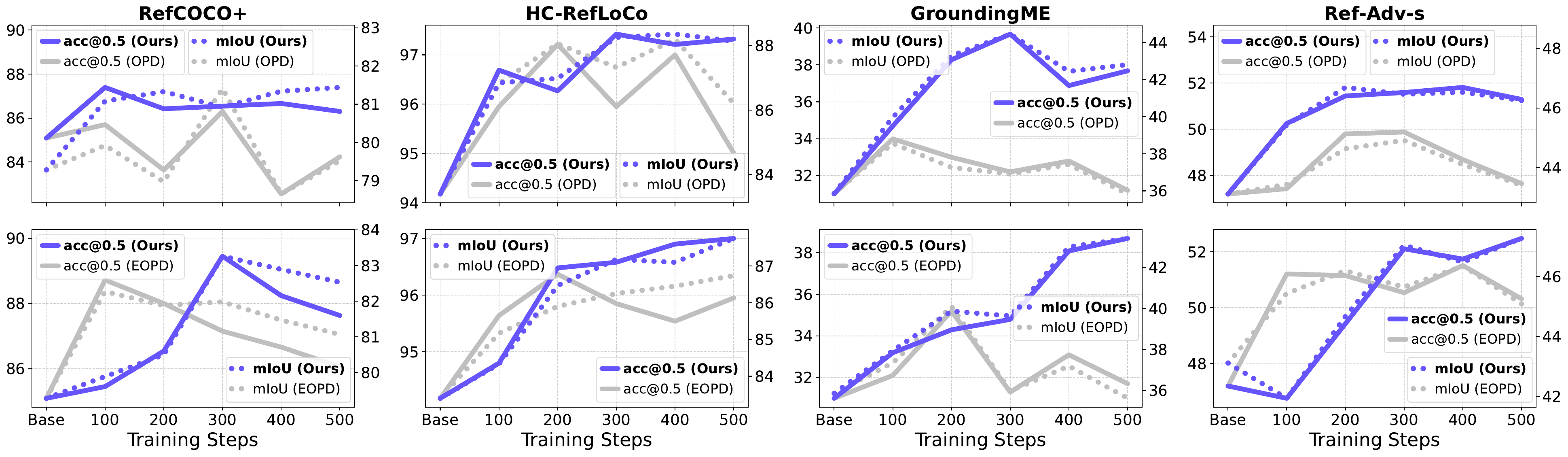}
    \captionsetup{skip=2pt}
    \caption{Effects of OPD, EOPD and MixOPD on the visual grounding performance of Qwen3-VL-8B throughout training. Evaluations are conducted every 100 steps on four typical benchmarks.
    }
    \label{fig:8}
    \vspace{-1mm}
\end{figure*}

\textbf{Grounding Evaluation throughout Training.}
We further examine the effects of OPD, EOPD, and MixOPD variants on the visual grounding capability of Qwen3-VL-8B throughout training. We evaluate each variant every 100 steps on four referring-expression grounding benchmarks using Acc@0.5 and mIoU, as shown in Figure~\ref{fig:8}. Compared with standard OPD, MixOPD variant generally exhibits stronger grounding performance throughout training. Under the EOPD formulation, MixOPD initially trails the baseline, but surpasses it on both metrics across all four benchmarks from step 300, due to the improved learning dynamics for grounding behaviors within intermediate visual thoughts. At step 500, MixOPD improves both metrics on all four benchmarks under both formulations. On GroundingME, the Acc@0.5/mIoU gains are 6.48/6.98 percentage points over OPD and 6.98/7.79 over EOPD. These gains in both localization success and average geometric overlap indicate that the benefits of spatial calibration extend beyond vision-centric reasoning to visual grounding.

%% file: table/tab1.tex
\begin{table*}[t]
  \caption{Comparison with competitive alternatives. We report accuracy (\%) for each model. The best results within each comparable group are highlighted in \textbf{bold}, and the second-best are \underline{underlined}. VisionOPD$^\dagger$ is \emph{reproduced} with \emph{Qwen3-VL 4B/8B} following the official recipe for fair comparisons.}
  \vspace{-2mm}
  \label{tab:1}
  \centering
  \scriptsize
  \setlength{\tabcolsep}{3pt}
  \resizebox{1\textwidth}{!}{%
    \begin{tabular}{lcccccccccc}
      \toprule
      \multirow{2.5}{*}{\textbf{Model}}
      & \multirow{2.5}{*}{\textbf{Venue}}
      & \multirow{2.5}{*}{\textbf{\#Param}}
      & \multicolumn{4}{c}{\textbf{Fine-Grained Visual Tasks}}
      & \multicolumn{4}{c}{\textbf{General-Purpose Visual Tasks}} \\
      \cmidrule(lr){4-7} \cmidrule(lr){8-11}
      & & &
      \textbf{\textcolor{white}{W}VStar\textcolor{white}{W1}}
      & \textbf{\textcolor{white}{e}Zoom}\textcolor{white}{e}
      & \textbf{\textcolor{white}{W}HR}$_{\rm4K}$\textcolor{white}{1}
      & \textbf{\textcolor{white}{1}HR}$_{\rm 8K}$\textcolor{white}{W}
      & \textbf{MME$_{\rm CN}^{\rm rw}$}
      & \textbf{MME$_{\rm EN}^{\rm rw}$}
      & \textbf{MMStar}
      & \textcolor{white}{e}\textbf{CV-B}\textcolor{white}{W} \\
      \midrule

      \rowcolor{gray!10}
      \multicolumn{11}{c}{\textit{Agentic Framework for ``Thinking with Images''}} \\
      DeepEyes~\cite{zheng2025deepeyes}
      & ICLR'26 & 7B
      & 85.17 & 46.63 & 74.92 & 72.46 & 63.35 & 63.62 & 64.42 & 76.08 \\
      DeepEyesV2~\cite{hong2025deepeyesv2}
      & ICLR'26 & 7B
      & 80.98 & 45.09 & 77.42 & 73.50 & 65.03 & 65.39 & 69.58 & 76.23 \\
      Thyme~\cite{zhang2025thyme}
      & ICLR'26 & 7B
      & 82.90 & 44.34 & 77.79 & 72.25 & 65.55 & 64.28 & 66.15 & 78.38 \\
      PFlowNet~\cite{li2026perceptual}
      & ICML'26 & 8B
      & \underline{90.23}
      & \textbf{48.72}
      & \underline{80.25}
      & \underline{77.04}
      & \underline{66.37}
      & \underline{68.52}
      & \textbf{72.05}
      & \textbf{87.88} \\
      SenseNova MARS~\cite{chng2025sensenova}
      & CVPR'26 & 8B
      & \textbf{92.84}
      & \underline{47.45}
      & \textbf{83.92}
      & \textbf{78.04}
      & \textbf{67.58}
      & \textbf{69.22}
      & \underline{71.16}
      & \underline{87.35} \\

      \midrule
      \rowcolor{gray!10}
      \multicolumn{11}{c}{\textit{Private Large Vision-Language Models}} \\
      GPT-5.2~\cite{openai2025gpt52}
      & - & -
      & 79.75 & 50.53 & 81.00 & 78.04 & 73.36 & 68.98 & 74.16 & 84.93 \\
      GPT-5.4~\cite{openai2026gpt54}
      & - & -
      & 76.27 & 52.94 & 84.79 & 77.63 & 74.49 & 71.12 & 74.98 & 84.47 \\
      Gemini-3.1 Pro~\cite{google2026gemini31pro}
      & - & -
      & \underline{88.31}
      & \underline{60.43}
      & \textbf{89.42}
      & \underline{86.13}
      & \textbf{77.28}
      & \underline{73.53}
      & \underline{83.05}
      & \textbf{89.78} \\
      Gemini-3.5 Flash~\cite{google2026gemini35flash}
      & - & -
      & \textbf{89.35}
      & \textbf{60.67}
      & \underline{89.25}
      & \textbf{86.96}
      & \underline{75.64}
      & \textbf{74.19}
      & \textbf{83.75}
      & \underline{89.55} \\

      \midrule
      \rowcolor{gray!10}
      \multicolumn{11}{c}{\textit{Open-Source Large Vision-Language Models}} \\
      GLM-4.6V~\cite{hong2025glm}
      & - & 106B
      & 86.91
      & 49.78
      & \underline{82.34}
      & \underline{79.04}
      & 65.90
      & \underline{65.81}
      & \underline{76.91}
      & \underline{87.89} \\
      Qwen3-VL~\cite{bai2511qwen3}
      & - & 235B
      & \textbf{91.45}
      & \textbf{56.37}
      & \textbf{86.25}
      & \textbf{80.13}
      & \textbf{71.41}
      & \textbf{69.27}
      & 76.15
      & 86.96 \\
      Kimi-K2.6~\cite{kimiteam2026kimik26}
      & - & 1T
      & \underline{88.13}
      & \underline{53.41}
      & 81.67
      & 78.17
      & \underline{68.47}
      & \underline{65.81}
      & \textbf{81.49}
      & \textbf{89.47} \\

      \midrule
      \rowcolor{gray!10}
      Qwen3-VL~\cite{bai2511qwen3}
      & - & 4B
      & 80.11
      & 40.51
      & 77.79
      & 72.63
      & 63.61
      & 63.94
      & \textbf{70.44}
      & 85.18 \\
      ZwZ~\cite{wei2026zooming}
      & ICML'26 & 4B
      & \underline{87.78}
      & \underline{54.08}
      & \underline{80.79}
      & \textbf{80.00}
      & 65.58
      & 66.00
      & \textbf{70.44}
      & \underline{87.86} \\
      VisionOPD$^\dagger$~\cite{yuan2026vision}
      & NeurIPS'26 & 4B
      & 82.90
      & 43.08
      & 78.00
      & 74.75
      & \underline{65.97}
      & \textbf{68.95}
      & 69.82
      & 85.76 \\
      ImagineOPD~\cite{cai2026thinking}
      & - & 4B
      & 82.72
      & 44.38
      & 79.29
      & \underline{79.50}
      & 64.75
      & 66.65
      & 66.09
      & 86.22 \\
      \rowcolor{cyan!10}
      \textbf{MixOPD} (Ours)
      & - & 4B
      & \textbf{89.70}
      & \textbf{55.38}
      & \textbf{81.42}
      & 79.38
      & \textbf{66.18}
      & \underline{68.67}
      & \underline{70.42}
      & \textbf{87.91} \\

      \midrule
      MiMo-VL RL~\cite{yue2025mimo}
      & - & 7B
      & 82.90
      & 44.93
      & 73.04
      & 70.13
      & 62.41
      & 55.16
      & \textbf{73.31}
      & 84.43 \\
      MiniCPM-V 4.5~\cite{yu2026minicpm}
      & - & 9B
      & 71.03
      & 42.48
      & 70.09
      & 60.75
      & 62.98
      & 61.41
      & 68.18
      & 79.97 \\
      \rowcolor{gray!10}
      Qwen3-VL~\cite{bai2511qwen3}
      & - & 8B
      & 84.47
      & 43.32
      & 80.42
      & 75.42
      & 63.52
      & 64.83
      & 71.11
      & 85.17 \\
      ZwZ~\cite{wei2026zooming}
      & ICML'26 & 8B
      & \underline{87.26}
      & \underline{56.96}
      & \underline{83.84}
      & \textbf{82.50}
      & \underline{66.28}
      & \textbf{68.82}
      & 71.85
      & \textbf{87.89} \\
      VisionOPD$^\dagger$~\cite{yuan2026vision}
      & NeurIPS'26 & 8B
      & 84.64
      & 46.39
      & 79.21
      & 75.96
      & 64.18
      & 65.74
      & 71.49
      & 85.27 \\
      ImagineOPD~\cite{cai2026thinking}
      & - & 8B
      & 83.07
      & 47.22
      & 77.92
      & 76.79
      & 65.55
      & 67.62
      & 66.04
      & 86.29 \\
      \rowcolor{cyan!10}
      \textbf{MixOPD} (Ours)
      & - & 8B
      & \textbf{90.40}
      & \textbf{57.83}
      & \textbf{84.50}
      & \underline{80.92}
      & \textbf{66.53}
      & \underline{68.27}
      & \underline{72.35}
      & \underline{87.39} \\

      \bottomrule
    \end{tabular}%
  }
  \vspace{-1mm}
\end{table*}%

%% file: table/tab2.tex
\begin{table*}[t]
  \caption{Comparison with representative post-training baselines. Methods$^{\ddagger}$ use \emph{accuracy} and \emph{dual IoU} as verifiable rewards. Methods$^{\#}$ and methods$^{\diamond}$ use \emph{Qwen3-VL-32B} and \emph{InternVL3.5-14B} as privileged teachers, respectively (Appx.~\ref{app:B2}). Spatial calibration improves the OPD or EOPD baseline on nearly every reported metric across all evaluated model families and parameter scales.}
  \vspace{-2mm}
  \label{tab:2}
  \centering
  \resizebox{\textwidth}{!}{%
    \begin{tabular}{l lll lll llll}
      \toprule
      \multirow{2.5}{*}{\textbf{Method}}
      & \multicolumn{6}{c}{\textbf{Fine-Grained Visual Tasks}}
      & \multicolumn{4}{c}{\textbf{General-Purpose Visual Tasks}} \\
      \cmidrule(lr){2-7} \cmidrule(lr){8-11}
      & \emph{mIoU}
      & \textbf{TreeB}
      & \textbf{VStar}
      & \textbf{Zoom}
      & \textbf{HR}$_{\rm 4K}$
      & \textbf{HR}$_{\rm 8K}$
      & \textbf{MME$_{\rm CN}^{\rm rw}$}
      & \textbf{MME$_{\rm EN}^{\rm rw}$}
      & \textbf{MMStar}
      & \textbf{CV-B} \\
      \midrule

      Qwen3-VL 4B
      & 0.31 & 43.29 & 80.11 & 40.51 & 77.79
      & 72.63 & 63.61 & 63.94 & \underline{70.44} & 85.18 \\

      GRPO$^\ddagger$~\cite{guo2025deepseekr1}
      & 0.43 & 46.83 & 81.85 & 44.46 & 78.96
      & 73.88 & 63.20 & 60.06 & 64.02 & 83.52 \\

      DAPO$^\ddagger$~\cite{yu2026dapo}
      & \underline{0.44} & 47.00 & 79.05 & 45.13 & 79.88
      & 75.25 & 65.50 & 66.30 & 66.04 & 85.73 \\

      \midrule
      \rowcolor{gray!10}
      OPD$^\#$~\cite{lu2025onpolicydistillation}
      & 0.26 & 47.00 & 84.29 & 49.19 & 81.08
      & 75.67 & 64.04 & 67.46 & 70.22 & 85.60 \\

      \rowcolor{cyan!10}
      \ \ \ + \textbf{Spatial Div} (Ours)
      & \textbf{0.45}\textcolor{blue}{$_{\ +0.19}$}
      & \underline{51.03}\textcolor{blue}{$_{\ +4.03}$}
      & \underline{89.70}\textcolor{blue}{$_{\ +5.41}$}
      & \underline{55.38}\textcolor{blue}{$_{\ +6.19}$}
      & 81.42\textcolor{blue}{$_{\ +0.34}$}
      & \textbf{79.38}\textcolor{blue}{$_{\ +3.71}$}
      & \underline{66.18}\textcolor{blue}{$_{\ +2.14}$}
      & \underline{68.67}\textcolor{blue}{$_{\ +1.21}$}
      & 70.42\textcolor{blue}{$_{\ +0.20}$}
      & 87.91\textcolor{blue}{$_{\ +2.31}$} \\

      \rowcolor{gray!10}
      EOPD$^\#$~\cite{jin2026entropy}
      & 0.39 & 49.79 & 89.18 & 53.49 & \underline{81.88}
      & 78.25 & 64.96 & 67.69 & 70.29 & \underline{88.43} \\

      \rowcolor{cyan!10}
      \ \ \ + \textbf{Spatial Div} (Ours)
      & \textbf{0.45}\textcolor{blue}{$_{\ +0.06}$}
      & \textbf{52.18}\textcolor{blue}{$_{\ +2.39}$}
      & \textbf{90.92}\textcolor{blue}{$_{\ +1.74}$}
      & \textbf{56.49}\textcolor{blue}{$_{\ +3.00}$}
      & \textbf{82.83}\textcolor{blue}{$_{\ +0.95}$}
      & \underline{78.79}\textcolor{blue}{$_{\ +0.54}$}
      & \textbf{67.65}\textcolor{blue}{$_{\ +2.69}$}
      & \textbf{68.84}\textcolor{blue}{$_{\ +1.15}$}
      & \textbf{71.58}\textcolor{blue}{$_{\ +1.29}$}
      & \textbf{89.37}\textcolor{blue}{$_{\ +0.94}$} \\

      \midrule[\heavyrulewidth]
      Qwen3-VL 8B
      & 0.35 & 45.10 & 84.47 & 43.32 & 80.42
      & 75.42 & 63.52 & 64.83 & 71.11 & 85.17 \\

      GRPO$^\ddagger$~\cite{guo2025deepseekr1}
      & 0.45 & 47.82 & 86.21 & 46.75 & 78.42
      & 74.50 & 59.13 & 60.57 & 65.05 & 86.47 \\

      DAPO$^\ddagger$~\cite{yu2026dapo}
      & \textbf{0.48} & 48.73 & 88.31 & 44.34 & 78.38
      & 76.00 & 66.09 & 63.44 & 66.42 & 85.90 \\

      \midrule
      \rowcolor{gray!10}
      OPD$^\#$~\cite{lu2025onpolicydistillation}
      & 0.28 & 49.96 & 87.26 & 52.66 & 82.71
      & 79.96 & 65.09 & 67.31 & 71.98 & 86.15 \\

      \rowcolor{cyan!10}
      \ \ \ + \textbf{Spatial Div} (Ours)
      & \underline{0.46}\textcolor{blue}{$_{\ +0.18}$}
      & \underline{53.25}\textcolor{blue}{$_{\ +3.29}$}
      & \underline{90.40}\textcolor{blue}{$_{\ +3.14}$}
      & \underline{57.83}\textcolor{blue}{$_{\ +5.17}$}
      & \underline{84.50}\textcolor{blue}{$_{\ +1.79}$}
      & 80.92\textcolor{blue}{$_{\ +0.96}$}
      & \underline{66.53}\textcolor{blue}{$_{\ +1.44}$}
      & \underline{68.27}\textcolor{blue}{$_{\ +0.96}$}
      & \underline{72.35}\textcolor{blue}{$_{\ +0.37}$}
      & \underline{87.39}\textcolor{blue}{$_{\ +1.24}$} \\

      \rowcolor{gray!10}
      EOPD$^\#$~\cite{jin2026entropy}
      & 0.42 & 51.52 & 89.70 & 54.36 & 83.25
      & \underline{80.96} & 66.46 & 67.87 & 72.24 & 86.20 \\

      \rowcolor{cyan!10}
      \ \ \ + \textbf{Spatial Div} (Ours)
      & \textbf{0.48}\textcolor{blue}{$_{\ +0.06}$}
      & \textbf{53.99}\textcolor{blue}{$_{\ +2.47}$}
      & \textbf{92.50}\textcolor{blue}{$_{\ +2.80}$}
      & \textbf{59.76}\textcolor{blue}{$_{\ +5.40}$}
      & \textbf{85.25}\textcolor{blue}{$_{\ +2.00}$}
      & \textbf{81.13}\textcolor{blue}{$_{\ +0.17}$}
      & \textbf{68.10}\textcolor{blue}{$_{\ +1.64}$}
      & \textbf{69.98}\textcolor{blue}{$_{\ +2.11}$}
      & \textbf{73.71}\textcolor{blue}{$_{\ +1.47}$}
      & \textbf{88.36}\textcolor{blue}{$_{\ +2.16}$} \\

      \midrule[\heavyrulewidth]
      InternVL3.5 8B
      & 0.34 & 42.47 & 72.60 & 41.10 & 66.50
      & 61.33 & 61.03 & 63.22 & 69.45 & 81.65 \\

      GRPO$^\ddagger$~\cite{guo2025deepseekr1}
      & \underline{0.45} & 45.93 & 75.05 & 45.49 & 64.54
      & 59.55 & 57.24 & 57.62 & 63.51 & 81.53 \\

      DAPO$^\ddagger$~\cite{yu2026dapo}
      & \textbf{0.48} & 46.18 & 73.65 & 44.06 & 66.38
      & 62.83 & \underline{63.63} & 62.14 & 67.84 & 82.80 \\

      \midrule
      \rowcolor{gray!10}
      OPD$^\diamond$~\cite{lu2025onpolicydistillation}
      & 0.28 & 46.17 & 75.22 & 49.35 & 68.71
      & 64.71 & 61.34 & 64.76 & 70.20 & 82.75 \\

      \rowcolor{cyan!10}
      \ \ \ + \textbf{Spatial Div} (Ours)
      & 0.44\textcolor{blue}{$_{\ +0.16}$}
      & \underline{48.89}\textcolor{blue}{$_{\ +2.72}$}
      & \underline{81.50}\textcolor{blue}{$_{\ +6.28}$}
      & \underline{53.33}\textcolor{blue}{$_{\ +3.98}$}
      & \underline{73.17}\textcolor{blue}{$_{\ +4.46}$}
      & \underline{69.83}\textcolor{blue}{$_{\ +5.12}$}
      & 63.60\textcolor{blue}{$_{\ +2.26}$}
      & 65.88\textcolor{blue}{$_{\ +1.12}$}
      & \textbf{70.80}\textcolor{blue}{$_{\ +0.60}$}
      & \underline{84.12}\textcolor{blue}{$_{\ +1.37}$} \\

      \rowcolor{gray!10}
      EOPD$^\diamond$~\cite{jin2026entropy}
      & 0.41 & 48.39 & 78.53 & 52.63 & 69.42
      & 66.58 & 63.41 & \underline{66.12} & 69.91 & 83.93 \\

      \rowcolor{cyan!10}
      \ \ \ + \textbf{Spatial Div} (Ours)
      & \underline{0.45}\textcolor{blue}{$_{\ +0.04}$}
      & \textbf{50.37}\textcolor{blue}{$_{\ +1.98}$}
      & \textbf{82.90}\textcolor{blue}{$_{\ +4.37}$}
      & \textbf{56.29}\textcolor{blue}{$_{\ +3.66}$}
      & \textbf{75.63}\textcolor{blue}{$_{\ +6.21}$}
      & \textbf{70.58}\textcolor{blue}{$_{\ +4.00}$}
      & \textbf{65.69}\textcolor{blue}{$_{\ +2.28}$}
      & \textbf{66.78}\textcolor{blue}{$_{\ +0.66}$}
      & \underline{70.69}\textcolor{blue}{$_{\ +0.78}$}
      & \textbf{84.66}\textcolor{blue}{$_{\ +0.73}$} \\

      \bottomrule
    \end{tabular}%
  }
  \vspace{-2mm}
\end{table*}%

%% file: table/tab3.tex
\begin{table*}[h]
  \caption{
    Ablation of spatial-search hyperparameters: the number $V$ of returned teacher logits (\emph{left}), position-wise search width $M_c$, and the number $K$ of retained canonical boxes (\emph{right}).
  }
  \vspace{-2mm}
  \label{tab:3}
  \centering

  \resizebox{0.31\textwidth}{!}{%
    \begin{tabular}{l cccc}
      \toprule
      $V$
      & \textbf{\textcolor{white}{1}TreeB\textcolor{white}{1}}
      & \textbf{\textcolor{white}{E}VStar\textcolor{white}{E}}
      & \textbf{\textcolor{white}{1}Zoom\textcolor{white}{1}}
      & \textbf{MME$_{\rm EN}^{\rm rw}$} \\
      \midrule

      \rowcolor{gray!10}
      \multicolumn{5}{c}{\emph{MixOPD with standard OPD}} \\

      32
      & 52.26
      & 89.01
      & 56.92
      & 67.94 \\

      \rowcolor{cyan!10}
      64
      & \underline{53.25}
      & \underline{90.40}
      & \textbf{57.83}
      & \textbf{68.27} \\

      128
      & \textbf{53.33}
      & \textbf{91.10}
      & \underline{57.51}
      & \underline{68.05} \\

      \midrule
      \rowcolor{gray!10}
      \multicolumn{5}{c}{\emph{MixOPD with EOPD}} \\

      32
      & 52.67
      & 90.75
      & 58.66
      & \underline{69.31} \\

      \rowcolor{cyan!10}
      64
      & \textbf{53.99}
      & \textbf{92.50}
      & \textbf{59.76}
      & \textbf{69.98} \\

      128
      & \underline{53.66}
      & \underline{91.80}
      & \underline{59.41}
      & 69.00 \\

      \bottomrule
    \end{tabular}%
  }
  \hfill
  \resizebox{0.31\textwidth}{!}{%
    \begin{tabular}{l cccc}
      \toprule
      $M_{\rm c}$
      & \textbf{\textcolor{white}{1}TreeB\textcolor{white}{1}}
      & \textbf{\textcolor{white}{E}VStar\textcolor{white}{E}}
      & \textbf{\textcolor{white}{1}Zoom\textcolor{white}{1}}
      & \textbf{MME$_{\rm EN}^{\rm rw}$} \\
      \midrule

      \rowcolor{gray!10}
      \multicolumn{5}{c}{\emph{MixOPD with standard OPD}} \\

      32
      & 52.67
      & 87.61
      & \underline{57.08}
      & \underline{67.61} \\

      \rowcolor{cyan!10}
      64
      & \textbf{53.25}
      & \textbf{90.40}
      & \textbf{57.83}
      & \textbf{68.27} \\

      128
      & \underline{53.17}
      & \underline{89.88}
      & 56.21
      & 67.39 \\

      \midrule
      \rowcolor{gray!10}
      \multicolumn{5}{c}{\emph{MixOPD with EOPD}} \\

      32
      & \underline{53.17}
      & 90.92
      & 57.59
      & 68.13 \\

      \rowcolor{cyan!10}
      64
      & \textbf{53.99}
      & \textbf{92.50}
      & \underline{59.76}
      & \textbf{69.98} \\

      128
      & 52.76
      & \underline{92.15}
      & \textbf{60.28}
      & \underline{69.26} \\

      \bottomrule
    \end{tabular}%
  }
  \hfill
  \resizebox{0.31\textwidth}{!}{%
    \begin{tabular}{l cccc}
      \toprule
      $K$
      & \textbf{\textcolor{white}{1}TreeB\textcolor{white}{1}}
      & \textbf{\textcolor{white}{E}VStar\textcolor{white}{E}}
      & \textbf{\textcolor{white}{1}Zoom\textcolor{white}{1}}
      & \textbf{MME$_{\rm EN}^{\rm rw}$} \\
      \midrule

      \rowcolor{gray!10}
      \multicolumn{5}{c}{\emph{MixOPD with standard OPD}} \\

      32
      & 52.10
      & 90.23
      & \underline{56.92}
      & 67.04 \\

      64
      & \underline{52.76}
      & \textbf{90.58}
      & 56.53
      & \underline{67.99} \\

      \rowcolor{cyan!10}
      128
      & \textbf{53.25}
      & \underline{90.40}
      & \textbf{57.83}
      & \textbf{68.27} \\

      \midrule
      \rowcolor{gray!10}
      \multicolumn{5}{c}{\emph{MixOPD with EOPD}} \\

      32
      & 52.51
      & 90.92
      & 59.21
      & \underline{68.45} \\

      64
      & \textbf{54.16}
      & \underline{92.32}
      & \textbf{60.00}
      & 67.77 \\

      \rowcolor{cyan!10}
      128
      & \underline{53.99}
      & \textbf{92.50}
      & \underline{59.76}
      & \textbf{69.98} \\

      \bottomrule
    \end{tabular}%
  }
  \vspace{-1mm}
\end{table*}%

%% file: table/tab4.tex
\begin{table*}[h]
  \caption{Ablation of teacher-side privilege under standard OPD (\emph{left}) and EOPD (\emph{right}), where \texttt{Triv} gives the teacher the same inputs as the student; \texttt{Priv}$_{\rm V}$ highlights the refined evidence boxes in the teacher image, \texttt{Priv}$_{\rm T}$ conditions the teacher on the ground-truth answer, and \texttt{Priv}$_{\rm all}$ combines both privileges. Student inputs remain unprivileged in all settings.}
  \vspace{-2mm}
  \label{tab:4}
  \centering

  \resizebox{0.47\textwidth}{!}{%
    \begin{tabular}{l lllll}
      \toprule
      & \emph{mIoU}
      & \textbf{TreeB}
      & \textbf{VStar}
      & \textbf{Zoom}
      & \textbf{MME$_{\rm EN}^{\rm rw}$} \\
      \midrule

      Teacher
      & 0.37
      & 46.83
      & 88.13
      & 49.94
      & 66.97 \\

      \rowcolor{gray!10}
      Triv
      & 0.34\textcolor{red}{$_{-0.03}$}
      & 46.75\textcolor{gray}{$_{-0.08}$}
      & 87.61\textcolor{red}{$_{-0.52}$}
      & 46.87\textcolor{red}{$_{-3.07}$}
      & 65.71\textcolor{red}{$_{-1.26}$} \\

      \textbf{Priv}$_{\rm V}$
      & \underline{0.42}\textcolor{blue}{$_{+0.05}$}
      & \underline{50.70}\textcolor{blue}{$_{+3.87}$}
      & 88.83\textcolor{blue}{$_{+0.70}$}
      & 53.65\textcolor{blue}{$_{+3.71}$}
      & \underline{68.15}\textcolor{blue}{$_{+1.18}$} \\

      \textbf{Priv}$_{\rm T}$
      & 0.41\textcolor{blue}{$_{+0.04}$}
      & 50.04\textcolor{blue}{$_{+3.21}$}
      & \underline{89.18}\textcolor{blue}{$_{+1.05}$}
      & \underline{54.63}\textcolor{blue}{$_{+4.69}$}
      & 67.69\textcolor{blue}{$_{+0.72}$} \\

      \rowcolor{cyan!10}
      \textbf{Priv}$_{\rm all}$
      & \textbf{0.46}\textcolor{blue}{$_{+0.09}$}
      & \textbf{53.25}\textcolor{blue}{$_{+6.42}$}
      & \textbf{90.40}\textcolor{blue}{$_{+2.27}$}
      & \textbf{57.83}\textcolor{blue}{$_{+7.89}$}
      & \textbf{68.27}\textcolor{blue}{$_{+1.30}$} \\

      \bottomrule
    \end{tabular}%
  }
  \hfill
  \resizebox{0.47\textwidth}{!}{%
    \begin{tabular}{l lllll}
      \toprule
      & \emph{mIoU} & \textbf{TreeB} & \textbf{VStar} & \textbf{Zoom} & \textbf{MME$_{\rm EN}^{\rm rw}$}\\
      \midrule
      Teacher
      & 0.37 & 46.83 & 88.13 & 49.94 & 66.97 \\
      \rowcolor{gray!10}
      Triv
      & 0.37\textcolor{gray}{$_{ +0.00}$} & 47.74\textcolor{blue}{$_{ +0.91}$} & 87.96\textcolor{red}{$_{ -0.17}$} & 49.19\textcolor{red}{$_{ -0.75}$} & 67.34\textcolor{blue}{$_{ +0.37}$} \\
      Priv$_{\rm V}$
      & \underline{0.46}\textcolor{blue}{$_{ +0.09}$} & 51.19\textcolor{blue}{$_{ +4.36}$} & 90.92\textcolor{blue}{$_{ +2.79}$} & 58.46\textcolor{blue}{$_{ +8.52}$} & 67.98\textcolor{blue}{$_{ +1.01}$} \\
      Priv$_{\rm T}$
      & 0.42\textcolor{blue}{$_{ +0.05}$} & \underline{52.02}\textcolor{blue}{$_{ +5.19}$} & \underline{92.15}\textcolor{blue}{$_{ +4.02}$} & \underline{58.58}\textcolor{blue}{$_{ +8.64}$} & \underline{68.34}\textcolor{blue}{$_{ +1.37}$} \\
      \rowcolor{cyan!10}
      \textbf{Priv}$_{\rm all}$ & \textbf{0.48}\textcolor{blue}{$_{ +0.11}$} & \textbf{53.99}\textcolor{blue}{$_{ +7.16}$} & \textbf{92.50}\textcolor{blue}{$_{ +4.37}$} & \textbf{59.76}\textcolor{blue}{$_{ +9.82}$} & \textbf{69.98}\textcolor{blue}{$_{ +3.01}$} \\
      \bottomrule
    \end{tabular}%
  }
  \vspace{-1mm}
\end{table*}%

%% file: table/tab5.tex
\begin{minipage}[t]{0.28\linewidth}
  \centering
  \vspace{0pt}
  \captionof{table}{Results of EOPD under various threshold $\eta_H$.}
  \vspace{-2mm}
  \label{tab:5}
  \resizebox{\linewidth}{!}{%
    \begin{tabular}{l | cccc}
      \toprule
      $\eta_H$
      & \textcolor{white}{.}\emph{mIoU}\textcolor{white}{.}
      & \textbf{TreeB}
      & \textcolor{white}{.}\textbf{VStar}\textcolor{white}{.}
      & \textbf{Zoom} \\
      \midrule

      0.6
      & 0.37
      & 49.55
      & 87.78
      & 52.62 \\

      0.8
      & 0.38
      & 50.04
      & 88.48
      & 54.04 \\

      1.0
      & 0.40
      & 50.04
      & 88.66
      & \textbf{54.36} \\

      \rowcolor{cyan!10}
      1.2
      & \underline{0.42}
      & \textbf{51.52}
      & \textbf{89.70}
      & \textbf{54.36} \\

      1.4
      & \textbf{0.43}
      & \textbf{51.52}
      & \underline{89.18}
      & \underline{54.12} \\

      1.6
      & \underline{0.42}
      & \underline{51.44}
      & 88.31
      & 52.94 \\

      \bottomrule
    \end{tabular}%
  }
\end{minipage}%

%% file: sections/5_conclusion.tex
\vspace{-1mm}
\section{Conclusion} 
\vspace{-1mm}

We identify next-token distribution matching as the primary limitation of OPD in vision-centric reasoning. A chain-rule decomposition splits this objective into spatial agreement and a probability mass matching over spatially equivalent coordinate token sequences. The latter induces serialization-sensitive pressure on valid grounding spans. To address this, we present MixOPD, which uses \emph{Spatial Divergence} to reweight the distillation surrogate at coordinate tokens. We prove that this calibration attenuates the gradient on valid proposals while preserving it on spatially separated errors. Instantiated on standard OPD and EOPD, MixOPD improves grounding and reasoning across model families and scales, with stable training dynamics. More broadly, whenever a behavior admits many serializations, token-level matching distills the teacher's preference among them. We hope this work will motivate distillation objectives that consider behavior-level discrepancy beyond token-level divergence.

%% file: sections/apps/app_intro.tex
\clearpage

\section*{Appendix Overview}

\ovpanelhead{Appendix~\ref{app:A}}
\begin{ovpanel}
We discuss the mechanism and the design of MixOPD. \S\ref{app:A1} examines the geometry-selective mechanism of Theorem~\ref{thm:1} in practice, where \(160\mathrm{K}\) grounding spans recorded during training reproduce the monotone rotation of the analytic field. \S\ref{app:A2} compares teacher-forced constrained search (TFCS) against constrained beam search in both spatial fidelity and computational efficiency. \S\ref{app:A3} details the methodological choice behind the spatial divergence.
\end{ovpanel}

\ovpanelhead{Appendix~\ref{app:B}}
\begin{ovpanel}
We provide the training details. \S\ref{app:B1} describes the data corpus and the teacher-side privileges; \S\ref{app:B2} describes the training recipe; \S\ref{app:B3} details the hyperparameters; \S\ref{app:B4} gives the system prompt; and \S\ref{app:B5} gives pseudocode for TFCS and MixOPD, with the computation cost analysis.
\end{ovpanel}

\ovpanelhead{Appendix~\ref{app:C}}
\begin{ovpanel}
We provide the experimental setup, including the benchmarks (\S\ref{app:C1}), baselines (\S\ref{app:C2}), and evaluation protocol (\S\ref{app:C3}).
\end{ovpanel}

\ovpanelhead{Appendix~\ref{app:D}}
\begin{ovpanel}
We report the additional empirical results. \S\ref{app:D1} examines the generalization of MixOPD via cross-domain evaluation, which includes visual grounding and multi-image understanding. \S\ref{app:D2} presents the ablation results in visual privilege, teacher scale, invalid-span handling and methodological design. \S\ref{app:D3} pairs the comparisons with significance testing and cross-seed replication. \S\ref{app:D4} visualizes representative reasoning traces with per-position teacher entropy.
\end{ovpanel}

\ovpanelhead{Appendix~\ref{app:E}}
\begin{ovpanel}
We provide the complete analysis behind \S\ref{sec:3.1}--\S\ref{sec:3.3}. \S\ref{app:E1} constructs the box-level law and the implemented surrogates. \S\ref{app:E2} lifts coordinate decisions to evidence classes. \S\ref{app:E3} states the assumptions. \S\ref{app:E4} and \S\ref{app:E5} analyze the two KL orientations, proving Lem.~\ref{lem:1} and establishing the coverage barrier that the forward-KL term of EOPD supplies. \S\ref{app:E6} develops the spatial coefficient as a functional of the supervising law and bounds the error of its practical estimate, and \S\ref{app:E7} combines these into the guarantee that specializes to Thm.~\ref{thm:1}. 
\end{ovpanel}

\ovpanelhead{Appendix~\ref{app:F}}
\begin{ovpanel}
We collect the limitations and future work (\S\ref{app:F1}) and broader impacts (\S\ref{app:F2})
.
\end{ovpanel}

%% file: sections/apps/app_a/app_a.tex
\clearpage
\section{Discussion}
\label{app:A}

\input{sections/apps/app_a/app_a1}
\input{sections/apps/app_a/app_a2}
\input{sections/apps/app_a/app_a3}

%% file: sections/apps/app_a/app_a1.tex
\subsection{Geometry-Selective Calibration of Realized Coordinate Pressure}
\label{app:A1}

\begin{figure}[h]
	\centering
	\includegraphics[width=1\linewidth]{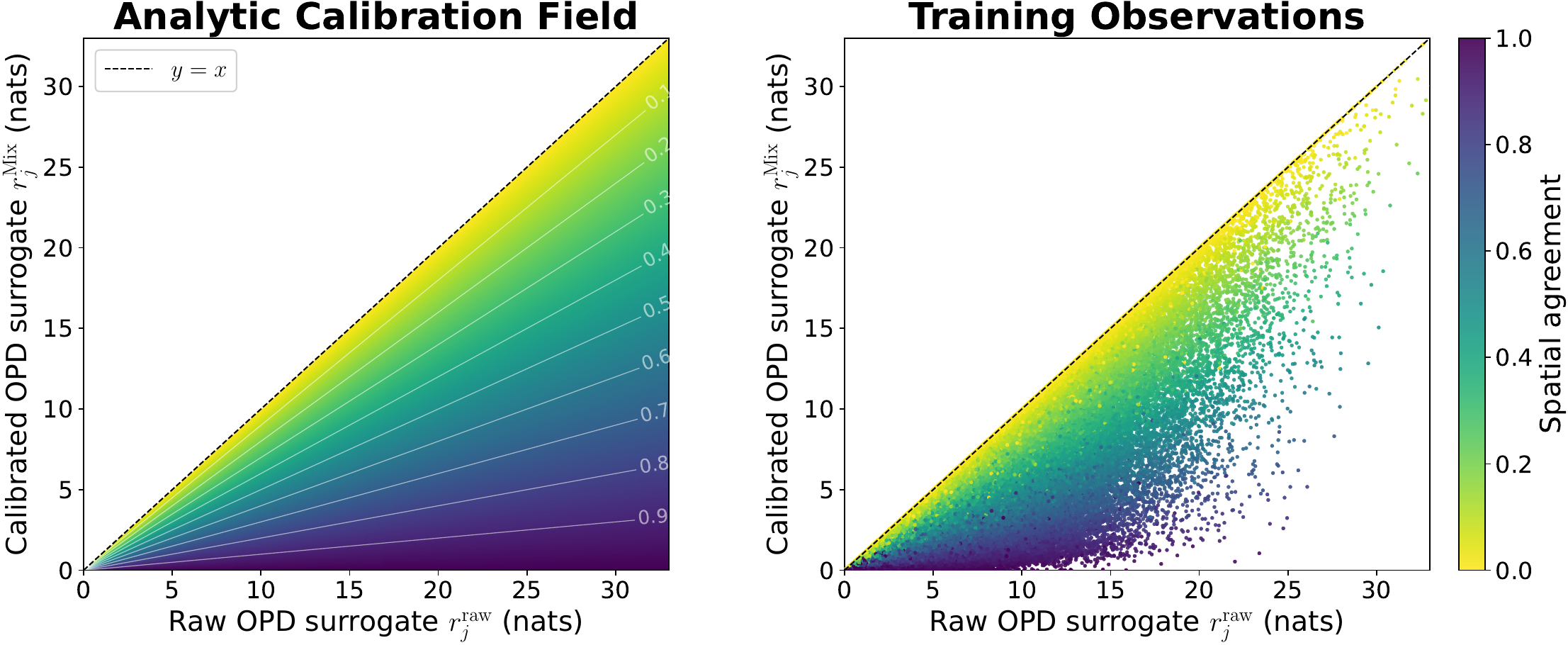}
    \caption{
    Geometry-selective calibration of realized coordinate pressure in MixOPD.
    \emph{Left:} the analytic field
    \(
    r_j^{\rm Mix}
    \!=\!
    \widehat\omega_{j,K}r_j^{\rm raw}
    \)
    for the unclipped OPD surrogate \(r_j^{\rm raw}\), colored by the spatial agreement
    \(
    1\!-\!\widehat\omega_{j,K}
    \).
    \(y\!=\!x\) marks no attenuation.
    \emph{Right:} \(160\mathrm{K}\) student grounding spans sampled throughout training,
    plotted as \(r_j^{\rm Mix}\) against \(r_j^{\rm raw}\) and colored by
    \(\operatorname{IoU}(b_j,\widehat b_j^{\rm MAP})\).
    \emph{The raw OPD surrogate is not a reliable proxy for student--teacher spatial agreement, whereas MixOPD's calibration aligns it with geometry.}
    }
	\label{fig:app1}
\end{figure}

By \Eqref{equ:3} and Cor.~\ref{cor:app2} (cf.\ Thm.~\ref{thm:1}), MixOPD rescales the raw OPD
surrogate \(r_j^{\rm raw}\) of each
grounding span by its \emph{detached} Spatial Divergence \(\widehat\omega_{j,K}\in[0,1]\):
\begin{tightEq}
\[
r_j^{\rm Mix}
:=
\widehat\omega_{j,K}\,r_j^{\rm raw},
\quad \textrm{where} \quad
r_j^{\rm raw}
:=
\log
\frac{
P_{\theta_{\rm old}}^{\mathcal I}(\tau(b_j)\mid\mathbf c_{a_j})
}{
P_{\rm tea}^{\mathcal I}(\tau(b_j)\mid\widetilde{\mathbf c}_{a_j})
}.
\]
\end{tightEq}
This relation defines the analytic field in Figure~\ref{fig:app1} (\emph{left}), where each ray of slope \(\widehat\omega_{j,K}\) corresponds to one level of expected student--teacher spatial
disagreement. As agreement rises and \(\widehat\omega_{j,K}\) falls, the ray rotates
monotonically from the diagonal \(y\!=\!x\) toward the horizontal axis, pinning valid proposals
near the axis (\(\widehat\omega_{j,K}\le\varepsilon\)) while keeping \(\Delta\)-separated errors
near the diagonal (\(\widehat\omega_{j,K}\ge\Delta\)).
To examine this mechanism from an empirical perspective, we record \(r_j^{\rm raw}\) and \(r_j^{\rm Mix}\) during MixOPD training on \(160\mathrm{K}\) realized, well-formed grounding spans with varying spatial agreement, measured by the IoU between each proposal \(b_j\) and the teacher's most probable box,
\begin{tightEq}
\[
\operatorname{IoU}(b_j,\widehat b_j^{\rm MAP}),
\qquad
\widehat b_j^{\rm MAP}
\in
\underset{
b\in\mathcal B_{\rm tea}^{K}
(\widetilde{\mathbf c}_{a_j})
}{
\arg\max
}
\;
\widehat P_{{\rm tea},K}^{\mathcal B}
\left(
b\mid\widetilde{\mathbf c}_{a_j}
\right),
\]
\end{tightEq}
which closely tracks \(1-\widehat\omega_{j,K}\) (correlation \(0.976\)). As shown in Figure~\ref{fig:app1} (\emph{right}), \emph{MixOPD reproduces the monotone rotation of the analytic field in practice, supplying the spatially aware credit assignment that standard OPD
lacks.} Specifically, points of the same color, \ie, spans with equal agreement, suffer largely different raw penalties \(r_j^{\rm raw}\) along a ray, while points with the same \(r_j^{\rm raw}\) cover a wide range of spatial agreement along a vertical slice. This is the serialization sensitivity exposed in Proposition~\ref{prop:1}. For a valid proposal,
the raw OPD surrogate decomposes additively as
\begin{tightEq}
\[
r_j^{\rm raw}
=
\underbrace{
\log\frac{P^{\mathcal Z}_{\theta_{\rm old}}(e)}{P^{\mathcal Z}_{\rm tea}(e)}
}_{\text{spatial}}
+
\underbrace{
\log\frac{P^{\mathcal I}_{\theta_{\rm old}}(\tau(b_j)\mid e)}{P^{\mathcal I}_{\rm tea}(\tau(b_j)\mid e)}
}_{\text{serialization}}.
\]
\end{tightEq}
The serialization term can dominate $r_j^{\rm raw}$ even when the spatial term is small, so a lower distillation loss does not imply better grounding precision (Figure~\ref{fig:7}). After calibration, darker points collapse toward the horizontal axis while lighter points remain near the diagonal. MixOPD thus suppresses serialization-driven pressure on valid grounding spans and retains correction on spans with high spatial disagreement.

%% file: sections/apps/app_a/app_a2.tex
\subsection{Fidelity and Efficiency of Teacher-Forced Constrained Search}
\label{app:A2}

TFCS differs from constrained beam search in two respects: candidate scoring and support
construction. We therefore compare TFCS with it in two stages, based on the spatial divergence
\(\widehat\omega_{j,K}\) they produce. First, to isolate scoring, we replace the factorized
scores of TFCS with candidate-specific autoregressive scores on the same candidate support.
Second, we compare TFCS with constrained beam search end-to-end, each on its own support.

\subsubsection{Setup}

We construct an offline set of $1{,}000$ well-formed grounding spans from $1{,}000$ distinct
images, balanced between single- and multi-region images. We use Qwen3-VL-8B-Instruct as the
student and Qwen3-VL-32B-Instruct as the teacher, with the search configuration of
Table~\ref{tab:app3}. We evaluate three procedures: TFCS, TFCS with autoregressive rescoring, and width-$128$ constrained beam search. We denote their spatial divergences by \(\widehat\omega_{j,K}\), \(\widehat\omega_{j,K}^{\rm AR}\), and \(\widehat\omega_{j,K}^{\rm beam}\), respectively. All of them share the same privileged prefix, realized span template, digit-only scoring convention, and geometric admissibility constraints. We report Lin's concordance correlation coefficient (CCC), the signed difference \(\Delta\omega\), and the mean absolute error (MAE) \(|\Delta\omega|\), where
\[
\Delta \omega_{\rm AR} := \widehat\omega_{j,K} - \widehat\omega_{j,K}^{\rm AR}
\quad\textrm{and}\quad
\Delta \omega_{\rm beam} := \widehat\omega_{j,K} - \widehat\omega_{j,K}^{\rm beam}.
\]
For the same-support comparison, we measure the total variation \(\Delta\widehat P\)
between the two normalized box distributions. For the end-to-end comparison, we measure the Jaccard index between the exact supports. Confidence intervals use $2{,}000$ image-level
bootstrap replicates.

\subsubsection{Spatial Fidelity}

\begin{figure*}[h]
    \centering
    \includegraphics[width=\textwidth]{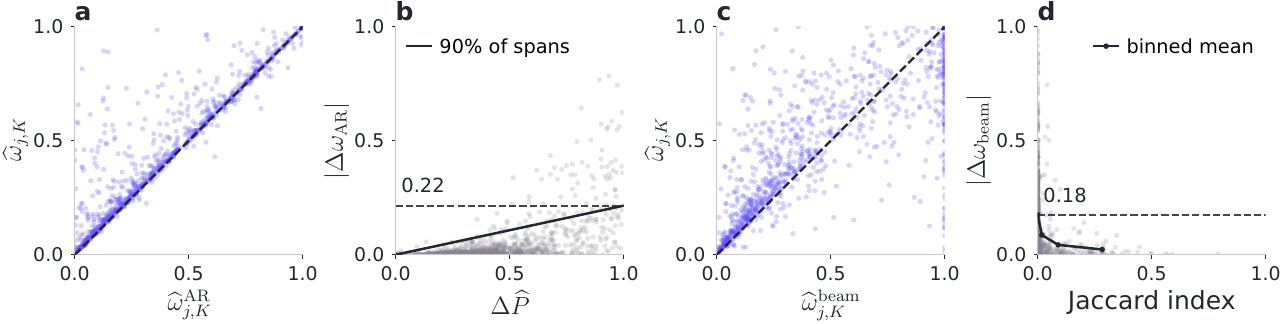}
    \caption{Fidelity of teacher-forced constrained search over $999$ paired spans (one TFCS case falls back and is excluded). Dashed diagonals in \textbf{(a)} and \textbf{(c)} denote exact agreement.
    \textbf{(a)} TFCS against autoregressive rescoring on the identical retained support. The two spatial divergences agree closely (CCC $0.930$, MAE $0.049$).
    \textbf{(b)} The gap in \textbf{(a)} against the total variation \(\Delta\widehat P\) between the two box distributions. Largely different box distributions (\ie, mean $\Delta\widehat P\!=\!0.45$) still induce nearly the same divergence (\ie, mean $|\Delta\omega_{\rm AR}|\!=\!0.049$), with $90\%$ of the spans below the ray.
    \textbf{(c)} TFCS against width-$128$ constrained beam search, each on its own support. The two remain in substantial agreement (CCC $0.759$, MAE $0.144$).
    \textbf{(d)} The gap in \textbf{(c)} against the overlap of the two retained supports. It falls from $0.18$ on the $725$ spans with disjoint supports to $0.02$ beyond a Jaccard index of $0.15$, placing the residual disagreement in candidate construction.
    }
    \label{fig:app2}
\end{figure*}

As shown in Figure~\ref{fig:app2}(a), on the identical candidate support, TFCS closely reproduces the spatial divergence obtained by candidate-specific autoregressive rescoring, attaining a CCC of $0.930$ and an MAE of $0.049$ with a $95\%$ confidence interval of $[0.043,0.056]$. More importantly, Figure~\ref{fig:app2}(b) shows that the two normalized box distributions differ by $0.453$ in mean total variation $\Delta\widehat P$, whereas the spatial divergences they induce differ by only $0.049$. Allowing both scoring and support construction to differ, TFCS still tracks the spatial divergence produced by width-$128$ beam search, attaining a CCC of $0.759$ and an MAE of $0.144$ with a $95\%$ confidence interval of $[0.133,0.155]$, as illustrated in Figure~\ref{fig:app2}(c). Their mean spatial divergences are $0.460$ and $0.452$, giving a mean
$\Delta\omega_{\rm beam}$ of only $+0.008$ with a $95\%$ confidence interval of $[-0.006,0.022]$. This agreement holds even though the Jaccard index of their retained box sets is only $0.027$.
Figure~\ref{fig:app2}(d) locates this residual: the gap falls monotonically from $0.175$ on the $725$ spans with disjoint supports to $0.023$ once the Jaccard index exceeds $0.15$. Together with the much smaller same-support error ($0.049$ versus $0.144$), this attributes the remaining discrepancy to candidate construction rather than to factorized scoring.

\subsubsection{Computational Efficiency}

\input{table/tab_app1}

TFCS reuses the single teacher-forcing pass required by OPD and eliminates candidate-specific teacher forwards. In contrast, beam search requires one prefill and an average of $14.5$ decoding rounds per grounding span, each operating over $128$ beam states. Across $8{,}000$ offline student rollouts, the number of grounding spans is $J=4.6$ on average and $J=14$ at the $90$th percentile. Consequently, beam search requires approximately $71$ teacher forward rounds for an average rollout and $217$ at the $90$th percentile, compared with zero additional rounds for TFCS, as reported in Table~\ref{tab:app1}. In our implementation, TFCS instead enumerates candidates on the CPU, taking under $0.01$ seconds per span on a single core of an AMD EPYC 9K84, against $71$ seconds per span for beam search with the teacher sharded over $4\times$NVIDIA H20 GPUs. TFCS thereby reduces span-wise search overhead by over three orders of magnitude, making spatial calibration practical in online training.

%% file: table/tab_app1.tex
\begin{table}[h]
  \centering
  \footnotesize
  \caption{Additional search cost beyond rollout-level teacher-forcing pass. \emph{Rounds} denote candidate-conditioned teacher forward rounds. The \emph{Mean} and \emph{P90 rollout} columns multiply the \emph{Rounds/span} by the mean ($J\!=\!4.6$) and $90$th-percentile ($J\!=\!14$) number of grounding spans per rollout.}
  \label{tab:app1}
  \begin{tabular*}{\columnwidth}{@{\extracolsep{\fill}}lcccc@{}}
    \toprule
    Method & Rounds/span & Mean rollout & P90 rollout & Measured time/span \\
    \midrule
    TFCS & $0$ & $0$ & $0$ & $\sim 0.01$ s \\
    Beam Search & $\sim 15.5$ & $\sim 71$ & $\sim 217$ & $\sim 71$ s \\
    \bottomrule
  \end{tabular*}
\end{table}%

%% file: sections/apps/app_a/app_a3.tex
\subsection{Robustness of Spatial Divergence}
\label{app:A3}

To further illustrate the advantage of Spatial Divergence over the simpler alternatives in~\S\ref{sec:3.2}, we provide qualitative, quantitative, and end-to-end comparisons in this part.
For each student grounding proposal \(b_j\) and its teacher-supported box distribution \(\widehat P_{{\rm tea},K}^{\mathcal B}\), three formulations of their discrepancy are given by:
\[
\def\braceDepth{\vphantom{\mathbb E_{b\sim\widehat P_{{\rm tea},K}^{\mathcal B}}}}
\def\labelHeight{\vphantom{\widehat\omega_{j,K}}}
\underbrace{\braceDepth 1-\operatorname{IoU}\!\left(b_j,\widehat b_j^{\rm MAP}\right)}
_{\textrm{mode}\labelHeight},
\qquad
\underbrace{\braceDepth\mathbb E_{b\sim U}\!\left[1-\operatorname{IoU}(b_j,b)\right]}
_{\textrm{uniform}\labelHeight},
\qquad
\underbrace{\braceDepth\mathbb E_{b\sim\widehat P_{{\rm tea},K}^{\mathcal B}}
\!\left[1-\operatorname{IoU}(b_j,b)\right]}
_{\textrm{expectation}\labelHeight},
\]
where \(\widehat b_j^{\rm MAP}\) is the teacher's most probable box, and \(U\) is uniform over the retained set \(\mathcal B_{\rm tea}^{K}\). Intuitively, \emph{mode} keeps the most probable box but discards its alternatives; \emph{uniform} keeps the alternatives but discards their probabilities; \emph{expectation} (\ie, spatial divergence) keeps both.

\subsubsection{Setup}

To assess the three formulations, we sample student rollouts throughout training and use a VLM judge to match each realized grounding span to the annotated region it targets in context. This yields \(69{,}627\) matched spans from \(29{,}199\) distinct images. For each span, we examine whether the spatial divergence produced by each formulation, \ie, \(\widehat\omega_{j,K}^{\rm mode}\), \(\widehat\omega_{j,K}^{\rm unif}\) and \(\widehat\omega_{j,K}^{\rm exp}\), faithfully tracks the spatial validity implied by that region. Formally, we write \(b_j^\star\) for the matched region, \(\{b_{j,k}\}_k\) for the retained teacher-supported boxes, and \(d_{\rm J}\!=\!1-\operatorname{IoU}\) for the Jaccard distance. We measure the spatial validity of each span by its disagreement with the matched region, \(d_j^{\rm stu}\!=\!d_{\rm J}(b_j,b_j^\star)\). Then, we quantify the reliability of the teacher supervision by the same disagreement for the teacher's most probable box, \(d_j^{\rm tea}\!=\!d_{\rm J}(\widehat b_j^{\rm MAP},b_j^\star)\), to further investigate how the effectiveness of the three formulations changes under supervision of varying reliability. Additionally, the geometric selectivity \(S_j^{\rm geo}\!=\!\operatorname{Std}_{k}\big[d_{\rm J}(b_{j,k},b_j^\star)\big]\) measures how much the retained boxes differ in quality: a large value means their quality is uneven, whereas a small value means they provide nearly equivalent supervision. Finally, we score a formulation \(f\!\in\!\{{\rm mode},{\rm unif}\}\) by its excess error
\[
\delta_j^{f}=
|\widehat\omega_{j,K}^{f}-d_j^{\rm stu}|
-
|\widehat\omega_{j,K}^{\rm exp}-d_j^{\rm stu}|,
\]
so \(\delta_j^{f}>0\) favors expectation.

\subsubsection{Qualitative Comparison} 

\begin{figure*}[h]
    \centering
    \includegraphics[width=1\textwidth]{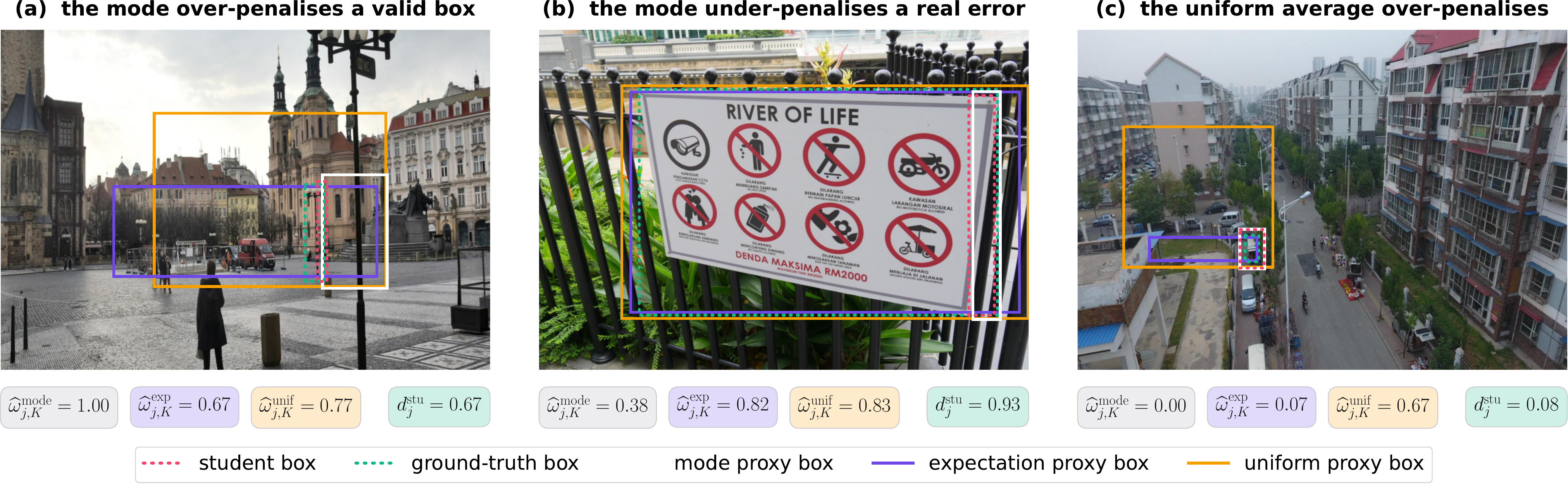}
    \caption{Visualization of three formulations in typical scenarios. The \emph{mode proxy} is the teacher's most probable box; the \emph{expectation} and \emph{uniform} proxies are the smallest rectangles holding $90\%$ of their respective distributions over the retained boxes. Values give the spatial divergence each formulation produces against the target $d_j^{\rm stu}$.
    }
    \label{fig:app3}
\end{figure*}

Figure~\ref{fig:app3} illustrates three typical failure scenarios of the two alternatives. Mode fails whenever the teacher's most probable box is wrong. When the student box is spatially valid but the MAP box is unreliable, mode over-penalizes a valid proposal: in Figure~\ref{fig:app3}(a), the MAP box sits farther from the ground-truth box than the student box does, so mode yields \(1.00\) against the target \(d_j^{\rm stu}\!=\!0.67\). When both boxes are invalid, mode cannot tell correct agreement from \emph{shared} error: in Figure~\ref{fig:app3}(b), the student and MAP boxes are similarly misplaced, agreeing with each other while both lying far from the ground-truth box, so mode yields only \(0.38\) against \(d_j^{\rm stu}\!=\!0.93\). Uniform fails in the opposite direction. When both boxes are spatially valid, uniform overweights the teacher's long-tail boxes and thus over-penalizes a valid proposal: in Figure~\ref{fig:app3}(c), the student and MAP boxes are nearly identical and both accurate (\(d_j^{\rm stu}\!=\!0.08\)), yet weighting the retained boxes equally stretches the uniform proxy across the whole scene and inflates its value from \(0.07\) under expectation to \(0.67\).

\subsubsection{Quantitative Comparison} 

\begin{figure*}[h]
    \centering
    \includegraphics[width=1\textwidth]{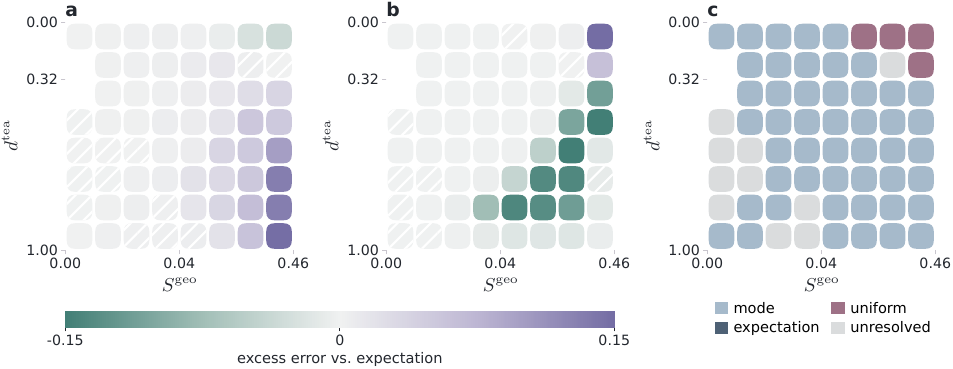}
    \caption{Quantitative comparisons between the three formulations under varying teacher reliability \(d_j^{\rm tea}\) and geometric selectivity \(S_j^{\rm geo}\). All three panels share one $8\!\times\!8$ equal-frequency grid. \textbf{(a)} and \textbf{(b)} The mean \(\delta_j^{\rm mode}\) and \(\delta_j^{\rm unif}\) in each cell, on a shared scale fixed to $[-0.15,0.15]$. Hatching marks intervals containing zero. \textbf{(c)} The formulation with the largest MAE, colored only where it is the unique worst in at least $95\%$ of $1{,}000$ bootstrap resamples over images. Gray marks unresolved ranks and white marks cells with insufficient support.
    }
    \label{fig:app4}
\end{figure*}

To quantify these failure scenarios, we partition the matched spans by teacher reliability \(d_j^{\rm tea}\) and geometric selectivity \(S_j^{\rm geo}\), and report their mean \(\delta_j^{\rm mode}\) and \(\delta_j^{\rm unif}\), as shown in Figure~\ref{fig:app4}. In general, the three formulations are comparable where \(S_j^{\rm geo}\) is small (\eg, \(\!\le\! 0.04\)). This is because the retained boxes provide almost equal spatial supervision in these cases; thus, how they are aggregated has little effect on the resulting spatial divergence.
The alternatives separate from expectation only as \(S_j^{\rm geo}\) grows. Notably, mode and uniform fail in complementary regimes of \(d_j^{\rm tea}\), as shown in Figure~\ref{fig:app4}(a) and (b). Specifically, expectation significantly improves on mode in \(74.2\%\) of the supported cells, and its margin widens as the MAP box becomes less reliable: once that box is itself misplaced, only the remaining candidates can correct it. Expectation significantly improves on uniform in \(4\) cells, where the most probable box can be trusted (\(d_j^{\rm tea}\!\le\!0.32\)) and weighting the retained boxes by their probability therefore pays off. Most importantly, \emph{expectation is never the worst of the three under varying teacher reliability and geometric selectivity}, as reported in Figure~\ref{fig:app4}(c). This matters for training, where neither \(d_j^{\rm tea}\) nor \(S_j^{\rm geo}\) is observable: we cannot pick the best formulation for each span, only one that is never the worst.

\subsubsection{End-to-end Comparison}

\input{table/tab_app2}

Beyond the above analysis, we directly perform end-to-end comparisons of the three formulations on Qwen3-VL 4B. As shown in Table~\ref{tab:app2}, the distribution-based formulations (\ie, \emph{uniform} and \emph{expectation}) outperform \emph{mode} on the fine-grained tasks. \emph{Expectation} improves on \emph{mode} on all 6 fine-grained benchmarks under OPD, by \(+1.57\) on TreeBench, \(+1.74\) on VStar, and \(+1.42\) on HR\(_{\rm 8K}\), and on 5/6 under EOPD, by \(+1.70\) on Zoom and \(+1.39\) on VStar. Even \emph{uniform} that discards the probability information already beats \emph{mode} on 5/6 under OPD. 
We attribute this to the scale of the intended evidence: these regions are small, so the teacher sometimes fails to resolve their content even when the corresponding visual privilege is supplied, and its most probable box becomes unreliable. Keeping the long tail lets the distribution correct that box and gives the student policy a more accurate spatial calibration.
This advantage narrows on the general-purpose tasks. \emph{Mode} leads \emph{uniform} on 7/8 benchmark--framework pairs, and is slightly better than \emph{expectation} on MMStar under OPD and on HR\(_{\rm 8K}\), MME\(_{\rm EN}^{\rm rw}\), and CV-B under EOPD. 
A plausible explanation is that the intended evidence is more salient in these settings, so the privileged teacher already places its most probable box well and the tail boxes have less to
correct.
Even so, \emph{expectation} ranks first or second in 19/20 benchmark--framework pairs, the single
exception being CV-B under EOPD. This is consistent with the qualitative and statistical
analyses above: expectation exhibits strong robustness and provides stable training dynamics across varying teacher reliability and geometric selectivity.

%% file: table/tab_app2.tex
\begin{table*}[h]
  \caption{End-to-end comparisons of the three formulations under OPD/EOPD on Qwen3-VL 4B. Bold and underlining indicate the best and second-best results within each group, respectively.}
  \vspace{-2mm}
  \label{tab:app2}
  \centering
  \newlength{\bwapp}\settowidth{\bwapp}{\textbf{MME$_{\rm CN}^{\rm rw}$}}
  \newcommand{\bhapp}[1]{\makebox[\bwapp][c]{#1}}
  \resizebox{\textwidth}{!}{%
    \begin{tabular}{llcccccccccc}
      \toprule
      \multirow{2.5}{*}{\textbf{Method}}
      & \multirow{2.5}{*}{\shortstack[l]{\textbf{Formulation}}}
      & \multicolumn{6}{c}{\textbf{Fine-Grained Visual Tasks}}
      & \multicolumn{4}{c}{\textbf{General-Purpose Visual Tasks}} \\
      \cmidrule(lr){3-8} \cmidrule(lr){9-12}
      & &
      \bhapp{\emph{mIoU}}
      & \bhapp{\textbf{TreeB}}
      & \bhapp{\textbf{VStar}}
      & \bhapp{\textbf{Zoom}}
      & \bhapp{\textbf{HR}$_{\rm 4K}$}
      & \bhapp{\textbf{HR}$_{\rm 8K}$}
      & \bhapp{\textbf{MME$_{\rm CN}^{\rm rw}$}}
      & \bhapp{\textbf{MME$_{\rm EN}^{\rm rw}$}}
      & \bhapp{\textbf{MMStar}}
      & \bhapp{\textbf{CV-B}} \\
      \midrule

      OPD
      & --
      & 0.26
      & 47.00
      & 84.29
      & 49.19
      & \underline{81.08}
      & 75.67
      & 64.04
      & 67.46
      & 70.22
      & 85.60 \\

      \rowcolor{gray!10}
      MixOPD
      & Mode
      & \underline{0.42}
      & 49.46
      & 87.96
      & \underline{55.27}
      & 80.63
      & 77.96
      & \underline{65.06}
      & \underline{68.45}
      & \textbf{70.80}
      & \underline{87.17} \\

      \rowcolor{gray!10}
      MixOPD
      & Uniform
      & \textbf{0.45}
      & \underline{49.80}
      & \underline{88.13}
      & 55.07 
      & 80.96 
      & \underline{78.96}
      & 64.49 
      & 67.90 
      & 70.18 
      & 86.93 
      \\
      
      \rowcolor{cyan!10}
      MixOPD
      & Expectation
      & \textbf{0.45}
      & \textbf{51.03}
      & \textbf{89.70}
      & \textbf{55.38}
      & \textbf{81.42}
      & \textbf{79.38}
      & \textbf{66.18}
      & \textbf{68.67}
      & \underline{70.42}
      & \textbf{87.91} \\

      \midrule[\heavyrulewidth]

      EOPD
      & --
      & 0.39
      & 49.79
      & 89.18
      & 53.49
      & 81.88
      & 78.25
      & 64.96
      & 67.69
      & 70.29
      & 88.43 \\

      \rowcolor{gray!10}
      MixOPD
      & Mode
      & 0.43
      & 51.28
      & 89.53
      & 54.79
      & \underline{81.96}
      & \textbf{79.34}
      & \underline{66.55}
      & \textbf{69.01}
      & 70.89
      & \textbf{90.05} \\

      \rowcolor{gray!10}
      MixOPD
      & Uniform
      & \underline{0.44}
      & \underline{51.93}
      & \underline{90.23} 
      & \underline{56.21}
      & 81.34 
      & 78.58 
      & 66.04 
      & 68.78 
      & \underline{71.40}
      & \underline{89.53} \\
      
      \rowcolor{cyan!10}
      MixOPD
      & Expectation
      & \textbf{0.45}
      & \textbf{52.18}
      & \textbf{90.92}
      & \textbf{56.49}
      & \textbf{82.83}
      & \underline{78.79}
      & \textbf{67.65}
      & \underline{68.84}
      & \textbf{71.58}
      & 89.37 \\

      \bottomrule
    \end{tabular}%
  }
\end{table*}%

%% file: sections/apps/app_b/app_b.tex
\clearpage
\section{Implementation Details}
\label{app:B}

\input{sections/apps/app_b/app_b1}
\input{sections/apps/app_b/app_b2}
\input{sections/apps/app_b/app_b3}
\input{sections/apps/app_b/app_b4}
\input{sections/apps/app_b/app_b5}

%% file: sections/apps/app_b/app_b1.tex
\vspace{-1mm}
\subsection{Training Data}
\vspace{-1mm}
\label{app:B1}

\begin{figure}[h]
    \centering
    \includegraphics[width=\linewidth]{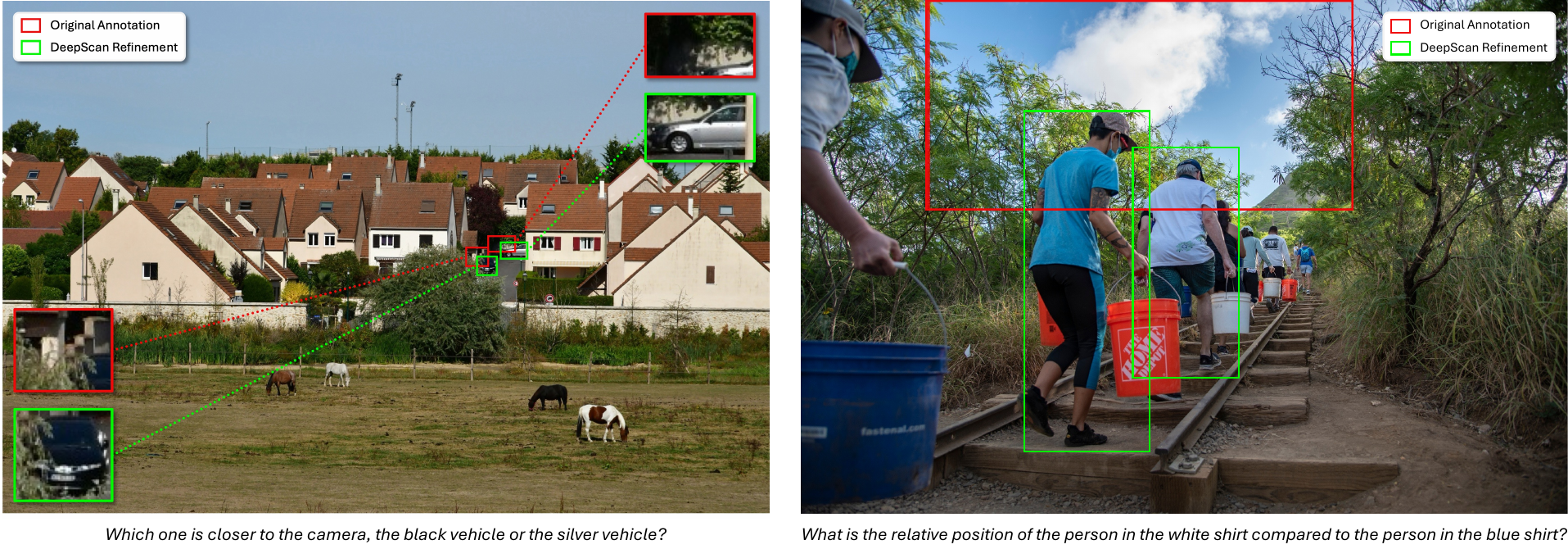}
    \caption{Illustration of annotation refinement for TreeVGR-RL
    (\emph{left}) and ZwZ-RL-VQA (\emph{right}).}
    \label{fig:app5}
\end{figure}

\textbf{Data Curation.} We construct the training corpus from \textbf{TreeVGR-RL-37K}~\cite{wang2025traceable} and \textbf{ZwZ-RL-VQA}~\cite{wei2026zooming}, both of which target challenging visual understanding in high-resolution imagery. We first conduct a stringent leakage audit against all evaluation benchmarks, with particular attention to \emph{V*Bench}, using dual-hash de-duplication over image content and queries. This filtering yields approximately 145K samples. TreeVGR-RL-37K annotates each sample with boxes for its supporting visual evidence, whereas ZwZ-RL-VQA provides the image region supporting the ground-truth answer. We employ \emph{DeepScan}~\cite{li2026deepscan}, a plug-and-play visually grounded reasoning agent instantiated with Qwen3-VL-8B-Instruct~\cite{bai2511qwen3}, to refine the retained evidence annotations from both datasets, as illustrated in Figure~\ref{fig:app5}.

\begin{figure*}[h]
    \centering
    \includegraphics[width=\linewidth]{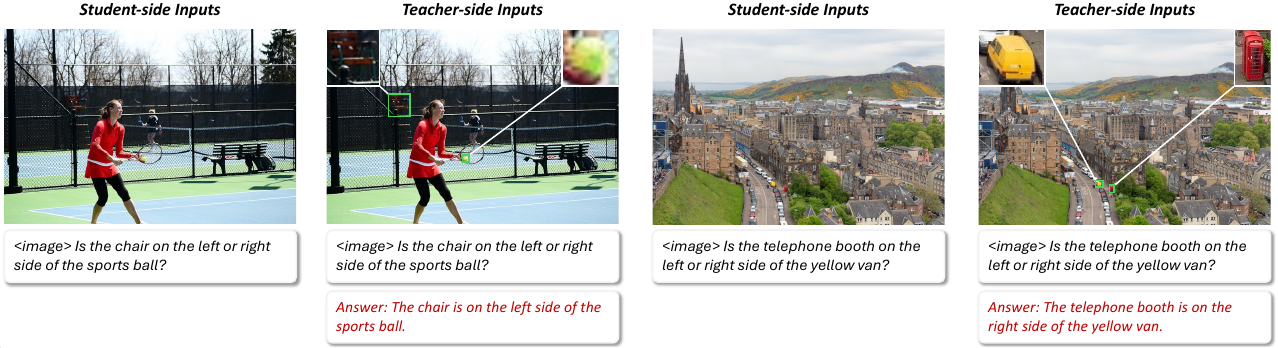}
    \caption{Illustration of student- and teacher-side inputs. The teacher receives the original image with the highlighted evidence regions. The zoomed-in views are shown only for visualization. 
    }
    \label{fig:app6}
\end{figure*}

\textbf{Construction of Privilege.} We then construct the two teacher-side privileges that form the teacher context. For the visual privilege, we highlight the refined evidence boxes in light green on the original image; for the logical privilege, we concatenate the question with its ground-truth answer (Figure~\ref{fig:app6}). These inputs instantiate \(\xi_t^{\rm V}\) and \(\xi_t^{\rm T}\), respectively, in the privileged teacher context
\(
\widetilde{\mathbf c}_t
=
(\mathbf c_t,\xi_t^{\rm V},\xi_t^{\rm T})
\).

\begin{figure*}[h]
    \centering
    \includegraphics[width=\linewidth]{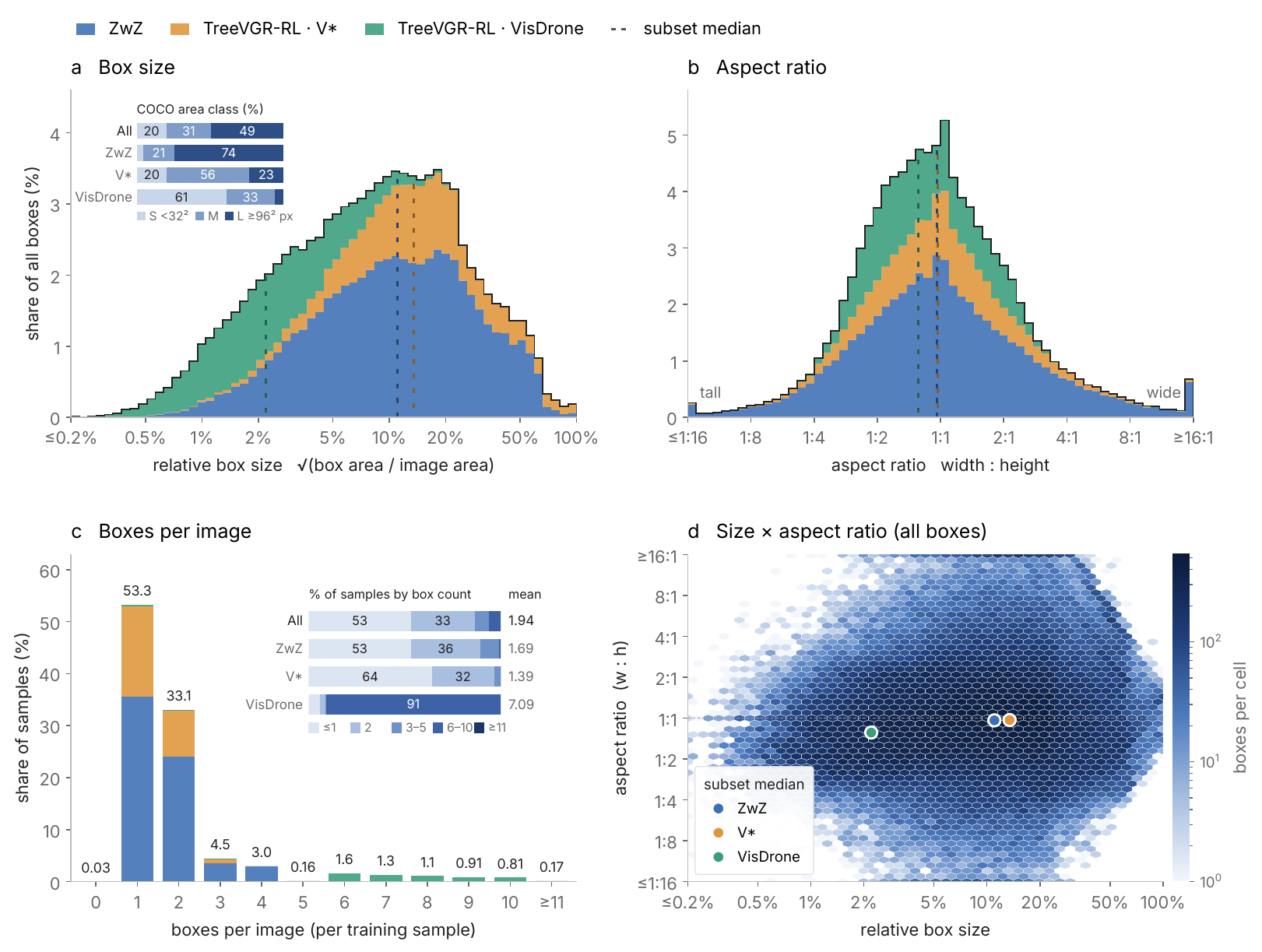}
    \caption{Distribution of visual privilege in training data, covering $\sim$280k boxes from 145k samples.
}
    \label{fig:app7}
\end{figure*}

\textbf{Distribution of Visual Privilege.}
We analyze the sizes, aspect ratios, and per-sample counts of all $\sim$280k evidence boxes in our training data, as shown in Figure~\ref{fig:app7}. Specifically, small, medium, and large boxes account for 20\%, 31\%, and 49\% under the COCO area criteria. VisDrone, V*, and ZwZ predominantly contribute small, medium, and large boxes, respectively. Aspect ratios peak near $1:1$, with most boxes having aspect ratios between $1:4$ and $4:1$ and tails extending to very tall ($\leq 1:16$) and very wide ($\geq 16:1$) boxes. Most samples contain one or two boxes (86.4\%), averaging 1.94 boxes per sample, whereas VisDrone provides denser annotations, averaging 7.09 boxes per sample.

%% file: sections/apps/app_b/app_b2.tex
\subsection{Training Recipe}
\label{app:B2}

All variants are initialized directly from Qwen3-VL-4B/8B-Instruct~\cite{bai2511qwen3}
or InternVL3.5-8B-Instruct~\cite{wang2025internvl3}, without a separate
cold-start stage. We train with VeRL~\cite{sheng2024hybridflow} and FSDP, using
vLLM 0.11.0~\cite{kwon2023efficient} for rollout generation. For all OPD-based
variants we use a frozen Qwen3-VL-32B-Instruct teacher for the Qwen3-VL
students and a frozen InternVL3.5-14B-Instruct teacher for the InternVL3.5
student, conditioned on the visual and
logical privileges of Appx.~\ref{app:B1}. Both teacher and student use the
grounded reasoning prompt of Appx.~\ref{app:B4}.

Since the privileged inputs alter the teacher's multimodal prefix, we construct its input IDs, position IDs, and attention masks independently at every step rather than reusing the student-side tensors. Besides, student rollouts are always sampled from \(\pi_{\theta_{\rm old}}\) under the \emph{unprivileged} context \(\mathbf c_t\); the teacher only scores those rollouts under \(\widetilde{\mathbf c}_t\).
For the two RLVR baselines we use VeRL's GRPO~\cite{guo2025deepseekr1} and DAPO~\cite{yu2026dapo} implementations, with a verifiable
reward in both accuracy and grounding precision. Specifically, a frozen Qwen3-VL-32B-Instruct judge conditioned on the ground-truth answer supplies the binary accuracy term, and the \emph{dual IoU}~\cite{li2026perceptual} of all valid predicted boxes against the ground-truth annotations supplies the grounding precision. GRPO keeps VeRL's symmetric clipping, dual clipping, and \texttt{low\_var\_kl} (K3) reference penalty against a frozen copy of the initialization; DAPO removes the reference KL, adopts asymmetric Clip-Higher, and enables accuracy-based dynamic group filtering with overlong reward shaping disabled. All clipping radii, dual-clip thresholds, and sampling settings are listed in Table~\ref{tab:app3}.

%% file: sections/apps/app_b/app_b3.tex
\subsection{Hyperparameters}
\label{app:B3}

\input{table/tab_app3}

\textbf{Optimizer.} All variants share a single optimizer configuration:
AdamW~\cite{loshchilov2017decoupled} with \((\beta_1,\beta_2)=(0.9,0.999)\),
weight decay \(0.01\), and gradient-norm clipping at \(1.0\). The learning
rate warms up linearly to \(1\times10^{-6}\) over the first \(3\%\) of
optimizer steps and stays constant thereafter.

\textbf{Sampling.} Each rollout batch contains 256 prompts and is split into PPO minibatches of 32 groups. We sample 1 response per prompt for OPD, EOPD, and MixOPD, and 8 responses per prompt for GRPO and DAPO. All variants use a global mean over valid response tokens. DAPO generates 768 prompt groups per sampling batch, dynamically retains 256 nondegenerate groups according to binary accuracy, and allows at most four generation batches to fill an update batch.

\textbf{RLVR.} GRPO estimator normalizes group rewards by their standard deviation with \(\epsilon_{\rm adv}=10^{-6}\), and the entropy-bonus coefficient is zero. GRPO uses \(\epsilon_{\rm clip}=0.2\), dual-clip threshold \(C_{\rm GRPO}=3.0\), and a \texttt{low\_var\_kl} reference loss with \(\beta=0.01\). DAPO uses \((\epsilon_{\rm low},\epsilon_{\rm high})=(0.2,0.28)\), \(C_{\rm DAPO}=10.0\), and no KL term in either the reward or actor loss. The overlong penalty is disabled.

\textbf{OPD.} The sampled teacher--student log-ratio is clipped with \(C_A\!=\!10\), and the PPO likelihood ratio uses \(\epsilon_{\rm clip}\!=\!0.2\). For EOPD variants, we set \(\lambda_{\rm F}\!=\!1.0\) and add the FKL term when the full-vocabulary teacher entropy exceeds \(\eta_H\!=\!1.2\) nats. The teacher target is renormalized over its Top-\(L\) support with \(L\!=\!64\). The teacher-forced constrained search uses \(V\!=\!64\), \(M_{\rm c}\!=\!64\), \(K\!=\!128\), and \(s_{\min}\!=\!16\).  

Each retained rollout batch is traversed once for policy updates. All policies are trained for one pass over the training set on \(16\times\) NVIDIA H800 80GB GPUs. Table~\ref{tab:app3} summarizes the key configuration.

%% file: table/tab_app3.tex
\begin{table}[h]
  \centering
  \caption{Training hyperparameters for MixOPD and the reproduced baselines.
  Method-specific settings are indicated explicitly.}
  \label{tab:app3}
  \resizebox{\linewidth}{!}{%
    \begin{tabular}{@{}l @{\hskip 0.10in} r
                      @{\hskip 0.18in} l
                      @{\hskip 0.10in} r@{}}
      \toprule
      \textbf{Hyperparameter} & \textbf{Value}
      & \textbf{Hyperparameter} & \textbf{Value} \\
      \midrule
      \multirow{2}{*}{Student policy}
      & Qwen3-VL-4B/8B
      & \multirow{2}{*}{Teacher (OPD-based)}
      & Qwen3-VL-32B \\
      & InternVL3.5-8B
      &
      & InternVL3.5-14B \\
      Training framework
      & VeRL/FSDP
      & Rollout engine
      & vLLM 0.11.0 \\
      Verifiable reward (GRPO/DAPO)
      & Acc. $+$ dual IoU
      & Optimizer
      & AdamW \\
      $\beta_1,\beta_2$
      & $0.9,\,0.999$
      & Weight decay
      & $0.01$ \\
      Peak learning rate
      & $1\times10^{-6}$
      & LR schedule
      & 3\% warm-up; constant \\
      Rollout batch
      & 256
      & PPO minibatch
      & 32 \\
      PPO clip $\epsilon_{\rm clip}$ (OPD-based)
      & $0.2$
      & PPO epochs
      & 1 \\
      Rollouts / prompt (OPD-based)
      & 1
      & Rollouts / prompt (GRPO/DAPO)
      & 8 \\
      Sampling temperature
      & $1.0$
      & Sampling top-$p$
      & $1.0$ \\
      Max prompt length
      & 11{,}264
      & Max response length
      & 1{,}024 \\
      Advantage $\epsilon_{\rm adv}$
      & $1\times10^{-6}$
      & RL loss aggregation
      & Valid-token mean \\
      GRPO clip $(\epsilon_-,\epsilon_+,c)$
      & $(0.2,0.2,3)$
      & DAPO clip $(\epsilon_-,\epsilon_+,c)$
      & $(0.2,0.28,10)$ \\
      GRPO KL loss
      & $\beta=0.01$; K3
      & DAPO KL (reward/loss)
      & Disabled \\
      GRPO reference
      & Frozen initial student
      & DAPO dynamic sampling
      & $3\times$ gen.; acc.; max 4 \\
      RL entropy bonus
      & $0$
      & DAPO overlong shaping
      & Disabled \\
      Sampled-log-ratio radius $C_A$
      & 10
      & Entropy threshold $\eta_H$
      & $1.2$ nats \\
      Additive FKL weight $\lambda_{\rm F}$
      & $1.0$
      & FKL target support $L$
      & 64 \\
      Search shortlist $V$
      & 64
      & Position-wise partial-value cap $M_{\rm c}$
      & 64 \\
      Minimum side $s_{\min}$
      & 16
      & Maximum retained boxes $K$
      & 128 \\
      Rollout tensor parallelism
      & 8
      & Actor sequence parallelism
      & 2 \\
      Gradient clipping
      & $1.0$
      & Training epochs
      & 1 \\
      \bottomrule
    \end{tabular}%
  }
\end{table}%

%% file: sections/apps/app_b/app_b4.tex
\subsection{Prompt}
\label{app:B4}

\begin{systempromptbox}
\setlength{\parskip}{0.6em}
\setlength{\parindent}{0pt}

``\emph{You are a helpful multimodal assistant. Given an image and a user
question, respond with exactly two blocks in the following order. First,
output a single {\small\tt <thinking>}\ldots{\small\tt </thinking>} block
containing two stages: analyze and interpret the question, determining what
must be recognized, located, counted, compared, read, or inferred from the
image; and then identify the image regions that most directly support the
answer. In the second stage, use an interleaved box--explanation format: for
each region, first output its bounding box exactly as
{\small\tt <box>}\(x_1,y_1,x_2,y_2\){\small\tt </box>}, where
\((x_1,y_1)\) and \((x_2,y_2)\) denote the top-left and bottom-right corners,
respectively, and the integer coordinates satisfy
\(0\!\le\!x_1\!<\!x_2\!\le\!1000\) and
\(0\!\le\!y_1\!<\!y_2\!\le\!1000\); then immediately explain how that
region helps answer the question before introducing another box. Second,
output a single {\small\tt <answer>}\ldots{\small\tt </answer>} block
containing a clear, concise answer based only on the visual evidence
established within the {\small\tt <thinking>} block. Output no text outside
these two blocks.}''

\end{systempromptbox}

%% file: sections/apps/app_b/app_b5.tex
\subsection{Algorithm Details and Complexity}
\label{app:B5}

\textbf{Algorithm Details.} Algorithm~\ref{alg:app1} details the teacher-forced constrained search, which returns the candidate boxes of a grounding span, the teacher probability mass over them, and the resulting spatial weight. Algorithm~\ref{alg:app2} then gives the complete update sequence of MixOPD, which adopts the clipped teacher--student log ratio on sampled tokens as a detached per-token advantage in a PPO-style clipped surrogate and rescales that surrogate by those weights. The lines marked \texttt{EOPD} add the entropy-gated Top-\(L\) forward-KL term; dropping them recovers standard OPD.

\textbf{Computational Cost.}
Spatial calibration is \emph{plug-and-play}: the teacher-forcing pass
it reads from is the one OPD already performs, and no candidate is ever
rescored on its own prefix. Writing \(N_{\rm s}\) and \(N_{\rm t}\) for the
student- and teacher-side token counts of one retained rollout--update cycle
and \(P_{\rm s},P_{\rm t}\) for the two parameter counts, the leading
neural-compute term is therefore
\(\Theta(P_{\rm s}N_{\rm s}+P_{\rm t}N_{\rm t})\) for standard OPD, for EOPD,
and for both MixOPD variants alike. Everything the search adds is CPU-side and
bounded by the fixed cutoffs: at a grounding span it performs a Top-\(V\) scan
over the cached teacher-logit rows of its coordinate positions, expands at
most \(M_{\rm c}\) partial values per digit, and merges at most \(K\) boxes,
after which the coefficient costs \(\Theta(K)\) IoU evaluations and one
broadcast over the span. With the configured
\((L,V,M_{\rm c},K)=(64,64,64,128)\) and pairwise-disjoint spans, these terms
are \(O(N_{\rm r})\) in the response length and do not enter the leading
order. Measured end to end, candidate construction and calibration take
approximately \(0.01\,\mathrm{s}\) of CPU time per span in our implementation,
about \(1.7\%\) of the \(0.6\,\mathrm{s}\) spent on a single low-resolution
32B-teacher forward, and a smaller fraction for high-resolution inputs whose
teacher forward takes tens of seconds. These operations are used only during
training; at inference MixOPD runs the student alone.

\begin{algorithm}[htbp]
\caption{Pseudocode of teacher-forced constrained search, PyTorch-like.}
\label{alg:app1}
\begin{lstlisting}[style=torchcode]
# box: the parsed student box, (4,), over [0,1000]
# q[c]: the cached teacher laws at the digit positions of coordinate c
# V, M, K: top-V digit scan, per-coordinate beam, box budget
# s_min: minimum admissible side length

for c in range(4):  # the coordinates x1, y1, x2, y2
    val, lp = zeros(1), zeros(1)  # a partial value and its log-probability
    for r in range(len(q[c])):  # the digits, most significant first
        i = topk(q[c][r], V).indices  # the V most likely tokens
        i = i[is_digit(i)]  # the constraint: digit tokens only
        val = (10*val[:,None] + digit(i)).flatten()  # append one digit
        lp = (lp[:,None] + log(q[c][r][i])).flatten()  # factorized score
        j = topk(lp, M).indices  # prune to the beam width
        val, lp = val[j], lp[j]
    cand[c] = (val[:,None], lp)  # the candidates of this coordinate, (n,1)

# merge coordinates into boxes, keeping the K best pairs at each step
xs = merge(cand[0], cand[2], K, lambda a, b: b-a >= s_min)  # (x1, x2)
ys = merge(cand[1], cand[3], K, lambda a, b: b-a >= s_min)  # (y1, y2)
xs, ys = in_canvas(xs), in_canvas(ys)  # drop the pairs outside the image
boxes, score = merge(xs, ys, K)  # boxes, (K,4), and their scores, (K,)

qhat = softmax(score)  # the teacher law over the candidates
omega = (qhat*(1-iou(box, boxes))).sum()  # spatial coefficient, Eqn.(*@~\ref*{equ:3}@*)
return boxes, qhat, omega

def merge(a, b, K, ok=None):  # the K best-scoring pairs
    (u, su), (v, sv) = a, b  # candidates, (n,d), and their scores, (n,)
    s = su[:,None] + sv  # the score of every pair
    if ok: s = where(ok(u, v.T), s, -inf)  # a rejected pair is never picked
    i = topk(s.flatten(), K).indices
    return stack([u[i//len(v)], v[i%len(v)]], -1).flatten(1), s.flatten()[i]
\end{lstlisting}
\end{algorithm}

\begin{algorithm}[H]
\caption{Pseudocode of MixOPD, PyTorch-like.}
\label{alg:app2}
\begin{lstlisting}[style=torchcode]
# pi, pi_tea: the student and the frozen teacher
# C_A, eps, E: advantage clip, PPO clip, policy epochs
# L, eta_H, lam_F: EOPD only -- top-L support, entropy gate, FKL weight

for prompt in loader:
    pi_old = freeze(pi)  # the behaviour policy of this cycle
    x, mask, span = parse(pi_old.sample(prompt))  # rollout, mask, spans
    q = pi_tea(privileged(prompt, x))  # one teacher-forced pass, cached

    A = clip(log(q[x]) - log(pi_old[x]), -C_A, C_A).detach()  # advantage
    w = ones_like(A)  # the spatial weight, 1 away from the spans
    for j in span:
        w[j.pos] = tfcs(j.box, q[j.pos]).omega.detach()  # Alg.(*@~\ref*{alg:app1}@*)

    # EOPD only: an entropy-gated forward KL on the top-L teacher support
    g = (entropy(q) > eta_H).detach()
    topL = topk(q, L).indices
    qbar = normalize(q[topL]).detach()

    for _ in range(E):  # policy epochs, minibatched over the same rollout
        rho = pi[x]/pi_old[x]  # the importance ratio
        S = maximum(-rho*A, -clip(rho, 1-eps, 1+eps)*A)  # PPO-clipped OPD
        S = S + lam_F*g*kl(qbar, pi[topL])  # EOPD only
        loss = (mask*w*S).sum()/mask.sum()  # Eqn.(*@~\ref*{equ:3}@*)
        loss.backward()
        update(pi)
\end{lstlisting}
\end{algorithm}

%% file: sections/apps/app_c/app_c.tex
\clearpage
\section{Experimental Setup}
\label{app:C}

\subsection{Benchmarks and Metrics}
\label{app:C1}

Our evaluation targets vision-centric reasoning from two complementary aspects: (i) \emph{general-purpose} visual tasks that probe broad perception, knowledge, and vision-indispensable reasoning; and (ii) \emph{fine-grained} visual understanding that stresses high-resolution inputs and small evidence, where explicit evidence localization is expected to be most beneficial. We report results on \emph{seven} widely used benchmarks following their default protocols, using accuracy for answer correctness and additionally reporting localization quality (\ie, mIoU) when annotated evidence is available. We further consider cross-domain evaluations covering \emph{referring-expression grounding} and \emph{multi-image understanding}: the former measures whether the grounding gains from MixOPD's improved learning dynamics carry beyond VQA, while the latter assesses whether visual reasoning trajectories learned on single-image training data generalize to multi-image scenarios.

\textbf{General-purpose Benchmarks.} \textbf{MMStar}~\cite{chen2024we} is a \emph{vision-indispensable} benchmark of $1{,}500$ carefully curated samples, each filtered to genuinely require the image. It spans \emph{six} core capabilities, from coarse and fine-grained perception to instance, logical, scientific, and mathematical reasoning, and is scored by \emph{accuracy}.
\textbf{CV-Bench}~\cite{tong2024cambrian} is a vision-centric VQA suite of $2{,}638$ human-inspected examples repurposed from classic vision datasets. It probes fundamental \emph{2D} understanding (\eg, spatial relationships and counting) and \emph{3D} understanding (\eg, depth ordering and relative distance).
\textbf{MME-RealWorld}~\cite{zhang2025mme} is a large-scale, high-resolution, real-world benchmark covering \emph{five} practical domains: OCR, remote sensing, diagram \& table, monitoring, and autonomous driving. It provides both \emph{Chinese} and \emph{English} versions, \ie, MME$_{\rm CN}^{\rm rw}$ and MME$_{\rm EN}^{\rm rw}$, where the Chinese version incorporates additional images focusing on Chinese-specific scenarios and is re-annotated by native volunteers, resulting in $5{,}917$ QA pairs.

\textbf{Fine-grained Benchmarks.} \textbf{V* Bench}~\cite{wu2024vstar} is a fine-grained visual understanding benchmark built on high-resolution scenes ($191$ samples) that emphasizes small targets, comprising an \emph{Attribute} subset and a \emph{Spatial} subset; we report overall accuracy.
\textbf{ZoomBench}~\cite{wei2026zooming} is a fine-grained perception benchmark of $845$ high-quality VQA samples over high-resolution images, spanning \emph{six} dimensions, \eg, color and material attributes, fine-grained counting, and OCR.
\textbf{HR-Bench (4K/8K)}~\cite{wang2025hrbench} evaluates high-resolution VQA under long-context visual inputs at $4$K and $8$K resolutions. It contains both a \emph{Single}-instance setting (\eg, attribute recognition and OCR) and a \emph{Cross}-instance setting (\eg, spatial relations), stressing the ability to preserve fine details across large visual fields; we report accuracy at each resolution.
\textbf{TreeBench}~\cite{wang2025traceable} jointly evaluates \emph{answer correctness} and \emph{evidence localization quality} (mIoU). Its taxonomy separates \emph{Perception} (\eg, attributes, material, physical state, OCR) from \emph{Reasoning} (\eg, perspective transform, ordering, contact \& occlusion), making it our primary grounded-reasoning benchmark.

\textbf{Cross-domain Benchmarks.} \textbf{RefCOCO+}~\cite{yu2016modeling} evaluates object localization in MS COCO images using appearance-based referring expressions that exclude location words. \textbf{HC-RefLoCo}~\cite{wei2024large} focuses on human-centric grounding with long, detailed descriptions covering appearance, actions, human--object interactions, and other contextual cues. \textbf{GroundingME}~\cite{li2026groundingme} evaluates fine-grained object discrimination, spatial reasoning, localization of occluded or small objects, and rejection of ungroundable queries. \textbf{Ref-Adv-s}~\cite{dong2026ref} is the publicly released $1{,}142$-sample subset of Ref-Adv, testing grounding with complex referring expressions and hard same-category distractors, including expressions involving negation. We report Acc@0.5 and mIoU on these four benchmarks. \textbf{RefDrone}~\cite{sun2026refdrone} evaluates referring expression comprehension in drone imagery, emphasizing small objects and multi-target, contextual reasoning in cluttered scenes; we report instance- and image-level F1 scores and accuracy. \textbf{MuirBench}~\cite{wang2025muirbench} evaluates multi-image understanding across $12$ tasks through $2{,}600$ multiple-choice questions, including paired answerable and unanswerable instances; we report accuracy.

\subsection{Baselines}
\label{app:C2}

We compare MixOPD against \emph{five} types of baselines: (i) \emph{agentic frameworks} with explicit tool use or code execution; (ii) leading \emph{proprietary} LVLMs; (iii) \emph{open-source} LVLMs across scales; (iv) \emph{distillation-based alternatives}; and (v) \emph{representative post-training paradigms} re-implemented under an identical backbone and data budget to isolate the effect of the optimization strategy.

\textbf{Agentic Frameworks} enhance LVLMs with multi-turn interaction loops over sandboxed tools or external code executors. \textbf{DeepEyes}~\cite{zheng2025deepeyes} incentivizes \emph{thinking with images} via end-to-end RL, interleaving reasoning with image manipulations such as zoom-in. Its successor \textbf{DeepEyesV2}~\cite{hong2025deepeyesv2} extends this to code execution and web search. \textbf{Thyme}~\cite{zhang2025thyme} realizes \emph{think beyond images} by autonomously generating and executing code in a sandbox to crop, zoom, or enhance the image. \textbf{PFlowNet}~\cite{li2026perceptual} decouples perception from reasoning through a self-conditioned generation framework, achieving visually grounded reasoning via a structured \emph{perceptual flow} instead of explicit tool calls. \textbf{SenseNova MARS}~\cite{chng2025sensenova} composes image-crop and search tools for evidence acquisition and multi-step grounded reasoning.

\textbf{Private LVLMs.} Queried through their official APIs under each benchmark's protocol, frontier private LVLMs provide an upper-bound reference. We use \textbf{GPT-5.2}~\cite{openai2025gpt52} and \textbf{GPT-5.4}~\cite{openai2026gpt54} from OpenAI's GPT-5 lineage, together with the natively multimodal, long-context \textbf{Gemini-3.1 Pro}~\cite{google2026gemini31pro} and \textbf{Gemini-3.5 Flash}~\cite{google2026gemini35flash}, whose \emph{Pro} and \emph{Flash} tiers target reasoning capability and throughput respectively.

\textbf{Open-Source LVLMs.} We also consider influential open LVLMs across scales. \textbf{GLM-4.6V}~\cite{hong2025glm} is an open mixture-of-experts (MoE) model with an explicit \emph{thinking} mode and native multimodal tool-calling. The \textbf{Qwen3-VL series}~\cite{bai2511qwen3} is a strong open family using \emph{DeepStack} and interleaved multimodal position encoding for fine-grained perception and long-context grounding. \textbf{Kimi-K2.6}~\cite{kimiteam2026kimik26} is a large native-multimodal MoE model in Moonshot AI's Kimi-K2 lineage. \textbf{MiMo-VL RL}~\cite{yue2025mimo} is a compact ($\sim$7B) reasoning-oriented VLM trained with mixed on-policy RL, and \textbf{MiniCPM-V 4.5}~\cite{yu2026minicpm} an efficient on-device-friendly MLLM with high-resolution image slicing.

\textbf{Distillation-based Alternatives} aim to internalize fine-grained visual manipulation within a single forward pass, and are therefore the closest competitors to MixOPD, differing in that they leave evidence selection implicit. \textbf{ZwZ}~\cite{wei2026zooming} moves zooming from an inference-time tool call to a \emph{region-to-image} distillation objective. \textbf{VisionOPD}~\cite{yuan2026vision} performs regional-to-global on-policy self-distillation, where one model acts as a teacher conditioned on the zoomed-in evidence view and as a student conditioned on the full image, requiring no external teacher or label. \textbf{ImagineOPD}~\cite{cai2026thinking} instead guides a student to \emph{imagine} the relevant visual evidence and reason about it internally, removing the need for external image operations at inference.

\textbf{Representative RL Methods.} We finally compare against post-training algorithms re-implemented on the same backbone and training data, so that only the optimization strategy differs: the critic-free \textbf{GRPO}~\cite{guo2025deepseekr1}, its decoupled-clipping and dynamic-sampling successor \textbf{DAPO}~\cite{yu2026dapo}, and the two dense-supervision objectives \textbf{OPD}~\cite{lu2025onpolicydistillation} and \textbf{EOPD}~\cite{jin2026entropy}, are defined in \S\ref{sec:2.2}. They share the corpus of Appendix~\ref{app:B1}, with recipes detailed in Appendix~\ref{app:B2}.

\subsection{Evaluation Protocol}
\label{app:C3}

We evaluate every open-source baseline from its official checkpoint through a single inference pipeline built on vLLM~0.8.0 and $8\times$ NVIDIA H800 GPUs, removing confounds from heterogeneous inference stacks. VisionOPD is natively built on Qwen3.5~4B/9B; to disentangle method from backbone, we reproduce it from its official codebase and recipe but instantiate it on Qwen3-VL~4B/8B, reporting these backbone-matched variants in Table~\ref{tab:1}. Proprietary systems (\eg, GPT-5 and Gemini-3 series) are queried through their official APIs. Unless noted otherwise, all models share one decoding configuration---temperature $0.7$, top-$p$ $0.8$, top-$k$ $20$, presence penalty $1.5$, repetition penalty $1.0$, capped at $8192$ generated tokens---following each baseline's official system prompt and template where available. We score with a two-stage protocol: predictions are first matched to the ground truth by symbolic equivalence (via \texttt{MathRuler}) plus option-letter matching on multiple-choice benchmarks, and only the residual cases are deferred to an LLM judge (Qwen3-30B-A3B-Instruct-2507, greedy decoding) for semantic equivalence, keeping scoring largely rule-based and reproducible yet robust to surface form. All results are averaged over three independent runs with seeds $\{41, 3047, 2027\}$. Unless stated otherwise, MixOPD denotes its standard-OPD instantiation in \S\ref{sec:4.1}, and ablation studies adopt its 8B variant.

%% file: sections/apps/app_d/app_d.tex
\clearpage
\section{Additional Empirical Results}
\label{app:D}

\input{sections/apps/app_d/app_d1}
\input{sections/apps/app_d/app_d2}
\input{sections/apps/app_d/app_d3}

%% file: sections/apps/app_d/app_d1.tex
\vspace{-1mm}

\subsection{Cross-domain Evaluation}
\label{app:D1}

\input{table/tab_app4}

\textbf{Visual Grounding.} To examine whether improved learning dynamics for intermediate grounding transfer beyond vision-centric reasoning, we evaluate MixOPD on RefDrone. As reported in Table~\ref{tab:app4}, MixOPD improves both \emph{instance-level} and \emph{image-level} grounding metrics over the corresponding OPD/EOPD baselines at each parameter scale. The 8B EOPD-based variant approaches the reported performance of Qwen3-VL-30B-A3B, with gaps of 1.46--2.12 percentage points. Notably, unlike the VQA results, the calibrated students still trail the 32B teacher on these grounding metrics. We attribute this gap in part to the VQA-only training data: localization improves through supervision of intermediate visual thoughts, providing a less direct learning signal than dedicated grounding tasks. Additionally, the 32B teacher has substantially lower no-target accuracy (\ie, N-acc) than the original 8B student (40.38\% vs.\ 62.82\%). The 8B MixOPD variants also exhibit lower rejection accuracy than the original student, consistent with inheriting the teacher's tendency to localize plausible but non-matching candidates. Nevertheless, both variants improve all four aggregate grounding metrics, suggesting a trade-off between localization performance and no-target rejection in this setting.

\begin{figure*}[t]
    \centering
    \includegraphics[width=\linewidth]{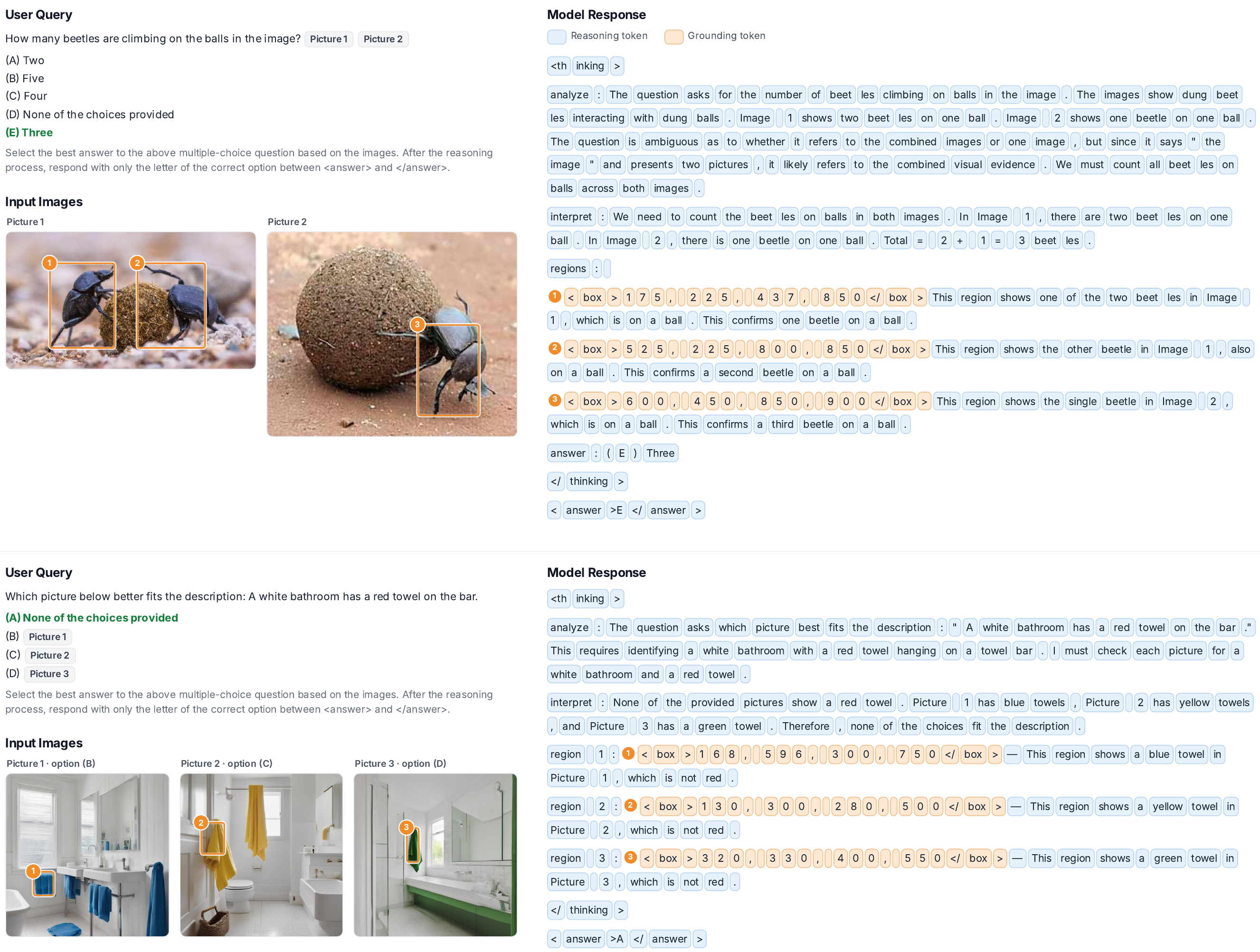}
    \caption{Visual reasoning trajectories of MixOPD in cross-image counting and attribute recognition on MuirBench, where intermediate thoughts explicitly localize evidence in the corresponding images.}
    \label{fig:app8}
\end{figure*}

\input{table/tab_app5}

\textbf{Multi-image Understanding.}
We evaluate MixOPD on MuirBench to assess whether visually grounded reasoning learned through single-image post-training generalizes to multi-image inputs.
As shown in Table~\ref{tab:app5}, both OPD and EOPD improve over the base models, while spatial calibration provides further gains under both formulations and at both parameter scales.
Specifically, MixOPD improves accuracy over OPD and EOPD by $4.75$ and $3.07$ percentage points at 4B, and by $6.19$ and $5.15$ points at 8B, respectively.
These gains are obtained using only single-image VQA data for post-training, without additional multi-image training.
Under the EOPD formulation, the 4B variant reaches $72.22\%$, matching the 32B teacher's $72.21\%$, while the 8B variant reaches $74.22\%$.

The reasoning trajectories in Figure~\ref{fig:app8} further illustrate how the visually grounded reasoning pattern extends to multi-image inputs.
In the counting example, the model localizes individual beetles across two images, associates each region with its source image, and combines the per-image counts as $2+1=3$ to obtain the correct answer.
In the image-matching example, it grounds the towel-color descriptions in the corresponding regions of three bathroom images and correctly rejects all candidates because none contains the requested red towel.
These examples demonstrate both \emph{cross-image evidence aggregation} and \emph{attribute-based comparison}, with intermediate statements explicitly linked to localized visual evidence.
Together, the qualitative examples and quantitative gains support the transfer of MixOPD's visually grounded reasoning pattern from single-image post-training to multi-image question answering, with consistent improvements in answer accuracy.

\newpage
\subsection{Additional Ablation Studies}
\label{app:D2}
\vspace{-1mm}

\input{table/tab_app6}

\textbf{Visual Privilege.} As shown in Table~\ref{tab:app6}, MixOPD consistently improves both OPD and EOPD under matched supervision. Without GT box privilege, it improves VStar and Zoom accuracy by 1.75 and 3.43 pp over OPD, and 4.37 and 6.00 pp over EOPD, respectively. Moreover, even without this privilege, MixOPD matches or exceeds the corresponding baselines trained with privileged GT boxes across all reported metrics. Providing the same privilege to MixOPD further widens these margins, indicating that privileged GT boxes are beneficial but not essential to its improvements.

\input{table/tab_app7}

\textbf{Teacher Scale.} As shown in Table~\ref{tab:app7}, we observe no clear monotonic gain from scaling the teacher. This differs from STEM-style reasoning tasks, where larger teachers often provide stronger learning signals via more complex reasoning traces. Actually, most visual reasoning tasks are bottlenecked by grounding: once the task-relevant evidence is localized, the remaining reasoning is straightforward. This weakens the advantage of larger teachers in distillation. Moreover, the teacher-side privileged inputs further narrow the capability gap across teacher scales.

\input{table/tab_app8}

\textbf{Invalid Span Handling.}
When a student grounding span cannot be parsed into a valid bounding box, \eg, due to missing digits, malformed special tokens, out-of-range coordinates, or invalid coordinate ordering, we consider two handling strategies: (1) \emph{Sample-level Skip}, which excludes the entire sample from loss computation; and (2) \emph{Span-level Degrade}, which locally replaces the spatially calibrated objective for the invalid span with the standard objective. We compare these strategies in Table~\ref{tab:app8}. \emph{Span-level Degrade} generally performs better, which we attribute to its higher sample efficiency. In samples involving multiple pieces of visual evidence, only one or two grounding spans may be invalid; discarding the entire sample would also remove valid supervision from all remaining token positions. Empirically, \emph{Sample-level Skip} excludes approximately $7\%$ of the training samples.

\input{table/tab_app9}

\textbf{Methodological Design.}
EOPD and MixOPD both recalibrate the token-level reverse-KL supervision in OPD, but differ along two design axes: \emph{where} unreliable supervision is localized and \emph{how} it is recalibrated. Table~\ref{tab:app9} disentangles these choices. With forward KL fixed, entropy gating improves 6/7 downstream metrics over special-tag localization, with pronounced gains on MME$_{\rm EN}^{\rm rw}$ (\(+4.13pp\)), MME$_{\rm CN}^{\rm rw}$ (\(+2.14pp\)), and TreeB (\(+1.40pp\)), while leaving mIoU essentially unchanged. This pattern is consistent with the analysis in Sec.~4.4: high-entropy positions include not only grounding tokens but uncertain reasoning decisions that can shape subsequent trajectories. These reasoning decisions are not exposed by grounding tags. Conversely, when localization is fixed to tagged grounding spans, spatial divergence improves seven of the eight reported metrics over forward KL, raising mIoU from \(0.43\) to \(0.46\), TreeB by \(3.13pp\) and Zoom by \(3.63pp\). Forward KL broadens the coverage of teacher-supported alternatives at each autoregressive position, but provides no explicit criterion for whether the resulting coordinate sequence constitutes a geometrically valid region. Spatial divergence instead evaluates the realized proposal as a whole in image space, providing span-level credit aligned with grounding quality. These comparisons demonstrate that EOPD and MixOPD address complementary failure modes of OPD in vision-centric reasoning.

%% file: table/tab_app4.tex
\begin{table*}[h]
  \caption{Comparison on RefDrone. $^\dagger$denotes results cited from the RefDrone paper~\cite{sun2026refdrone}. 
  }
  \vspace{-2mm}
  \label{tab:app4}
  \centering
  \resizebox{\textwidth}{!}{%
    \begin{tabular}{llllllll}
      \toprule
      \multirow{2.5}{*}{\textbf{Method}}
      & \multirow{2.5}{*}{\textbf{Base Model}}
      & \multirow{2.5}{*}{\textbf{Params}}
      & \multicolumn{2}{c}{\textbf{Instance-Level}}
      & \multicolumn{2}{c}{\textbf{Image-Level}}
      & \multirow{2.5}{*}{\textbf{N-acc}} \\
      \cmidrule(lr){4-5} \cmidrule(lr){6-7}
      & & &
      \textbf{F1}$_{\rm inst}$
      & \textbf{Acc}$_{\rm inst}$
      & \textbf{F1}$_{\rm img}$
      & \textbf{Acc}$_{\rm img}$
      & \\
      \midrule

      -
      & Qwen3-VL$^\dagger$ & A3B
      & 56.88
      & 39.98
      & 51.09
      & 35.58
      & - \\

      \emph{Teacher}
      & Qwen3-VL & 32B
      & \underline{57.47}
      & \underline{40.54}
      & \underline{51.49}
      & \underline{35.87}
      & 40.38 \\

      -
      & Qwen3-VL$^\dagger$ & 235B
      & \textbf{58.79}
      & \textbf{41.93}
      & \textbf{52.16}
      & \textbf{36.89}
      & - \\

      \midrule[\heavyrulewidth]

      \emph{Student}
      & Qwen3-VL & 4B
      & 52.93
      & 36.18
      & 46.84
      & 31.61
      & 32.69 \\

      \rowcolor{gray!10}
      OPD~\cite{lu2025onpolicydistillation}
      & Qwen3-VL & 4B
      & 52.44
      & 35.80
      & 46.99
      & 31.82
      & 35.26 \\

      \rowcolor{cyan!10}
      \ \ \ + \textbf{Spatial Div} (Ours)
      & Qwen3-VL & 4B
      & 54.37\textcolor{blue}{$_{\ +1.93}$}
      & 37.53\textcolor{blue}{$_{\ +1.73}$}
      & \underline{48.82}\textcolor{blue}{$_{\ +1.83}$}
      & \underline{33.42}\textcolor{blue}{$_{\ +1.60}$}
      & \underline{36.54}\textcolor{blue}{$_{\ +1.28}$} \\

      \rowcolor{gray!10}
      EOPD~\cite{jin2026entropy}
      & Qwen3-VL & 4B
      & \underline{54.46}
      & \underline{37.61}
      & 47.96
      & 32.66
      & 35.90 \\

      \rowcolor{cyan!10}
      \ \ \ + \textbf{Spatial Div} (Ours)
      & Qwen3-VL & 4B
      & \textbf{55.83}\textcolor{blue}{$_{\ +1.37}$}
      & \textbf{38.92}\textcolor{blue}{$_{\ +1.31}$}
      & \textbf{49.29}\textcolor{blue}{$_{\ +1.33}$}
      & \textbf{33.86}\textcolor{blue}{$_{\ +1.20}$}
      & \textbf{37.82}\textcolor{blue}{$_{\ +1.92}$} \\

      \midrule[\heavyrulewidth]

      \emph{Student}
      & Qwen3-VL & 8B
      & 50.80
      & 34.40
      & 45.86
      & 31.76
      & \textbf{62.82} \\

      \rowcolor{gray!10}
      OPD~\cite{lu2025onpolicydistillation}
      & Qwen3-VL & 8B
      & 51.11
      & 34.64
      & 45.49
      & 31.29
      & \underline{57.69} \\

      \rowcolor{cyan!10}
      \ \ \ + \textbf{Spatial Div} (Ours)
      & Qwen3-VL & 8B
      & \underline{53.50}\textcolor{blue}{$_{\ +2.39}$}
      & \underline{36.83}\textcolor{blue}{$_{\ +2.19}$}
      & \underline{48.19}\textcolor{blue}{$_{\ +2.70}$}
      & \underline{33.54}\textcolor{blue}{$_{\ +2.25}$}
      & \underline{57.69}\textcolor{gray}{$_{\ +0.00}$} \\

      \rowcolor{gray!10}
      EOPD~\cite{jin2026entropy}
      & Qwen3-VL & 8B
      & 52.01
      & 35.49
      & 47.31
      & 32.75
      & 56.41 \\

      \rowcolor{cyan!10}
      \ \ \ + \textbf{Spatial Div} (Ours)
      & Qwen3-VL & 8B
      & \textbf{55.11}\textcolor{blue}{$_{\ +3.10}$}
      & \textbf{38.33}\textcolor{blue}{$_{\ +2.84}$}
      & \textbf{48.97}\textcolor{blue}{$_{\ +1.66}$}
      & \textbf{34.12}\textcolor{blue}{$_{\ +1.37}$}
      & 55.13\textcolor{red}{$_{-1.28}$} \\

      \bottomrule
    \end{tabular}%
  }
  \vspace{-2mm}
\end{table*}%

%% file: table/tab_app5.tex
\begin{wraptable}{r}{0.45\textwidth}
  \vspace{-2mm}
  \begin{minipage}[t]{\linewidth}
    \caption{Comparison on MuirBench.
    }
    \vspace{-2mm}
    \centering
    \scriptsize
    \renewcommand{\arraystretch}{0.95}
    \setlength{\tabcolsep}{2pt}
    \resizebox{\linewidth}{!}{%
      \begin{tabular}{@{}llrl@{}}
        \toprule
        \textbf{Method}
        & \textbf{Base Model}
        & \textbf{\#Param}
        & \textbf{Acc (\%)} \\
        \midrule

        \emph{Teacher}
        & Qwen3-VL & 32B
        & 72.21 \\

        -
        & Qwen3-VL & 235B
        & 72.64 \\

        \midrule[\heavyrulewidth]

        \emph{Student}
        & Qwen3-VL & 4B
        & 64.02 \\

        \rowcolor{gray!10}
        OPD~\cite{lu2025onpolicydistillation}
        & Qwen3-VL & 4B
        & 65.33 \\

        \rowcolor{cyan!10}
        \quad \textbf{MixOPD} (Ours)
        & Qwen3-VL & 4B
        & \underline{70.08}\textcolor{blue}{$_{+4.75}$} \\

        \rowcolor{gray!10}
        EOPD~\cite{jin2026entropy}
        & Qwen3-VL & 4B
        & 69.15 \\

        \rowcolor{cyan!10}
        \quad \textbf{MixOPD} (Ours)
        & Qwen3-VL & 4B
        & \textbf{72.22}\textcolor{blue}{$_{+3.07}$} \\

        \midrule[\heavyrulewidth]

        \emph{Student}
        & Qwen3-VL & 8B
        & 65.31 \\

        \rowcolor{gray!10}
        OPD~\cite{lu2025onpolicydistillation}
        & Qwen3-VL & 8B
        & 67.86 \\

        \rowcolor{cyan!10}
        \quad \textbf{MixOPD} (Ours)
        & Qwen3-VL & 8B
        & \underline{74.05}\textcolor{blue}{$_{+6.19}$} \\

        \rowcolor{gray!10}
        EOPD~\cite{jin2026entropy}
        & Qwen3-VL & 8B
        & 69.07 \\

        \rowcolor{cyan!10}
        \quad \textbf{MixOPD} (Ours)
        & Qwen3-VL & 8B
        & \textbf{74.22}\textcolor{blue}{$_{+5.15}$} \\

        \bottomrule
      \end{tabular}%
    }
    \label{tab:app5}
  \end{minipage}
\end{wraptable}%

%% file: table/tab_app6.tex
\begin{table*}[h]
  \caption{Ablation study on visual privilege under OPD (\emph{left}) and EOPD (\emph{right}) formulations.}
  \vspace{-2mm}
  \label{tab:app6}
  \centering
  \setlength{\tabcolsep}{5pt}

  \resizebox{0.47\textwidth}{!}{%
    \begin{tabular}{c l ccccc}
      \toprule
      GT Boxes
      & Method
      & \emph{mIoU}
      & \textbf{TreeB}
      & \textbf{VStar}
      & \textbf{Zoom}
      & \textbf{MME$_{\rm EN}^{\rm rw}$} \\
      \midrule
      $\times$
      & OPD
      & 0.26 & 48.97 & 87.43 & 51.20 & 66.84 \\
      \rowcolor{cyan!10}
      $\times$
      & \textbf{MixOPD}
      & \textbf{0.41} & \textbf{50.04} & \textbf{89.18}
      & \textbf{54.63} & \textbf{67.69} \\
      \midrule
      $\checkmark$
      & OPD
      & 0.28 & 49.96 & 87.26 & 52.66 & 67.31 \\
      \rowcolor{cyan!10}
      $\checkmark$
      & \textbf{MixOPD}
      & \textbf{0.46} & \textbf{53.25} & \textbf{90.40}
      & \textbf{57.83} & \textbf{68.27} \\
      \bottomrule
    \end{tabular}%
  }
  \hfill
  \resizebox{0.47\textwidth}{!}{%
    \begin{tabular}{c l ccccc}
      \toprule
      GT Boxes
      & Method
      & \emph{mIoU}
      & \textbf{TreeB}
      & \textbf{VStar}
      & \textbf{Zoom}
      & \textbf{MME$_{\rm EN}^{\rm rw}$} \\
      \midrule
      $\times$
      & EOPD
      & 0.39 & 50.70 & 87.78 & 52.58 & 67.62 \\
      \rowcolor{cyan!10}
      $\times$
      & \textbf{MixOPD}
      & \textbf{0.42} & \textbf{52.02} & \textbf{92.15}
      & \textbf{58.58} & \textbf{68.34} \\
      \midrule
      $\checkmark$
      & EOPD
      & 0.42 & 51.52 & 89.70 & 54.36 & 67.87 \\
      \rowcolor{cyan!10}
      $\checkmark$
      & \textbf{MixOPD}
      & \textbf{0.48} & \textbf{53.99} & \textbf{92.50}
      & \textbf{59.76} & \textbf{69.98} \\
      \bottomrule
    \end{tabular}%
  }
  \vspace{-1mm}
\end{table*}%

%% file: table/tab_app7.tex
\begin{table*}[h]
  \caption{Ablation study on teacher parameter size under OPD (\emph{left}) and EOPD (\emph{right}) formulations.}
  \vspace{-2mm}
  \label{tab:app7}
  \centering

  \resizebox{0.47\textwidth}{!}{%
    \begin{tabular}{l ccccc}
      \toprule
      & \textbf{\textcolor{white}{W}}\emph{mIoU}\textbf{\textcolor{white}{W}}
      & \textbf{\textcolor{white}{W}}\textbf{TreeB}\textbf{\textcolor{white}{W}}
      & \textbf{\textcolor{white}{W}}\textbf{VStar}\textbf{\textcolor{white}{W}}
      & \textbf{\textcolor{white}{W}}\textbf{Zoom}\textbf{\textcolor{white}{W}}
      & \textbf{MME$_{\rm EN}^{\rm rw}$} \\
      \midrule
      8B & \underline{0.44} & \underline{50.70} & \underline{89.88} & \textbf{58.11} & 67.82 \\
      \rowcolor{cyan!10}
      \textbf{32B} & \textbf{0.46} & \textbf{53.25} & \textbf{90.40} & \underline{57.83} & \underline{68.27} \\
      235B\textcolor{white}{E} & 0.39 & 49.06 & 87.61 & 55.66 & \textbf{68.74} \\
      \bottomrule
    \end{tabular}%
  }
  \hfill
  \resizebox{0.47\textwidth}{!}{%
    \begin{tabular}{l ccccc}
      \toprule
      & \textbf{\textcolor{white}{W}}\emph{mIoU}\textbf{\textcolor{white}{W}}
      & \textbf{\textcolor{white}{W}}\textbf{TreeB}\textbf{\textcolor{white}{W}}
      & \textbf{\textcolor{white}{W}}\textbf{VStar}\textbf{\textcolor{white}{W}}
      & \textbf{\textcolor{white}{W}}\textbf{Zoom}\textbf{\textcolor{white}{W}}
      & \textbf{MME$_{\rm EN}^{\rm rw}$} \\
      \midrule
      8B
      & \underline{0.45}
      & \underline{52.10}
      & \underline{89.70}
      & 57.00
      & 68.90 \\
      \rowcolor{cyan!10}
      \textbf{32B} & \textbf{0.48} & \textbf{53.99} & \textbf{92.50} & \textbf{59.76} & \underline{69.98}  \\
      235B\textcolor{white}{E}
      & 0.44
      & 51.36
      & 89.18
      & \underline{59.13}
      & \textbf{70.16} \\
      \bottomrule
    \end{tabular}%
  }
  \vspace{-1.mm}
\end{table*}%

%% file: table/tab_app8.tex
\begin{table*}[h]
  \caption{
    Ablation study on the strategy for handling invalid grounding spans of students.
  }
  \vspace{-2mm}
  \label{tab:app8}
  \centering
  \resizebox{\textwidth}{!}{%
    \begin{tabular}{l ll lll lll}
      \toprule
      & \emph{mIoU}
      & \textbf{TreeB}
      & \textbf{VStar}
      & \textbf{Zoom}
      & \textbf{HR}$_{\rm4K}$
      & \textbf{HR}$_{\rm 8K}$
      & \textbf{MME$_{\rm CN}^{\rm rw}$}
      & \textbf{MME$_{\rm EN}^{\rm rw}$} \\
      \midrule

      \rowcolor{gray!10}
      \multicolumn{9}{c}{\emph{Under OPD formulation}} \\

      \emph{Sample-level} Skip
      & 0.43
      & 51.85
      & 89.88
      & 57.55
      & 83.04
      & 80.46
      & 66.18
      & 67.66 \\

      \rowcolor{cyan!10}
      \emph{Span-level} Degrade
      & \textbf{0.46}\textcolor{blue}{$_{ +0.03}$}
      & \textbf{53.25}\textcolor{blue}{$_{ +1.40}$}
      & \textbf{90.40}\textcolor{blue}{$_{ +0.52}$}
      & \textbf{57.83}\textcolor{blue}{$_{ +0.28}$}
      & \textbf{84.50}\textcolor{blue}{$_{ +1.46}$}
      & \textbf{80.92}\textcolor{blue}{$_{ +0.46}$}
      & \textbf{66.53}\textcolor{blue}{$_{ +0.35}$}
      & \textbf{68.27}\textcolor{blue}{$_{ +0.61}$} \\

      \midrule
      \rowcolor{gray!10}
      \multicolumn{9}{c}{\emph{Under EOPD formulation}} \\

      \emph{Sample-level} Skip
      & 0.45
      & 52.02
      & 90.92
      & 58.15
      & 84.33
      & \textbf{81.50}
      & 67.60
      & 69.54 \\

      \rowcolor{cyan!10}
      \emph{Span-level} Degrade
      & \textbf{0.48}\textcolor{blue}{$_{ +0.03}$}
      & \textbf{53.99}\textcolor{blue}{$_{ +1.97}$}
      & \textbf{92.50}\textcolor{blue}{$_{ +1.58}$}
      & \textbf{59.76}\textcolor{blue}{$_{ +1.61}$}
      & \textbf{85.25}\textcolor{blue}{$_{ +0.92}$}
      & 81.13\textcolor{red}{$_{ -0.37}$}
      & \textbf{68.10}\textcolor{blue}{$_{ +0.50}$}
      & \textbf{69.98}\textcolor{blue}{$_{ +0.44}$} \\

      \bottomrule
    \end{tabular}%
  }
\end{table*}%

%% file: table/tab_app9.tex
\begin{table*}[h]
  \caption{
    Controlled ablation of unreliable token-level supervision localization and calibration.
  }
  \vspace{-2mm}
  \label{tab:app9}
  \centering
  \resizebox{\textwidth}{!}{%
    \begin{tabular}{l ll lll lll}
      \toprule
      & \emph{mIoU}
      & \textbf{TreeB}
      & \textbf{VStar}
      & \textbf{Zoom}
      & \textbf{HR}$_{\rm 4K}$
      & \textbf{HR}$_{\rm 8K}$
      & \textbf{MME}$_{\rm CN}^{\rm rw}$
      & \textbf{MME}$_{\rm EN}^{\rm rw}$ \\
      \midrule

      \rowcolor{gray!10}
      \multicolumn{9}{c}{
        \emph{Fixing the recalibration objective: Forward KL}
      } \\

      Special Tags
      & \textbf{0.43}
      & 50.12
      & 89.35
      & 54.20
      & 82.46
      & \textbf{81.38}
      & 64.32
      & 63.74 \\

      \rowcolor{cyan!10}
      Entropy Gate (EOPD)
      & 0.42\textcolor{red}{$_{-0.01}$}
      & \textbf{51.52}\textcolor{blue}{$_{+1.40}$}
      & \textbf{89.70}\textcolor{blue}{$_{+0.35}$}
      & \textbf{54.36}\textcolor{blue}{$_{+0.16}$}
      & \textbf{83.25}\textcolor{blue}{$_{+0.79}$}
      & 80.96\textcolor{red}{$_{-0.42}$}
      & \textbf{66.46}\textcolor{blue}{$_{+2.14}$}
      & \textbf{67.87}\textcolor{blue}{$_{+4.13}$} \\

      \midrule

      \rowcolor{gray!10}
      \multicolumn{9}{c}{
        \emph{Fixing the supervision localization strategy: Special Tags}
      } \\

      Forward KL
      & 0.43
      & 50.12
      & 89.35
      & 54.20
      & 82.46
      & \textbf{81.38}
      & 64.32
      & 63.74 \\

      \rowcolor{cyan!10}
      Spatial Div (MixOPD)
      & \textbf{0.46}\textcolor{blue}{$_{+0.03}$}
      & \textbf{53.25}\textcolor{blue}{$_{+3.13}$}
      & \textbf{90.40}\textcolor{blue}{$_{+1.05}$}
      & \textbf{57.83}\textcolor{blue}{$_{+3.63}$}
      & \textbf{84.50}\textcolor{blue}{$_{+2.04}$}
      & 80.92\textcolor{red}{$_{-0.46}$}
      & \textbf{66.53}\textcolor{blue}{$_{+2.21}$}
      & \textbf{68.27}\textcolor{blue}{$_{+4.53}$} \\

      \bottomrule
    \end{tabular}%
  }
\end{table*}%

%% file: sections/apps/app_d/app_d2.tex
\clearpage
\subsection{Significance Analysis}
\label{app:D3}

\begin{figure}[h]
	\centering
	\includegraphics[width=\linewidth]{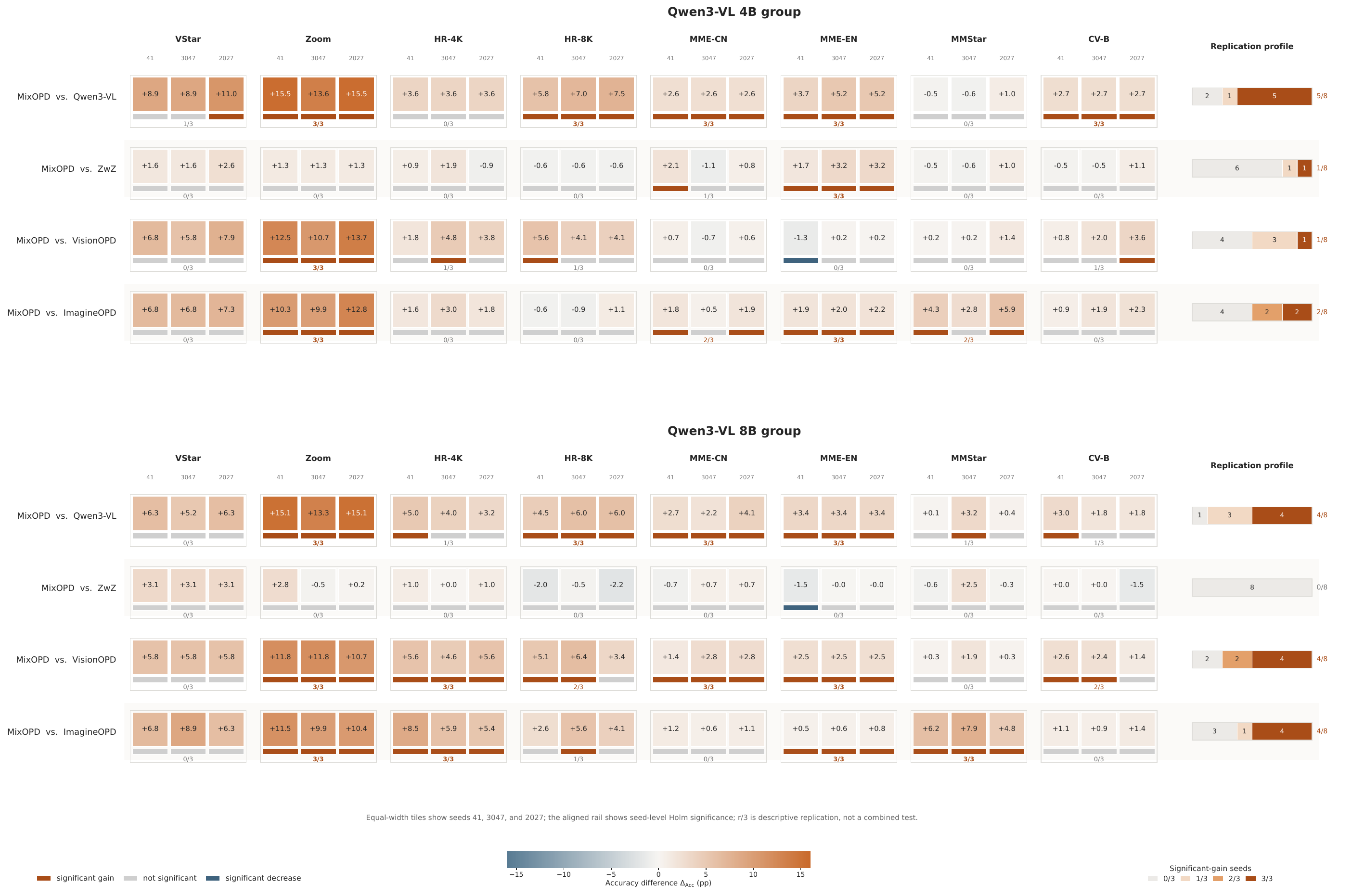}
	\caption{Significance of performance gain between MixOPD and competitive alternatives.
    }
	\label{fig:app9}
\end{figure}

In this part, we study two questions: within each seed, are discordant outcomes asymmetric in favor of MixOPD; and across seeds, does this advantage replicate? We answer the first with an exact paired test and report the second as replication, without pooling dependent evaluations.

\textbf{Exact Paired Inference.}
Consider one fixed model-scale--benchmark--seed comparison. Let $A_i,B_i\in\{0,1\}$ denote the correctness indicators of MixOPD and the compared method on the same example $i$, respectively. Their paired outcomes form the $2\times2$ table
\[
\begin{array}{c|cc}
 & B_c & B_w \\
\hline
A_c & n_{11} & n_{10} \\
A_w & n_{01} & n_{00}
\end{array},
\qquad
n_{ab}
=
\sum_{i=1}^{N}
\mathbb{1}[A_i=a,B_i=b].
\]
Here, $n_{11}$ and $n_{00}$ are concordant pairs. Only the discordant cells enter the conditional McNemar statistic: $n_{10}$ counts examples solved uniquely by MixOPD, whereas $n_{01}$ counts those solved uniquely by the comparator. Because McNemar's test requires a binary per-example outcome, we analyze TreeB accuracy but exclude TreeB mIoU.
McNemar's null hypothesis is marginal homogeneity,
\[
\textstyle
H_0:
\Pr(A_i=1,B_i=0)
=
\Pr(A_i=0,B_i=1).
\]
Conditional on the discordant pairs $m=n_{10}+n_{01}$, the two discordant directions are equiprobable:
\[
\textstyle
n_{10}\mid m
\sim
\operatorname{Binomial}\!\left(m,\frac{1}{2}\right).
\]
We thus compute the exact two-sided McNemar $p$-value as
\[
\textstyle
p_{\mathrm{McN}}
=
\min\!\left\{
1,\;
2\sum_{k=0}^{\min(n_{10},n_{01})}
\binom{n_{10}+n_{01}}{k}
2^{-(n_{10}+n_{01})}
\right\}.
\]
When $m=0$, we set $p_{\mathrm{McN}}=1$. This conditional calculation uses no large-sample $\chi^2$ approximation or continuity correction.
The signed effect follows from the same paired counts,
\[
\Delta_{\mathrm{Acc}}
=
100\,\frac{(n_{11}+n_{10})-(n_{11}+n_{01})}{N}
=
100\,\frac{n_{10}-n_{01}}{N}
\quad\text{pp}.
\]

\textbf{Multiplicity Control.}
We apply Holm correction separately for each prespecified analysis and model scale, jointly over all seed--comparator--benchmark hypotheses, which controls the family-wise error rate for the broader panel-wise family. We declare a panel-wise Holm-significant improvement when
\[
p_{\mathrm{Holm}}^{\mathrm{adj}}<0.05
\qquad\text{and}\qquad
\Delta_{\mathrm{Acc}}>0.
\]
A Holm-significant result with $\Delta_{\mathrm{Acc}}<0$ is instead recorded as a significant decrease.

\begin{figure}[t]
	\centering
	\includegraphics[width=\linewidth]{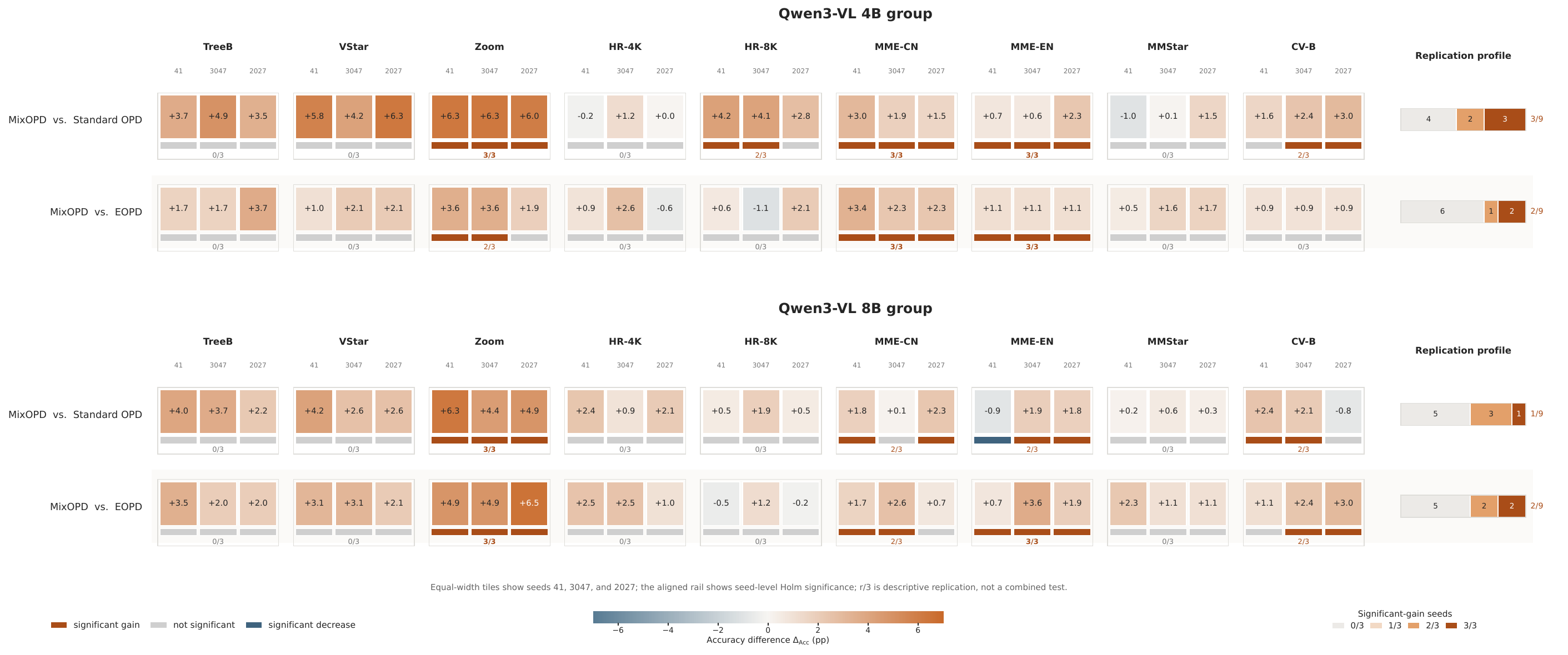}
	\caption{Significance of performance gains from spatial calibration under standard OPD and EOPD.
    }
	\label{fig:app10}
\end{figure}

\textbf{Seed-Resolved Visualization.}
Figures~\ref{fig:app9} and~\ref{fig:app10} show the competitive-alternative and formulation-controlled analyses, respectively. The centered annotation in each tile reports the signed $\Delta_{\mathrm{Acc}}$, which is encoded on a shared symmetric blue--white--orange scale within each figure. A thin rail blow each tile show the Holm-significance. For each comparator--benchmark pair, we additionally report the Holm-significant-gain replication count, shown as $r/3$ below the three tiles.

\textbf{Comparisons with Competitive Alternatives.}
Figure~\ref{fig:app9} reveals a structured, rather than uniform, advantage. Across the $192$ seed-level comparisons, $163$ favor MixOPD and $80$ remain significant after Holm correction, compared with only two significant decreases; $21$ of the $64$ comparator--benchmark--scale cells replicate in all three seeds. Zoom provides the clearest case, reaching $3/3$ replication against Qwen3-VL, VisionOPD, and ImagineOPD at both model scales, with mean gains of approximately $11$--$15$ points. Against ImagineOPD specifically, $46$ of the $48$ seed-level comparisons favor MixOPD and $23$ are significant, with no significant decrease. Full replication is observed on Zoom and MME-EN at both scales, and additionally on HR-4K and MMStar at 8B. Notably, the $3/3$ replication on 8B MME-EN is obtained despite a mean gain of only $0.65$ points, illustrating that paired significance reflects consistent error asymmetry rather than effect magnitude alone. In contrast, the margin over the stronger ZwZ baseline is substantially narrower: only MME-EN at 4B reaches $3/3$ replication, and no 8B benchmark does. The two significant decreases are isolated MME-EN seed outcomes against VisionOPD and ZwZ, rather than a systematic reversal. Overall, the strongest effects concentrate on spatially demanding benchmarks, while the smaller but reproducible gains on MME-EN show that the advantage is not restricted to large aggregate margins. This pattern is consistent with greater headroom in spatial reasoning; the paired analysis itself, however, does not identify which error types are corrected.

\textbf{Improvements across OPD Formulations.}
Figure~\ref{fig:app10} more directly isolates the contribution of spatial calibration. Of the $108$ seed-level effects, $99$ are positive and $40$ survive Holm correction, compared with one significant decrease; $16$ of the $36$ formulation--benchmark--scale cells replicate in at least two seeds, including eight with full $3/3$ replication. Zoom provides the clearest evidence, reaching $3/3$ under standard OPD at both scales, $2/3$ under 4B EOPD, and $3/3$ under 8B EOPD. Despite smaller absolute gains, MME-CN and MME-EN frequently remain Holm-significant, consistent with the greater precision afforded by their larger evaluation sets and discordant-pair counts. Conversely, TreeB accuracy and VStar improve for every seed, formulation, and model scale, yet no individual comparison survives panel-wise correction; these results establish directional reproducibility, but not conclusive per-seed evidence under the present sample sizes. The only significant decrease occurs for 8B standard OPD on MME-EN at seed 41.

%% file: sections/apps/app_d/app_d3.tex
\subsection{Qualitative Analysis}
\label{app:D4}

\begin{figure}[h]
    \centering

    \begin{subfigure}[t]{\linewidth}
        \centering
        \includegraphics[width=\linewidth]
        {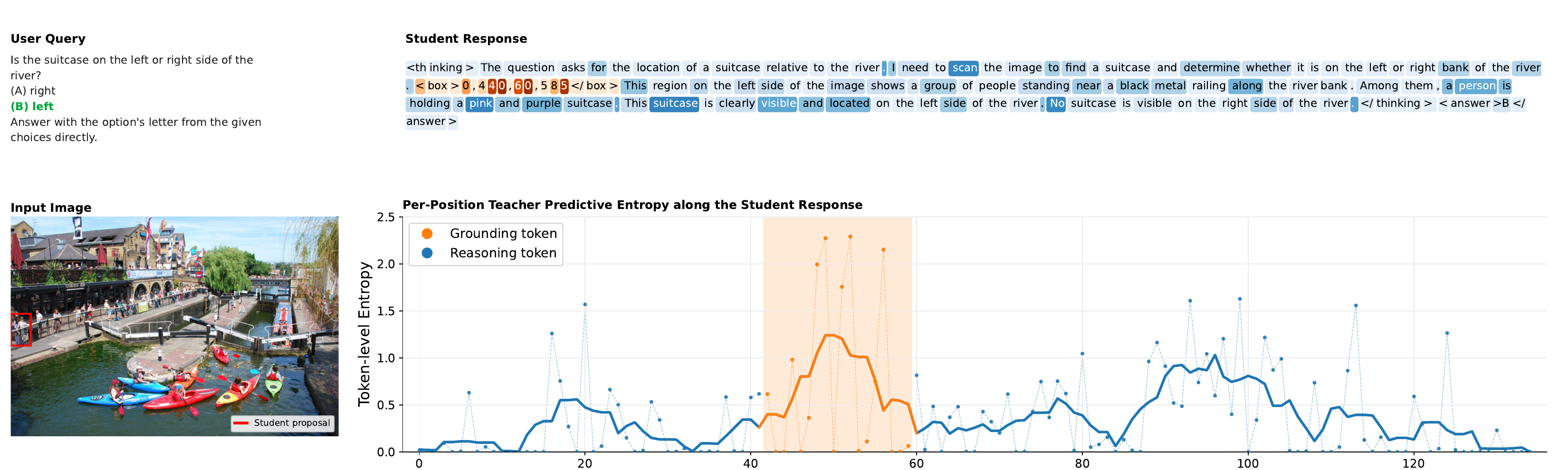}
        \label{fig:app11-a}
    \end{subfigure}
    \begin{subfigure}[t]{\linewidth}
        \centering
        \includegraphics[width=\linewidth]
        {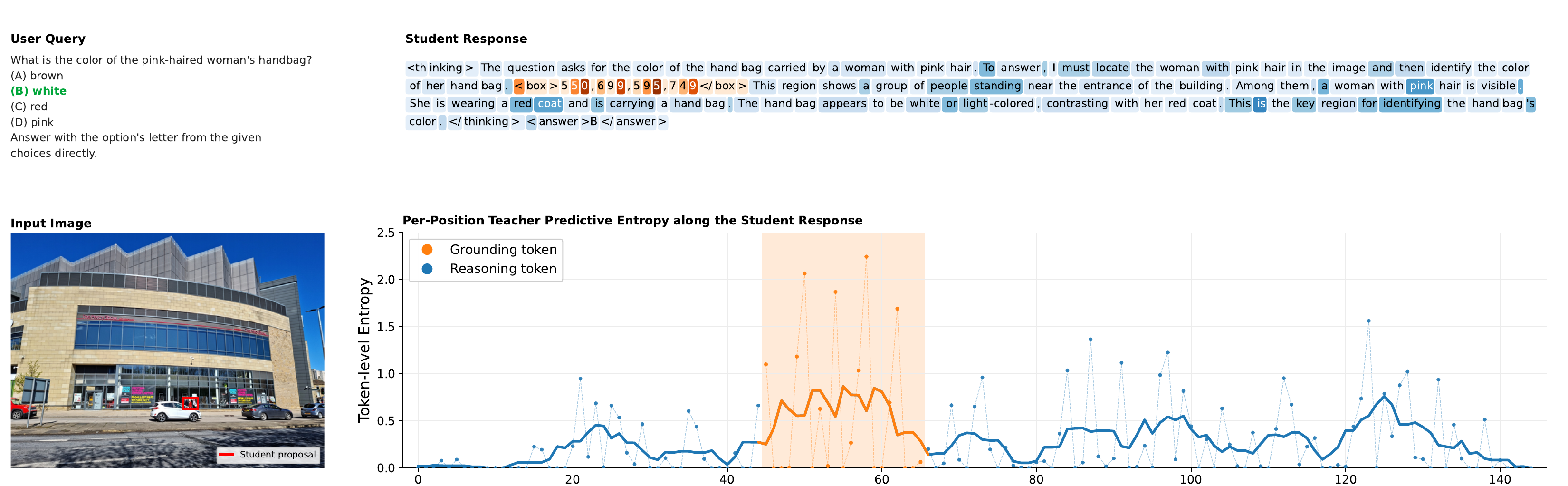}
        \label{fig:app11-b}
    \end{subfigure}
    \begin{subfigure}[t]{\linewidth}
        \centering
        \includegraphics[width=\linewidth]
        {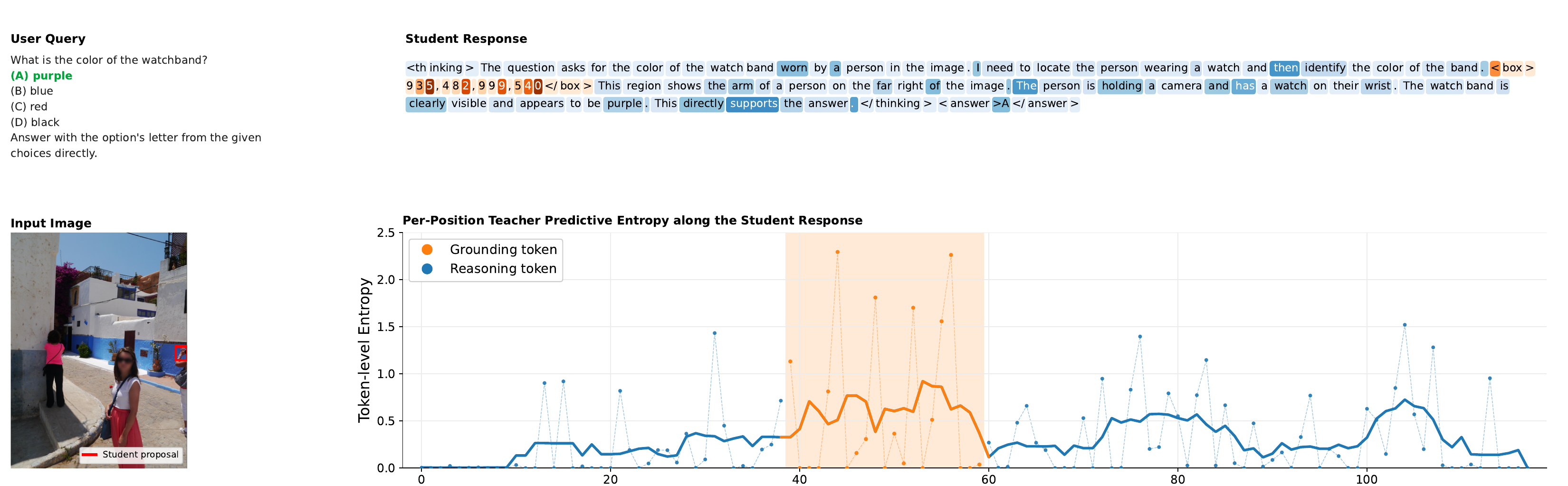}
        \label{fig:app11-c}
    \end{subfigure}
    \begin{subfigure}[t]{\linewidth}
        \centering
        \includegraphics[width=\linewidth]
        {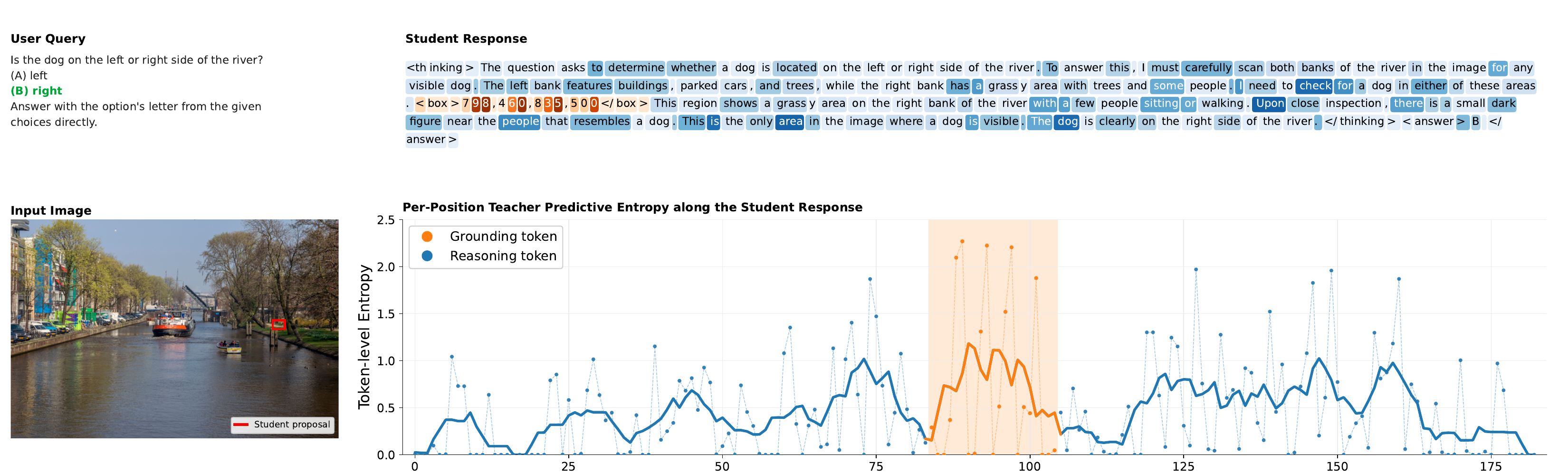}
        \label{fig:app11-d}
    \end{subfigure}
    \caption{Per-position teacher predictive entropy along the student rollout for representative VStar examples. Specifically, token colors distinguish reasoning (blue) from grounding (orange), with shaded regions marking grounding spans; dotted stems report token-level entropy and solid curves summarize its local trend. Student-proposed boxes are emphasized in \emph{red} for spatial reference.
    }
    \label{fig:app11}
\end{figure}

\begin{figure}[t]
    \centering

    \begin{subfigure}[t]{\linewidth}
        \centering
        \includegraphics[width=\linewidth]
        {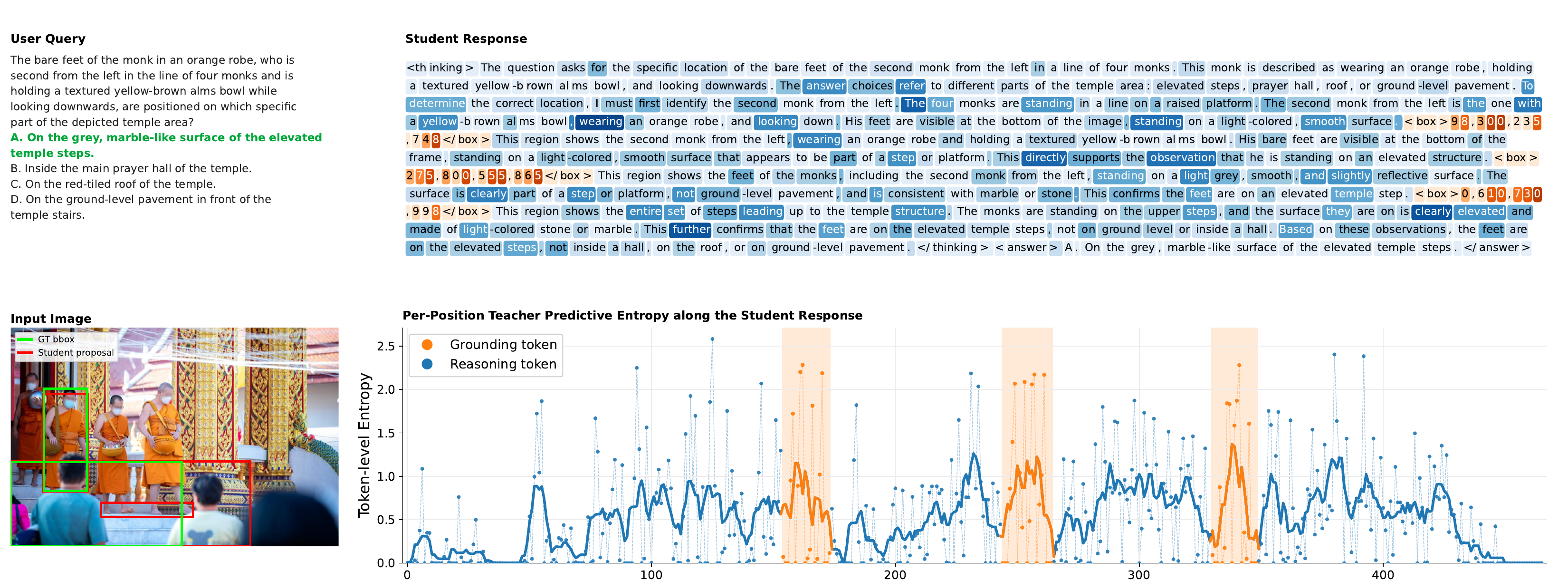}
        \label{fig:app12-a}
    \end{subfigure}
    \begin{subfigure}[t]{\linewidth}
        \centering
        \includegraphics[width=\linewidth]
        {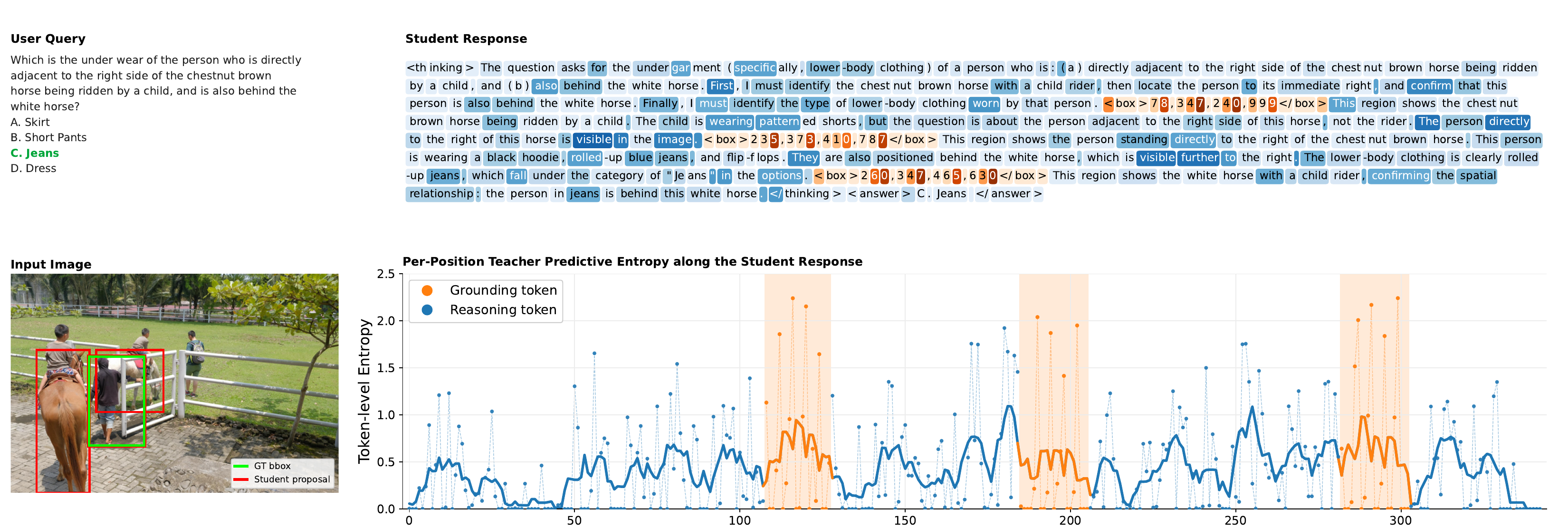}
        \label{fig:app12-b}
    \end{subfigure}
    \begin{subfigure}[t]{\linewidth}
        \centering
        \includegraphics[width=\linewidth]
        {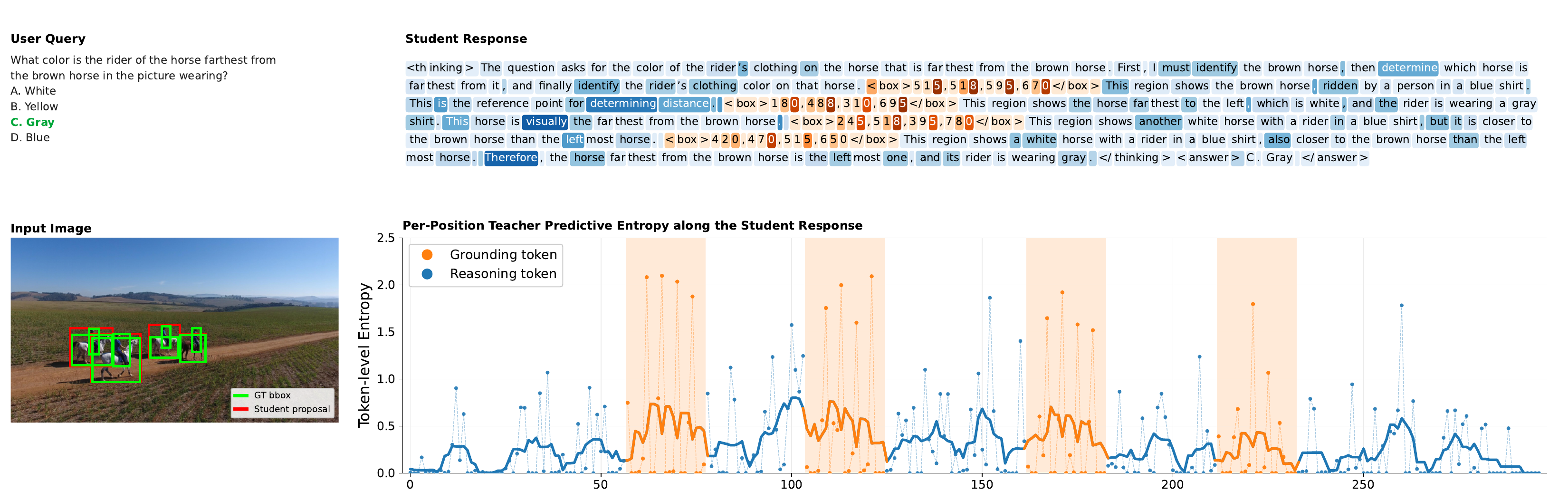}
        \label{fig:app12-c}
    \end{subfigure}
    \begin{subfigure}[t]{\linewidth}
        \centering
        \includegraphics[width=\linewidth]
        {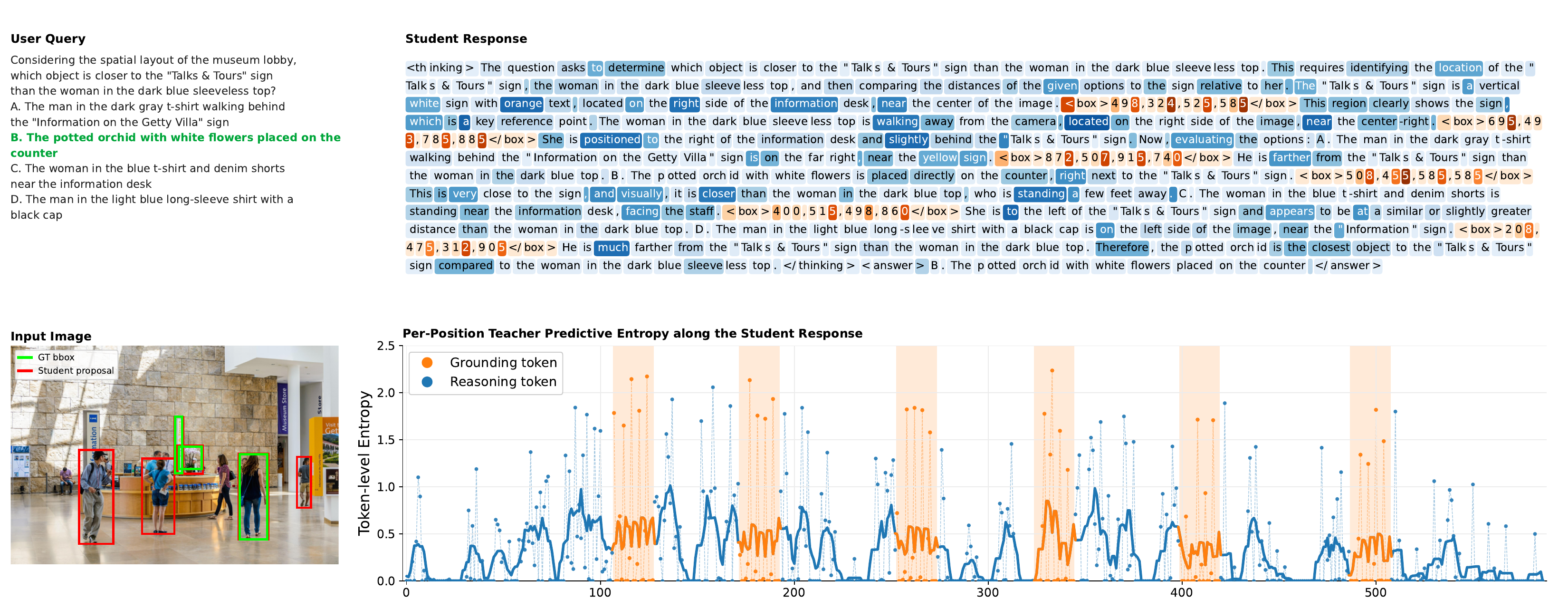}
        \label{fig:app12-d}
    \end{subfigure}

    \caption{Per-position teacher predictive entropy along the student rollout for TreeBench examples.
    }
    \label{fig:app12}
\end{figure}

Figures~\ref{fig:app11} and~\ref{fig:app12} present randomly sampled 8B MixOPD rollouts from VStar and TreeBench. For each student-generated prefix, we visualize the predictive entropy $H(q_t)$ of the privileged teacher distribution $q_t = \pi_{\mathrm{tea}}(\cdot \mid \widetilde{\mathbf{c}}_t)$, together with the model's grounding proposals. Four patterns emerge.

\textbf{Explicit and Inspectable Grounding.}
In the displayed cases, MixOPD pairs correct answers with accurate evidence localization, including examples where the relevant region is extremely small or must be identified through nontrivial spatial relations. Unlike ZwZ, VisionOPD, and ImagineOPD, which internalize privileged evidence implicitly, MixOPD expresses its intermediate visual thoughts through explicit image regions in the rollout. The resulting grounding sequence exposes the model's evidence selection and makes its reasoning trace directly inspectable.

\textbf{Grounding as Question-conditioned Visual Search.}
The TreeBench rollouts exhibit structured, question-conditioned visual search. The model successively grounds reference objects, candidate targets, and contextual regions needed to resolve their relations. Some student proposals also differ from the overlaid ground-truth boundaries while enclosing the same task-relevant referent. At a fixed grounding context, this behavior illustrates the distinction formalized by Definition~\ref{def:3}: multiple coordinate realizations can belong to the same valid evidence class. Proposition~\ref{prop:1} further shows why coordinate-level matching remains restrictive in such cases: even when the evidence-level distributions agree, their KL retains a within-class residual measuring how probability is allocated among exact coordinate traces.

\textbf{Localized Entropy within Grounding Spans.}
The entropy traces exhibit sharp, localized peaks within grounding spans, with uncertainty concentrated at a subset of coordinate-bearing positions. In several examples, positions encoding less-significant coordinate digits have higher entropy than those encoding more-significant digits, suggesting that fine numerical perturbations preserve spatial overlap more readily than coarse changes. Lemma~\ref{lem:app4} connects valid-realization dilution to the aggregate conditional-entropy budget across coordinate decisions; the observed coordinate diversity and localized entropy peaks are consistent with the dilution mechanism underlying Lemma~\ref{lem:1}.

\textbf{Complementary Token- and Span-level Signals.}
Pronounced teacher-entropy peaks also occur at reasoning positions outside parsed grounding spans. MixOPD leaves these positions at unit weight in~\Eqref{equ:3}, because complete-proposal geometry is unavailable. At gated positions, EOPD's additive forward-KL term provides mode-coverage supervision for retained teacher-supported branches that are under-covered by the student, as characterized by Corollary~\ref{cor:app1} and Lemma~\ref{lem:app7}. 
Outside successfully searched spans, EOPD acts without spatial reweighting; at the coordinate-bearing positions of successfully searched spans, MixOPD multiplies both the PPO-clipped OPD surrogate and the additive forward-KL term by the same detached spatial coefficient. Corollary~\ref{cor:app3} formalizes this local composition. Thus, EOPD provides token-level mode-coverage supervision, while MixOPD calibrates the strength of the resulting supervision using complete-proposal geometry. This division of labor provides a direct interpretation of their empirical complementarity in reasoning and grounding.

%% file: sections/apps/app_e/app_e.tex
\clearpage
\section{Theoretical Analysis}
\label{app:E}

This appendix provides the rigorous version of the analysis sketched in
\S\ref{sec:3.1}--\S\ref{sec:3.3}.  The central question is whether supervision
at coordinate-bearing token positions reflects a genuine grounding error or
only a different serialization of the same visual evidence.  We answer it in
three steps: we lift token probabilities to whole boxes and decompose their KL
through an evidence quotient, we characterize reverse-KL dilution and the
mode-coverage role of EOPD's forward-KL term, and prove geometry-selective
scaling directly for the signed PPO-clipped surrogate used in training.

\textbf{Scope.}
The analysis concerns proposal-local supervision at a fixed student-generated
grounding context.  The rollout policy, sampled trajectory, teacher
distributions, entropy gate, teacher-forced constrained search, parser, and
spatial coefficient are held fixed, so all gradient statements are
\emph{local semigradient} statements.  At the kinks of the PPO surrogate, the
same statements hold for the subgradient selected by automatic
differentiation.

\textbf{Notation.}
We use the notation of \S\ref{sec:3.1}--\S\ref{sec:3.3} throughout, without
restating it: the quantized box space \(\mathcal B\), the grounding span
\(\mathcal T(b)\) and its coordinate-decision trace \(\tau(b)\), the
coordinate-bearing positions \(\mathcal I(b_j)\), the student and privileged
teacher contexts \(\mathbf c_{a_j}\) and \(\widetilde{\mathbf c}_{a_j}\), the
box-level law \(P_u^{\mathcal I}\) of Def.~\ref{def:2}, the validity partition
\(\mathcal B_{\rm val}(\mathbf c)\)/\(\mathcal B_{\rm inv}(\mathbf c)\) and the
quotient map \(\kappa_{\mathbf c}\) of Def.~\ref{def:3}, the teacher-supported
box distributions \(P_{\rm tea}^{\mathcal B}\) and
\(\widehat P_{{\rm tea},K}^{\mathcal B}\), the spatial coefficient
\(\widehat\omega_{j,K}\), and the implemented surrogates
\(\ell_t^{\rm OPD}\), \(F_t\), \(S_t^{(\lambda_{\rm F})}\).
One deliberate difference is that we retain the span index
\(j\), which \S\ref{sec:3.3} suppresses after fixing a single span.  The one exception is the abbreviation
\begin{tightEq}
\[
d_{\rm J}(b,b')
\coloneqq
1-\operatorname{IoU}(b,b'),
\qquad b,b'\in\mathcal B,
\]
\end{tightEq}
for the Jaccard distance that the main text writes out inline; it denotes the
same quantity.  Since \(\mathcal B\) is finite, every displayed bound is a
finite-\(M\) statement, and any \(\Theta(\log M)\) shorthand refers to a family
of contexts or quantizations indexed by increasing \(M\) with uniform
constants.

\textbf{Organization.}
\S\ref{app:E1} gives the rigorous construction behind Def.~\ref{def:2} and
restates the implemented OPD--EOPD surrogate.  \S\ref{app:E2} connects that law
to evidence classes and proves Prop.~\ref{prop:1}.  \S\ref{app:E3} states the
assumptions and clarifies their roles.  \S\ref{app:E4} and \S\ref{app:E5}
analyze dilution and forward-KL mode coverage.  \S\ref{app:E6} studies the
practical spatial coefficient, and \S\ref{app:E7} proves the local
geometry-selective guarantee and recovers Thm.~\ref{thm:1} as a special case.

\input{sections/apps/app_e/app_e1}
\input{sections/apps/app_e/app_e2}
\input{sections/apps/app_e/app_e3}
\input{sections/apps/app_e/app_e4}
\input{sections/apps/app_e/app_e5}
\input{sections/apps/app_e/app_e6}
\input{sections/apps/app_e/app_e7}

\clearpage
\subsection*{Notation Table}

\input{table/tab_app10}

%% file: sections/apps/app_e/app_e1.tex
\subsection{Formal Setup and Implemented Surrogates}
\label{app:E1}

\subsubsection{The box-level law of Definition~\ref{def:2}, constructed}

Definition~\ref{def:2} assigns a probability to a whole box by multiplying
per-digit kernels. Making that construction rigorous requires saying which
decision tree the product runs over and how non-box outcomes are collected.
This subsection supplies exactly that; the resulting law is the
\(P_u^{\mathcal I}\) of the main text, not a new object.
Fix a grounding context \(\mathbf c=\mathbf c_{a_j}\). Recall from
\S\ref{sec:3.1} that \(\mathcal T(b)\) is the serialized span of
\(b\in\mathcal B\) and that \(\tau(b)\) is its ordered trace of
coordinate-bearing token decisions; structural tokens (tags, separators) are
not elements of \(\tau(b)\).

\begin{assumption}[Canonical Coordinate Grammar and Stopping]
\label{ass:app1}
At every context \(\mathbf c\), a finite-depth deterministic grammar inserts
all structural tokens and exposes only coordinate-bearing decision nodes. At
each such node the policy uses its full-vocabulary next-token kernel evaluated
on the candidate-specific canonical prefix. The stopped canonical traces
\(\{\tau(b):b\in\mathcal B\}\) are distinct leaves; every other decision trace
is assigned to the single absorbing malformed outcome \(\bot\).
\end{assumption}

The intervention fixes structure only: coordinate decisions are neither
restricted nor renormalized, so a nonnumeric or otherwise invalid decision is
absorbed into \(\bot\) rather than conditioned away. Variable lengths are
padded after stopping, which makes the decision-tree law normalized. This is
an analytic population device and not a description of the practical search in
Appendix~\ref{app:B5}.

\begin{definition}[Raw and Parsed Coordinate-Decision Laws]
\label{def:app1}
Let \(g_{\mathbf c}(y_{<\ell})\) be the deterministic full-token prefix
obtained by reinserting the structural grammar around a partial decision
trace. For a policy \(\pi_u\), the full-vocabulary decision kernel is
\begin{tightEq}
\[
K_{u,\ell}^{\mathbf c}(v\mid y_{<\ell})
\coloneqq
\pi_u\!\left(v\mid\mathbf c\oplus g_{\mathbf c}(y_{<\ell})\right),
\]
\end{tightEq}
with the absorbing kernel after stopping. Its product over the stopped-trace
space \(\mathcal Y_{\mathbf c}\) of padded depth \(L_{\mathbf c}\) defines the
\emph{raw} law
\begin{tightEq}
\[
\mathsf P_u^{\mathbf c}(y)
\coloneqq
\prod_{\ell=1}^{L_{\mathbf c}}
K_{u,\ell}^{\mathbf c}(y_\ell\mid y_{<\ell}),
\]
\end{tightEq}
and \(\phi_{\mathbf c}:\mathcal Y_{\mathbf c}\to\Omega_{\mathbf c}
=\tau(\mathcal B)\cup\{\bot\}\) is the canonical parser. The parsed law is the
pushforward
\(
P_u^{\mathcal I}(s\mid\mathbf c)
\coloneqq
(\phi_{\mathbf c\#}\mathsf P_u^{\mathbf c})(s)
\),
which on canonical boxes reproduces Def.~\ref{def:2} exactly:
\begin{tightEq}
\begin{equation}
\label{equ:app1}
P_u^{\mathcal I}(\tau(b)\mid\mathbf c)
=
\prod_{\ell=1}^{|\tau(b)|}
K_{u,\ell}^{\mathbf c}
\!\left(\tau(b)_\ell\mid\tau(b)_{<\ell}\right).
\end{equation}
\end{tightEq}
Writing
\(
\mathsf G_{\mathbf c}
\coloneqq
\{y:\phi_{\mathbf c}(y)\ne\bot\}
\),
the induced box law on well-formed outcomes is
\begin{tightEq}
\[
P_u^{\mathcal B}(b\mid\mathbf c,\mathsf G_{\mathbf c})
\coloneqq
\frac{P_u^{\mathcal I}(\tau(b)\mid\mathbf c)}
{1-P_u^{\mathcal I}(\bot\mid\mathbf c)},
\qquad
P_u^{\mathcal I}(\bot\mid\mathbf c)<1 .
\]
\end{tightEq}
\end{definition}

\begin{lemma}[Normalization and Canonical Atoms]
\label{lem:app1}
The laws \(\mathsf P_u^{\mathbf c}\), \(P_u^{\mathcal I}\), and
\(P_u^{\mathcal B}\) are normalized, and every canonical trace has a singleton
parser fiber.
\end{lemma}

\begin{proof}
Iterated summation of the full-vocabulary kernels, including the absorbing
kernel after stopping, gives
\(\sum_y\mathsf P_u^{\mathbf c}(y)=1\); a pushforward preserves total mass.
Distinct stopped leaves give
\(\phi_{\mathbf c}^{-1}(\tau(b))=\{\tau(b)\}\), and ordinary conditioning
normalizes \(P_u^{\mathcal B}\).
\end{proof}

For the canonical atom \(b_j\) of a well-formed realized span, the
candidate-specific prefixes in \eqref{equ:app1} are exactly its realized
prefixes at the positions \(\mathcal I(b_j)\). Its log-density ratio is
therefore the sum of the sampled token log-ratios at precisely the positions
reweighted by MixOPD, and structural-token probabilities are intentionally
absent. The outcome \(\bot\) absorbs malformed, truncated, out-of-range, and
noncanonical traces, and belongs to the evidence-failure class of
Def.~\ref{def:3}.

\subsubsection{Implemented local surrogates}

We restate the objective of \S\ref{sec:2.2} and Appendix~\ref{app:B2} in the
per-position form used below; no quantity here is new. At a student-generated
prefix write
\begin{tightEq}
\[
p_t^{\rm old}(v)
\coloneqq
\pi_{\theta_{\rm old}}(v\mid\mathbf c_t),
\qquad
p_t^\theta(v)
\coloneqq
\pi_\theta(v\mid\mathbf c_t),
\qquad
q_t(v)
\coloneqq
\pi_{\rm tea}(v\mid\widetilde{\mathbf c}_t),
\]
\end{tightEq}
let \(\mathcal S_t^{L}\subseteq\mathcal V\) be the teacher's Top-\(L\) token
set with mass \(Z_t^{L}=q_t(\mathcal S_t^{L})\), and let
\(\bar q_t^{\,L}(v)\coloneqq q_t(v)\mathbf 1\{v\in\mathcal S_t^{L}\}/Z_t^{L}\).
The token truncation level \(L\) is distinct from the number \(K\) of
coordinate candidates used to estimate Spatial Divergence.

\begin{definition}[Implemented OPD--EOPD Family]
\label{def:app2}
With \(C_A>0\) the sampled log-ratio clip and
\(\epsilon_{\rm clip}\in(0,1)\) the PPO clip, set
\begin{tightEq}
\begin{align}
A_t
&\coloneqq
\log q_t(x_t)-\log p_t^{\rm old}(x_t),
&
\widehat A_t
&\coloneqq
\operatorname{sg}\!\left[
\operatorname{clip}(A_t,-C_A,C_A)
\right],
\nonumber\\
\varrho_t(\theta)
&\coloneqq
\frac{p_t^\theta(x_t)}{p_t^{\rm old}(x_t)},
&
F_t(\theta)
&\coloneqq
\mathcal D_{\rm FKL}(\bar q_t^{\,L},p_t^\theta),
\nonumber
\end{align}
\end{tightEq}
\begin{tightEq}
\[
\ell_t^{\rm OPD}(\theta)
\coloneqq
\max\!\left\{
-\varrho_t(\theta)\widehat A_t,\,
-\operatorname{clip}
(\varrho_t(\theta),1-\epsilon_{\rm clip},1+\epsilon_{\rm clip})
\widehat A_t
\right\},
\qquad
g_t
\coloneqq
\mathbf1\{H(q_t)>\eta_H\},
\]
\end{tightEq}
so that the implemented local surrogate of \S\ref{sec:2.2} is
\(
S_t^{(\lambda_{\rm F})}(\theta)
=
\ell_t^{\rm OPD}(\theta)+\lambda_{\rm F}g_tF_t(\theta)
\).
Unlike \(F_t\), the OPD term is a signed sampled policy-gradient surrogate
rather than an analytic KL loss backpropagated through the vocabulary
distribution.
\end{definition}

For distributional comparison only, write
\(
R_t(\theta)\coloneqq \mathcal D_{\rm RKL}(p_t^\theta,q_t)
\).
At \(\theta=\theta_{\rm old}\), if sampled-log-ratio clipping is inactive on
the rollout-policy support, the conditional expected semigradient of
\(\ell_t^{\rm OPD}\) equals \(\nabla_\theta R_t|_{\theta_{\rm old}}\); this is
the first-update identity behind the reverse-KL reading of OPD
(Lem.~\ref{lem:app5}). We use \(R_t\) only as a reference and analyze
spatial weighting on the implemented surrogate. The teacher,
\(\bar q_t^{\,L}\), \(g_t\), and \(\widehat A_t\) are held fixed, and
finite-vocabulary softmax gives the required full support.

\begin{definition}[Detached Coordinate-Span Calibration]
\label{def:app3}
With \(\widehat\omega_{j,K}\in[0,1]\) the spatial coefficient of span \(j\)
and \(w_t\) the token weight of \Eqref{equ:3}, define the span-level
surrogate and its MixOPD counterpart as in \S\ref{sec:3.3}:
\begin{tightEq}
\[
S_j^{(\lambda_{\rm F})}(\theta)
\coloneqq
\sum_{t\in\mathcal I(b_j)}
S_t^{(\lambda_{\rm F})}(\theta),
\qquad
\widetilde S_j^{(\lambda_{\rm F})}(\theta)
\coloneqq
\operatorname{sg}(\widehat\omega_{j,K})
S_j^{(\lambda_{\rm F})}(\theta).
\]
\end{tightEq}
Consequently, for a fixed rollout and any selected local gradient or
subgradient \(G_j\in\partial_\theta S_j^{(\lambda_{\rm F})}\),
\begin{tightEq}
\begin{equation}
\label{equ:app2}
\widetilde G_j
=
\widehat\omega_{j,K}G_j,
\qquad
\bigl|\widetilde S_j^{(\lambda_{\rm F})}\bigr|
=
\widehat\omega_{j,K}\bigl|S_j^{(\lambda_{\rm F})}\bigr|.
\end{equation}
\end{tightEq}
Non-grounding and structural positions retain unit weight.
\end{definition}

These identities are valid even though \(S_j^{(\lambda_{\rm F})}\) is signed.
EOPD changes the distributional signal by adding a mode-covering component,
whereas Spatial Divergence independently changes the local magnitude of the
complete implemented signal.

%% file: sections/apps/app_e/app_e2.tex
\subsection{From Coordinate Decisions to Evidence Classes}
\label{app:E2}

\subsubsection{Autoregressive and parser decompositions}

The grammar intervention of Assump.~\ref{ass:app1} yields an ordinary
autoregressive law on a smaller decision tree, whose chain rule contains
exactly the coordinate-bearing positions calibrated by MixOPD.

\begin{lemma}[Coordinate-Decision KL Chain Rule]
\label{lem:app2}
Let \(\mathsf P\) and \(\mathsf Q\) be two raw stopped decision-trace laws at
a fixed grounding context, with full-vocabulary kernels \(p_\ell\) and
\(q_\ell\). If \(\mathsf P\ll\mathsf Q\), then
\begin{tightEq}
\begin{equation}
\label{equ:app3}
D_{\rm KL}(\mathsf P\|\mathsf Q)
=
\sum_{\ell=1}^{L_{\mathbf c}}
\mathbb E_{Y_{<\ell}\sim\mathsf P}
\left[
D_{\rm KL}
\!\left(
p_\ell(\cdot\mid Y_{<\ell})
\,\middle\|\,
q_\ell(\cdot\mid Y_{<\ell})
\right)
\right],
\end{equation}
\end{tightEq}
and exchanging the two laws gives the same identity in the opposite
direction. Writing \(P^{\mathcal I}=\phi_{\mathbf c\#}\mathsf P\) and
\(Q^{\mathcal I}=\phi_{\mathbf c\#}\mathsf Q\), the parsed law satisfies
\begin{tightEq}
\begin{equation}
\label{equ:app4}
D_{\rm KL}(\mathsf P\|\mathsf Q)
=
D_{\rm KL}(P^{\mathcal I}\|Q^{\mathcal I})
+
\mathbb E_{s\sim P^{\mathcal I}}
D_{\rm KL}
\!\left(
\mathsf P(\cdot\mid\phi_{\mathbf c}=s)
\,\middle\|\,
\mathsf Q(\cdot\mid\phi_{\mathbf c}=s)
\right).
\end{equation}
\end{tightEq}
\end{lemma}

\begin{proof}
Autoregressive factorization gives
\(
\log[\mathsf P(Y)/\mathsf Q(Y)]
=
\sum_{\ell}\log[p_\ell(Y_\ell\mid Y_{<\ell})/q_\ell(Y_\ell\mid Y_{<\ell})]
\);
taking expectations and applying the tower property proves
\eqref{equ:app3}, and exchanging the laws gives the reverse direction.
For \eqref{equ:app4}, factor each raw law into its parsed mass and
its conditional law inside the corresponding parser fiber, then average the
resulting log-density ratio.
\end{proof}

\begin{remark}[Rollout-conditioned local forward KL]
\label{rem:app1}
The teacher-side direction of \eqref{equ:app3} averages over
teacher-generated decision prefixes, whereas EOPD evaluates \(F_t\) at
\emph{student}-generated prefixes against the truncated target
\(\bar q_t^{\,L}\). Appendix~\ref{app:E5} therefore analyzes \(F_t\) as a
rollout-conditioned local forward-KL term rather than as a term of this chain
rule.
\end{remark}

\subsubsection{Evidence quotient}

We use the validity partition and quotient map of Def.~\ref{def:3} without
change: \(\mathcal B_{\rm val}(\mathbf c)\) collects the boxes that ground the
targeted evidence \(e(\mathbf c)\),
\(\mathcal B_{\rm inv}(\mathbf c)=\mathcal B\setminus\mathcal B_{\rm val}
(\mathbf c)\), and
\(\kappa_{\mathbf c}:\Omega_{\mathbf c}\to\mathcal Z(\mathbf c)
=\{e(\mathbf c),\nev(\mathbf c)\}\)
sends \(\tau(b)\) to \(e(\mathbf c)\) iff \(b\in\mathcal B_{\rm val}
(\mathbf c)\). The point worth making explicit is that invalid
boxes and the malformed outcome \(\bot\) share the same failure fiber, and
that validity is semantic, not an IoU threshold.

\begin{proposition}[Validity--Serialization Decomposition]
\label{prop:app1}
Let \(P^{\mathcal I},Q^{\mathcal I}\) be normalized parsed
coordinate -decision laws with pushforwards
\(P^{\mathcal Z}=\kappa_{\mathbf c\#}P^{\mathcal I}\) and
\(Q^{\mathcal Z}=\kappa_{\mathbf c\#}Q^{\mathcal I}\). If
\(P^{\mathcal I}\ll Q^{\mathcal I}\), then
\begin{tightEq}
\begin{equation}
\label{equ:app5}
D_{\rm KL}(P^{\mathcal I}\|Q^{\mathcal I})
=
D_{\rm KL}(P^{\mathcal Z}\|Q^{\mathcal Z})
+
\mathbb E_{z\sim P^{\mathcal Z}}
D_{\rm KL}
\!\left(
P^{\mathcal I}(\cdot\mid z)
\,\middle\|\,
Q^{\mathcal I}(\cdot\mid z)
\right),
\end{equation}
\end{tightEq}
and the same identity holds with the two laws exchanged whenever
\(Q^{\mathcal I}\ll P^{\mathcal I}\). This is Prop.~\ref{prop:1}.
\end{proposition}

\begin{proof}
For \(s\in\Omega_{\mathbf c}\) with \(z=\kappa_{\mathbf c}(s)\), factor
\begin{tightEq}
\[
\frac{P^{\mathcal I}(s)}{Q^{\mathcal I}(s)}
=
\frac{P^{\mathcal Z}(z)}{Q^{\mathcal Z}(z)}
\cdot
\frac{P^{\mathcal I}(s\mid z)}{Q^{\mathcal I}(s\mid z)} .
\]
\end{tightEq}
Taking logarithms, averaging under \(P^{\mathcal I}\), and grouping by \(z\)
proves \eqref{equ:app5}; the opposite direction follows by the same argument.
\end{proof}

The first term measures disagreement in grounding validity. The second is a
nonnegative within-class residual; on the valid fiber it measures the
allocation among distinct coordinate traces that ground the same evidence.
A coordinate-token KL can therefore remain strictly positive after the
evidence-level laws agree exactly, which is precisely the mismatch MixOPD
calibrates.

\begin{remark}[Complete two-stage decomposition]
\label{rem:app2}
Combining Lem.~\ref{lem:app2} and Prop.~\ref{prop:app1} splits the
raw coordinate-decision reverse KL into evidence disagreement, the
within-class residual, and the nonnegative parser-fiber residual of
\eqref{equ:app4}. The last term vanishes on every canonical atom,
whose parser fiber is a singleton by Lem.~\ref{lem:app1}, while
the aggregated malformed outcome can retain a nonzero residual. The evidence
decomposition is therefore stated for the normalized parsed law.
\end{remark}

%% file: sections/apps/app_e/app_e3.tex
\subsection{Assumptions and Their Roles}
\label{app:E3}

The results below use four separate assumptions: valid-realization dilution,
student concentration on its own trace, teacher-core reliability, and EOPD
branch recovery. The first two generalize the hypotheses of
Assump.~\ref{ass:1} and Lem.~\ref{lem:1}; the last two have no main-text
counterpart, because \S\ref{sec:3.3} states Thm.~\ref{thm:1} under the clean
\emph{valid-support} condition that they relax. The dilution count \(M\) is
distinct from the practical position-wise cap \(M_{\rm c}\).

\begin{assumption}[Bounded Probability Dilution]
\label{ass:app2}
At a fixed context \(\mathbf c\), the teacher assigns total mass
\(\rho\ge\rho_{\min}>0\) to \(M\ge2\) distinct valid boxes
\(\{b_m\}_{m=1}^{M}\subseteq\mathcal B_{\rm val}(\mathbf c)\), and for fixed
\(\delta\in(0,1)\) and \(1\le\Gamma\le M^{1-\delta}\) their box-level
probabilities satisfy
\begin{tightEq}
\begin{equation}
\label{equ:app6}
\frac{\rho}{\Gamma M}
\le
P_{\rm tea}^{\mathcal I}(\tau(b_m)\mid\widetilde{\mathbf c})
\le
\frac{\Gamma\rho}{M},
\qquad m=1,\ldots,M .
\end{equation}
\end{tightEq}
Their Jaccard diameter is at most \(\varepsilon\).
\end{assumption}

This is Assump.~\ref{ass:1} with the uniform lower bound
\(\rho\ge\rho_{\min}\) made explicit, which is what turns the finite-\(M\)
bounds below into rate statements along a family. As in the main text,
\(\Gamma\) permits nonuniform teacher allocation while
\(\Gamma\le M^{1-\delta}\) excludes concentration on a fixed number of
traces, so the largest normalized atom is at most \(M^{-\delta}\).

\begin{assumption}[Student Trace Concentration]
\label{ass:app3}
For the realized valid student proposal \(b_j\), its box-level probability
under the rollout policy satisfies
\begin{tightEq}
\begin{equation}
\label{equ:app7}
p_j
\coloneqq
P_{\theta_{\rm old}}^{\mathcal I}(\tau(b_j)\mid\mathbf c)
\ge
p_0M^{-\beta},
\qquad
p_0>0,
\quad
0\le\beta<\delta .
\end{equation}
\end{tightEq}
\end{assumption}

The main text works with the case \(\beta=0\), that is, a fixed floor
\(p_j\ge p_0\); all statements below are read at \(\beta=0\) unless noted.
Allowing \(\beta>0\) only makes explicit that the pointwise pressure depends
on the gap between the teacher's dilution rate \(\delta\) and the student's
own concentration rate \(\beta\). Along a growing family,
\(\rho_{\min},\delta,p_0,\beta\) are uniform in \(M\); only \(\Gamma\), the
context, and the induced laws may vary.

\begin{assumption}[Reliable Teacher Core]
\label{ass:app4}
The population teacher box law \(P_{\rm tea}^{\mathcal B}\) admits a nonempty
context-dependent \emph{valid core}
\(\varnothing\ne\mathcal B_{\rm core}(\mathbf c)\subseteq
\mathcal B_{\rm val}(\mathbf c)\) with
\begin{tightEq}
\begin{equation}
\label{equ:app8}
P_{\rm tea}^{\mathcal B}
\!\left(\mathcal B_{\rm core}(\mathbf c)\right)
\ge1-\nu_{\mathbf c},
\qquad
\sup_{\substack{
b\in\mathcal B_{\rm val}(\mathbf c)\\
\widetilde b\in\mathcal B_{\rm core}(\mathbf c)
}}
d_{\rm J}(b,\widetilde b)
\le\varepsilon_{\rm core},
\end{equation}
\end{tightEq}
for \(\nu_{\mathbf c},\varepsilon_{\rm core}\in[0,1]\).
\end{assumption}

This relaxes the valid-support condition of \S\ref{sec:3.3}, which is the
special case \(\mathcal B_{\rm core}(\mathbf c)=\mathcal B_{\rm val}
(\mathbf c)\) and \(\nu_{\mathbf c}=0\); the cross-radius then reduces to the
main-text diameter, \(\varepsilon_{\rm core}=\varepsilon\). In general
\(\varepsilon_{\rm core}\le\varepsilon\), since the core is contained in the
valid set. The off-core mass \(\nu_{\mathbf c}\) upper-bounds semantically
invalid well-formed proposals but may also include low-mass valid outliers,
and the cross-radius ensures that the high-mass core geometrically covers
every valid realization. Malformed probability has already been removed by
conditioning on \(\mathsf G_{\mathbf c}\).

\begin{assumption}[Gate Coverage of a Retained Missing Mode]
\label{ass:app5}
At every local position to which the EOPD recovery guarantee is applied,
there is a branch \(\mathcal A_t\subseteq\mathcal S_t^L\) with
\begin{tightEq}
\begin{equation}
\label{equ:app9}
g_t=1,
\qquad
\bar q_t^{\,L}(\mathcal A_t)-p_t^\theta(\mathcal A_t)\ge\gamma_t>0 .
\end{equation}
\end{tightEq}
\end{assumption}

The recovery guarantee thus requires three conditions at the student prefix:
activation of the entropy gate, retention of the relevant teacher-supported
branch after Top-\(L\) truncation, and student under-coverage of that branch.
Appendix~\ref{app:E4} characterizes the entropy signal motivating the gate;
its empirical coverage is assessed separately in \S\ref{sec:analysis}.

%% file: sections/apps/app_e/app_e4.tex
\subsection{Reverse KL under Valid-Realization Dilution}
\label{app:E4}

This subsection proves Lem.~\ref{lem:1} and records the entropy signature that
the dilution mechanism leaves on the teacher's coordinate decisions. For
\(a,b\in[0,1]\) we write
\begin{tightEq}
\[
\operatorname{kl}(a\|b)
\coloneqq
a\log\frac ab+(1-a)\log\frac{1-a}{1-b},
\qquad
h_2(a)
\coloneqq
-a\log a-(1-a)\log(1-a),
\]
\end{tightEq}
with the standard continuous extensions at the boundary.

\begin{lemma}[Dilution-Induced Exact-Coordinate Pressure]
\label{lem:app3}
Under Assumps.~\ref{ass:app2} and~\ref{ass:app3}, let
\(b_j=b_{m^\star}\) be the realized valid proposal and recall from \S\ref{app:A1}
the coordinate-trace log-density ratio
\begin{tightEq}
\[
r_j^{\rm raw}
=
\log
\frac{p_j}
{P_{\rm tea}^{\mathcal I}(\tau(b_j)\mid\widetilde{\mathbf c})} .
\]
\end{tightEq}
Then
\begin{tightEq}
\begin{equation}
\label{equ:app10}
\log\frac{Mp_j}{\Gamma\rho}
\le
r_j^{\rm raw}
\le
\log\frac{\Gamma Mp_j}{\rho},
\end{equation}
\end{tightEq}
and consequently
\begin{tightEq}
\begin{equation}
\label{equ:app11}
(\delta-\beta)\log M+\log p_0
\le
r_j^{\rm raw}
\le
(2-\delta)\log M+\log\frac{1}{\rho_{\min}} .
\end{equation}
\end{tightEq}
Moreover, for the realized well-formed span,
\begin{tightEq}
\begin{equation}
\label{equ:app12}
r_j^{\rm raw}
=
\sum_{t\in\mathcal I(b_j)}
\log\frac{p_t^{\rm old}(x_t)}{q_t(x_t)}
=
-\sum_{t\in\mathcal I(b_j)}A_t,
\end{equation}
\end{tightEq}
so along any problem family satisfying the assumptions uniformly,
\(r_j^{\rm raw}=\Theta(\log M)\). Applying only
\(\Gamma\le M^{1-\delta}\) together with \(\rho\le1\) to the left of
\eqref{equ:app10}, and with \(p_j\le1\) to its right, already yields
\begin{tightEq}
\[
\delta\log M+\log p_j
\le
r_j^{\rm raw}
\le
(2-\delta)\log M+\log\frac1\rho ,
\]
\end{tightEq}
which is exactly Lem.~\ref{lem:1}; \eqref{equ:app11} then substitutes the
uniform floors \(p_j\ge p_0M^{-\beta}\) and \(\rho\ge\rho_{\min}\) to turn
those realized-value bounds into rates in \(M\).
\end{lemma}

\begin{proof}
The allocation bounds \eqref{equ:app6} give
\(
Mp_j/(\Gamma\rho)
\le
p_j/P_{\rm tea}^{\mathcal I}(\tau(b_j)\mid\widetilde{\mathbf c})
\le
\Gamma Mp_j/\rho
\),
which proves \eqref{equ:app10}. For the lower rate use
\(p_j\ge p_0M^{-\beta}\), \(\Gamma\le M^{1-\delta}\), and \(\rho\le1\); for
the upper rate use \(p_j\le1\), the same bound on \(\Gamma\), and
\(\rho\ge\rho_{\min}\). Finally, the canonical-atom product
\eqref{equ:app1} contains exactly the realized positions
\(\mathcal I(b_j)\), which proves \eqref{equ:app12}.
\end{proof}

\begin{remark}[Pressure, clipping, and the implemented surrogate]
\label{rem:app3}
The quantity \(r_j^{\rm raw}\) is the \emph{unclipped} sampled log-density
ratio and becomes positive once \(M>p_0^{-1/(\delta-\beta)}\). OPD clips each
\(A_t\) before constructing the PPO surrogate, yielding
\begin{tightEq}
\[
r_j^{\rm clip}
\coloneqq
-\sum_{t\in\mathcal I(b_j)}
\operatorname{clip}(A_t,-C_A,C_A),
\qquad
\left|r_j^{\rm clip}\right|
\le
C_A\left|\mathcal I(b_j)\right| .
\]
\end{tightEq}
Clipping thus caps each token's contribution while preserving that token's
sign, so every coordinate token within a valid proposal can still be penalized;
PPO ratio clipping then determines the update after the initial rollout
policy. Lem.~\ref{lem:app3} characterizes the pre-clipping
serialization pressure; Thm.~\ref{thm:app1} characterizes the implemented
surrogate directly.
\end{remark}

\begin{remark}[Pointwise pressure does not by itself imply aggregate growth]
\label{rem:app4}
Lem.~\ref{lem:app3} is a statement about the realized atom, which is
the quantity MixOPD actually reweights and the quantity measured in
\S\ref{app:A1}. It does not assert an \(\Omega(\log M)\) lower bound on the
population coordinate KL: an atom of mass \(\Theta(M^{-\beta})\) contributes
only \(\Theta(M^{-\beta}\log M)\) to that KL. An aggregate statement would
additionally require a fixed atom mass, or nonvanishing total student mass on
\(\{b_m\}_{m=1}^{M}\) together with controlled conditional entropy. We make no
such claim, and none is needed: the main text's argument and the calibration
itself are pointwise.
\end{remark}

\begin{lemma}[Entropy Signature of Dilution]
\label{lem:app4}
Under Assump.~\ref{ass:app2}, the teacher allocation conditioned on
\(\{b_m\}_{m=1}^{M}\), namely
\(\bar q_m=P_{\rm tea}^{\mathcal I}(\tau(b_m)\mid\widetilde{\mathbf c})/\rho\),
satisfies
\begin{tightEq}
\begin{equation}
\label{equ:app13}
H(\bar q)
\ge
\log\frac{M}{\Gamma}
\ge
\delta\log M,
\end{equation}
\end{tightEq}
and the parsed coordinate-decision law satisfies
\begin{tightEq}
\begin{equation}
\label{equ:app14}
H\!\left(P_{\rm tea}^{\mathcal I}\right)
\ge
h_2(\rho)+\rho\delta\log M
\ge
\rho_{\min}\delta\log M .
\end{equation}
\end{tightEq}
\end{lemma}

\begin{proof}
Since \(\|\bar q\|_\infty\le\Gamma/M\) and Shannon entropy is at least
min-entropy, \eqref{equ:app13} follows. Decomposing
\(P_{\rm tea}^{\mathcal I}\) over \(\{b_m\}_{m=1}^{M}\) and its complement
gives
\(
H(P_{\rm tea}^{\mathcal I})
=h_2(\rho)+\rho H(\bar q)+(1-\rho)H(\cdot\mid\text{complement})
\),
omitting zero-mass terms. Dropping the last nonnegative
term proves \eqref{equ:app14}.
\end{proof}

Deterministic parsing gives
\(H(\mathsf P_{\rm tea}^{\mathbf c})\ge H(P_{\rm tea}^{\mathcal I})\), so
\eqref{equ:app14} lower-bounds the \emph{total} conditional-entropy
budget spread across the coordinate decisions of the span. Being an aggregate
bound, it permits that entropy to concentrate at a subset of those decisions,
which is what the per-position traces in \S\ref{app:D4} display and what the
entropy gate of Assump.~\ref{ass:app5} exploits.

%% file: sections/apps/app_e/app_e5.tex
\subsection{Forward KL and EOPD}
\label{app:E5}

We work at one fixed student-generated prefix and omit \(t\) when no
ambiguity arises, writing \(p=p_t^\theta\), \(q=q_t\), and
\(\bar q=\bar q_t^{\,L}\). The analytic reverse KL
\(R=\mathcal D_{\rm RKL}(p,q)\) serves only as a distributional reference; the
implemented reverse branch remains \(\ell_t^{\rm OPD}\), and the forward KL
\(F=\mathcal D_{\rm FKL}(\bar q,p)\) enters the additive surrogate directly.

\begin{lemma}[PPO-Surrogate Bound and Initial RKL Bridge]
\label{lem:app5}
Let \(d_t=-\widehat A_t\). At every differentiable point,
\begin{tightEq}
\begin{equation}
\label{equ:app15}
\nabla_\theta\ell_t^{\rm OPD}
=
\chi_t(\theta)d_t\varrho_t(\theta)
\nabla_\theta\log p_t^\theta(x_t),
\end{equation}
\end{tightEq}
where the selected branch coefficient is
\begin{tightEq}
\[
\chi_t(\theta)\in
\begin{cases}
\{0\},&d_t>0,\ \varrho_t<1-\epsilon_{\rm clip},\\
\{0\},&d_t<0,\ \varrho_t>1+\epsilon_{\rm clip},\\
[0,1],&d_t>0,\ \varrho_t=1-\epsilon_{\rm clip},\\
[0,1],&d_t<0,\ \varrho_t=1+\epsilon_{\rm clip},\\
\{1\},&\text{otherwise},
\end{cases}
\]
\end{tightEq}
and the gradient vanishes whenever \(d_t=0\). Moreover the surrogate is
bounded below,
\begin{tightEq}
\begin{equation}
\label{equ:app16}
\ell_t^{\rm OPD}(\theta)
\ge
-(1+\epsilon_{\rm clip})C_A .
\end{equation}
\end{tightEq}
At \(\theta=\theta_{\rm old}\), if
\(\left|\log[p_t^{\rm old}(x_t)/q_t(x_t)]\right|<C_A\), then
\begin{tightEq}
\begin{equation}
\label{equ:app17}
\ell_t^{\rm OPD}(\theta_{\rm old})
=
\log\frac{p_t^{\rm old}(x_t)}{q_t(x_t)},
\end{equation}
\end{tightEq}
and if the same bound holds for every
\(v\in\operatorname{supp}p_t^{\rm old}\), then the expected semigradient
coincides with that of the reverse KL,
\(
\mathbb E_{X\sim p_t^{\rm old}}
[\nabla_\theta\ell_t^{\rm OPD}]_{\theta_{\rm old}}
=
\nabla_\theta\mathcal D_{\rm RKL}(p_t^\theta,q_t)|_{\theta_{\rm old}}
\).
\end{lemma}

\begin{proof}
Write
\(
\ell_t^{\rm OPD}
=\max\{\varrho_td_t,\operatorname{clip}(\varrho_t,1-\epsilon_{\rm clip},
1+\epsilon_{\rm clip})d_t\}
\).
Differentiating the active branch and using
\(\nabla_\theta\varrho_t=\varrho_t\nabla_\theta\log p_t^\theta(x_t)\) gives
\eqref{equ:app15}. If \(d_t\ge0\) the loss is nonnegative; if \(d_t<0\)
its clipped branch is at least \((1+\epsilon_{\rm clip})d_t\), proving
\eqref{equ:app16}. At the rollout policy \(\varrho_t=1\), so both PPO
branches equal \(d_t\), which gives \eqref{equ:app17}. Under the
support-wise condition, the resulting expectation is the score-function
expression for the reverse-KL gradient, the derivative of the normalizing
term having zero expectation.
\end{proof}

\begin{remark}
\label{rem:app5}
\Eqref{equ:app17} and the bridge identity describe the initial rollout
policy under their stated clipping conditions. After policy drift, the live
ratio and PPO clipping determine the update. Because \(\widehat\omega_{j,K}\)
depends on the complete sampled box and can correlate with the coordinate
tokens, the implementation-level analysis below works with the detached
weighted surrogate of Def.~\ref{def:app3}.
\end{remark}

\begin{lemma}[Forward-KL Coverage Barrier]
\label{lem:app6}
Let \(\mathcal A\subseteq\mathcal V\) and write \(s=p(\mathcal A)\), \(\bar r=\bar q(\mathcal A)\). For
\(0<s<1\),
\begin{tightEq}
\begin{equation}
\label{equ:app18}
\mathcal D_{\rm FKL}(\bar q,p)
\ge
\operatorname{kl}(\bar r\|s)
\ge
\bar r\log\frac1s-h_2(\bar r).
\end{equation}
\end{tightEq}
In particular, for \(\bar r>0\) the bound diverges as \(s\downarrow0\), whereas the
corresponding coarse-grained reverse-KL bound
\(\mathcal D_{\rm RKL}(p,q)\ge\operatorname{kl}(s\|q(\mathcal A))\) converges to the
finite value \(-\log(1-q(\mathcal A))\).
\end{lemma}

\begin{proof}
Conditioning on the indicator of \(\mathcal A\) and dropping the nonnegative
conditional terms gives the first inequality in \eqref{equ:app18} and
its reverse-KL analogue. Expanding
\(
\operatorname{kl}(\bar r\|s)
=-h_2(\bar r)+\bar r\log(1/s)+(1-\bar r)\log[1/(1-s)]
\)
and dropping the last nonnegative term proves the second inequality; the
stated limits follow by inspection.
\end{proof}

This asymmetry in barrier strength is the reason EOPD adds a forward rather
than a reverse term: only the forward direction penalizes an unboundedly
under-covered teacher branch.

\begin{corollary}[Coverage Barrier of the Implemented Additive Surrogate]
\label{cor:app1}
Let \(\lambda_{\rm F}>0\) and \(g_t=1\). For any retained branch
\(\mathcal A\subseteq\mathcal S_t^L\) with \(s=p_t^\theta(\mathcal A)\) and
\(\bar r=\bar q_t^{\,L}(\mathcal A)>0\),
\begin{tightEq}
\begin{equation}
\label{equ:app19}
S_t^{(\lambda_{\rm F})}(\theta)
\ge
-(1+\epsilon_{\rm clip})C_A
+
\lambda_{\rm F}
\left[
\bar r\log\frac1s-h_2(\bar r)
\right].
\end{equation}
\end{tightEq}
The implemented additive surrogate therefore retains a diverging coverage
barrier as \(s\downarrow0\), despite its signed PPO component.
\end{corollary}

\begin{proof}
Combine \eqref{equ:app16} and \eqref{equ:app18}.
\end{proof}

\begin{lemma}[Missing-Mode Gradients]
\label{lem:app7}
Let \(o\) be the live student logits and \(p=\operatorname{softmax}(o)\). For
every token \(i\),
\begin{tightEq}
\begin{equation}
\label{equ:app20}
\frac{\partial R}{\partial o_i}
=
p_i\left(\log\frac{p_i}{q_i}-R\right),
\qquad
\frac{\partial F}{\partial o_i}
=
p_i-\bar q_i .
\end{equation}
\end{tightEq}
If \(i\in\mathcal S_t^L\) and \(\bar q_i>0\), then
\(\partial F/\partial o_i\to-\bar q_i\) as \(p_i\downarrow0\), while the
reverse-KL reference gradient vanishes under full teacher support. Adding a
common scalar \(a\) to all logits in a branch \(\mathcal A\subseteq\mathcal S_t^L\),
with \(s=p(\mathcal A)\) and \(\bar r=\bar q(\mathcal A)\), gives
\begin{tightEq}
\begin{align}
\frac{\partial F}{\partial a}
&=
s-\bar r,
\label{equ:app21}
\\
G_t^{\rm OPD}(\mathcal A)
\coloneqq
\frac{\partial\ell_t^{\rm OPD}}{\partial a}
&=
\chi_t d_t\varrho_t
\left[\mathbf1\{x_t\in\mathcal A\}-s\right],
\label{equ:app22}
\\
-\frac{\partial S_t^{(\lambda_{\rm F})}}{\partial a}
&=
\lambda_{\rm F}g_t(\bar r-s)-G_t^{\rm OPD}(\mathcal A).
\label{equ:app23}
\end{align}
\end{tightEq}
Hence when \(g_t=1\) and \(\bar r-s\ge\gamma_t>0\), the added FKL component
alone contributes at least \(\lambda_{\rm F}\gamma_t\). The complete
surrogate inherits a proportional signal under the noncancellation condition
\begin{tightEq}
\begin{equation}
\label{equ:app24}
G_t^{\rm OPD}(\mathcal A)
\le
(1-\varkappa)\lambda_{\rm F}(\bar r-s),
\qquad\varkappa\in(0,1],
\end{equation}
\end{tightEq}
which yields
\(
-\partial S_t^{(\lambda_{\rm F})}/\partial a
\ge\varkappa\lambda_{\rm F}(\bar r-s)
\).
\end{lemma}

\begin{proof}
Differentiating the two divergences through the softmax gives
\eqref{equ:app20}. Under full teacher support
\(R\le\log(1/q_{\min})\) with
\(q_{\min}=\min_{v\in\mathcal V}q(v)>0\), and \(p_i|\log p_i|\to0\), which
gives the stated limits. A common branch shift satisfies
\(\partial\log p(x_t)/\partial a=\mathbf1\{x_t\in\mathcal A\}-p(\mathcal A)\); combining this
with \eqref{equ:app15} gives \eqref{equ:app22}, and the remaining
identities follow directly. Substituting \eqref{equ:app24} into
\eqref{equ:app23} gives the final bound.
\end{proof}

Spatial weighting multiplies both components of \eqref{equ:app23} by
the same nonnegative detached coefficient and therefore preserves their
within-position balance; Cor.~\ref{cor:app3} makes this precise.

%% file: sections/apps/app_e/app_e6.tex
\subsection{Spatial Geometry and Practical Approximation}
\label{app:E6}

\subsubsection{The spatial coefficient as a functional of the supervising law}

The main text defines Spatial Divergence against the practical teacher law
\(\widehat P_{{\rm tea},K}^{\mathcal B}\). For the approximation analysis we
need the same functional evaluated at an arbitrary supervising law, so we
write, for \(Q\in\mathcal P(\mathcal B)\) and \(b\in\mathcal B\),
\begin{tightEq}
\begin{equation}
\label{equ:app25}
\omega_Q(b)
\coloneqq
\mathcal D_{\rm spa}\!\left(\delta_b,Q\right)
=
\mathbb E_{\widetilde b\sim Q}
\!\left[d_{\rm J}(b,\widetilde b)\right]
\in[0,1].
\end{equation}
\end{tightEq}
This is a notational generalization of the main-text coefficient only: taking
\(Q=\widehat P_{{\rm tea},K}^{\mathcal B}(\cdot\mid\widetilde{\mathbf c}_{a_j})\)
and \(b=b_j\) recovers \(\widehat\omega_{j,K}\) exactly. Throughout this
subsection the search cutoffs \(V\) and \(M_{\rm c}\) are fixed and suppressed
from subscripts, as in \S\ref{sec:3.2}.

\begin{lemma}[Stability of the Spatial Coefficient]
\label{lem:app8}
For all \(P,Q\in\mathcal P(\mathcal B)\) and \(b,\widetilde b\in\mathcal B\),
\begin{tightEq}
\begin{align}
\left|\omega_Q(b)-\omega_Q(\widetilde b)\right|
&\le
d_{\rm J}(b,\widetilde b),
\label{equ:app26}
\\
\left|\omega_P(b)-\omega_Q(b)\right|
&\le
d_{\rm TV}(P,Q),
\label{equ:app27}
\end{align}
\end{tightEq}
where \(d_{\rm TV}(P,Q)\coloneqq\sup_A|P(A)-Q(A)|=\tfrac12\|P-Q\|_1\).
\end{lemma}

\begin{proof}
The Jaccard distance is a metric on positive-area measurable regions, so the
reverse triangle inequality gives
\(|d_{\rm J}(b,b')-d_{\rm J}(\widetilde b,b')|\le d_{\rm J}(b,\widetilde b)\);
taking expectation under \(Q\) proves \eqref{equ:app26}. For
\eqref{equ:app27}, note that \(P-Q\) has zero total mass, so for any constant
\(\lambda\),
\begin{tightEq}
\[
\omega_P(b)-\omega_Q(b)
=
\sum_{b'}(P-Q)(b')\left[d_{\rm J}(b,b')-\lambda\right].
\]
\end{tightEq}
Taking \(\lambda=\tfrac12\) and using \(d_{\rm J}(b,\cdot)\in[0,1]\), hence
\(\left|d_{\rm J}(b,\cdot)-\tfrac12\right|\le\tfrac12\), gives
\(\left|\omega_P(b)-\omega_Q(b)\right|\le\tfrac12\|P-Q\|_1=d_{\rm TV}(P,Q)\).
\end{proof}

The two bounds play distinct roles: \eqref{equ:app26} says the
coefficient cannot jump between geometrically close proposals, and
\eqref{equ:app27} converts any error in the supervising law into an error
of at most the same size in the coefficient MixOPD applies.

\subsubsection{Teacher-forced constrained search and its approximation error}

Write \(P_{\rm tea}^{\mathcal B}\) for the ideal autoregressive teacher box
law, that is, the law \(P_u^{\mathcal B}(\cdot\mid\widetilde{\mathbf c}_{a_j},
\mathsf G_{\mathbf c})\) of Def.~\ref{def:app1} taken at \(u=\mathrm{tea}\).
Fix a well-formed realized span with
coordinate lengths \(\{\ell_{j,h}\}_{h=1}^{4}\) and digit positions
\(\{t_{j,h,r}\}\). The teacher-forcing pass provides
\begin{tightEq}
\[
q_{j,h,r}(v)
\coloneqq
\pi_{\rm tea}(v\mid\widetilde{\mathbf c}_{t_{j,h,r}}),
\qquad
\mathcal D_{j,h,r}
\coloneqq
\mathcal D_{\rm dig}\cap\operatorname{TopV}(q_{j,h,r},V),
\]
\end{tightEq}
where \(\mathcal D_{\rm dig}\) contains the ten single-digit tokens and
Top-\(V\) is taken over the full vocabulary. Holding the realized structural
tokens and coordinate lengths fixed, any box matching the template receives
the factorized score \(u_j(b)\) of \S\ref{sec:3.2}, namely
\begin{tightEq}
\begin{equation}
\label{equ:app28}
u_j(b)
=
\sum_{h=1}^{4}\sum_{r=1}^{\ell_{j,h}}
\log q_{j,h,r}\!\left(d_{h,r}(b)\right),
\end{equation}
\end{tightEq}
and the procedure of Appendix~\ref{app:B5} returns the retained candidate set
\(\mathcal B_{\rm tea}^{K}(\widetilde{\mathbf c}_{a_j})\subseteq\mathcal B\)
together with the normalized law
\(\widehat P_{{\rm tea},K}^{\mathcal B}\) of \Eqref{equ:2}. Two properties of
this construction matter below. First, it uses only cached realized-prefix
teacher laws and never rescores a candidate on its own prefix, so for the
realized box itself
\begin{tightEq}
\[
u_j(b_j)
=
\log P_{\rm tea}^{\mathcal I}(\tau(b_j)\mid\widetilde{\mathbf c}),
\]
\end{tightEq}
whereas for an alternative candidate the later factors remain conditioned on
the realized student prefixes. Second, the practical law therefore need not
equal the population law conditioned on the retained set. We quantify both
effects with
\begin{tightEq}
\[
\alpha_j
\coloneqq
P_{\rm tea}^{\mathcal B}
\!\left(\mathcal B_{\rm tea}^{K}(\widetilde{\mathbf c}_{a_j})\right),
\qquad
\zeta_j
\coloneqq
d_{\rm TV}
\!\left(
\widehat P_{{\rm tea},K}^{\mathcal B},\,
P_{\rm tea}^{\mathcal B}
\!\left(\cdot\mid\mathcal B_{\rm tea}^{K}
(\widetilde{\mathbf c}_{a_j})\right)
\right),
\]
\end{tightEq}
the retained population mass and the frozen-context factorization gap;
\(\zeta_j\) need not be small.

\begin{lemma}[Finite-Candidate Approximation]
\label{lem:app9}
On a successful search with \(\alpha_j>0\),
\begin{tightEq}
\begin{align}
\sigma_j
\coloneqq
d_{\rm TV}
\!\left(
\widehat P_{{\rm tea},K}^{\mathcal B},\,
P_{\rm tea}^{\mathcal B}
\right)
&\le
\min\{1,\,1-\alpha_j+\zeta_j\},
\label{equ:app29}
\\
\left|
\widehat\omega_{j,K}
-
\omega_{P_{\rm tea}^{\mathcal B}}(b_j)
\right|
&\le
\sigma_j .
\label{equ:app30}
\end{align}
\end{tightEq}
Under Assump.~\ref{ass:app4}, the off-core mass of the practical law,
\(
\widehat\nu_j
\coloneqq
\widehat P_{{\rm tea},K}^{\mathcal B}
\!\left(\mathcal B_{\rm core}(\mathbf c)^{c}\right)
\),
satisfies
\begin{tightEq}
\begin{equation}
\label{equ:app31}
\widehat\nu_j
\le
\min
\left\{
1,\;
\nu_{\mathbf c}+\sigma_j,\;
\frac{\nu_{\mathbf c}}{\alpha_j}+\zeta_j
\right\}.
\end{equation}
\end{tightEq}
\end{lemma}

\begin{proof}
Write \(A=\mathcal B_{\rm tea}^{K}(\widetilde{\mathbf c}_{a_j})\) and
\(\widehat P=\widehat P_{{\rm tea},K}^{\mathcal B}\). Since the conditional
law is \(P_{\rm tea}^{\mathcal B}(b)\mathbf1\{b\in A\}/\alpha_j\), summing the
positive and negative parts of its difference with
\(P_{\rm tea}^{\mathcal B}\) gives total variation \(1-\alpha_j\); the
triangle inequality proves \eqref{equ:app29}, and
Lem.~\ref{lem:app8} gives \eqref{equ:app30}. For the
contamination bound, total variation transfers event probabilities, so
\(\widehat P(\mathcal B_{\rm core}^{c})\le\nu_{\mathbf c}+\sigma_j\); and since
\(
P_{\rm tea}^{\mathcal B}(\cdot\mid A)(\mathcal B_{\rm core}^{c})
=P_{\rm tea}^{\mathcal B}(A\cap\mathcal B_{\rm core}^{c})/\alpha_j
\le\nu_{\mathbf c}/\alpha_j
\),
adding the factorization-gap error \(\zeta_j\) proves
\eqref{equ:app31}.
\end{proof}

\begin{remark}[Candidate-set controls and approximation quality]
\label{rem:app6}
The integers \(V,M_{\rm c},K\) determine the candidate set: \(V\) controls the
full-vocabulary shortlist before digit filtering, \(M_{\rm c}\) caps each
partial coordinate-value list after every digit extension, and \(K\) sets the
cutoff for both axis-pair stages and the final merge. Approximation quality
is governed jointly by retained mass \(\alpha_j\), candidate validity
\(\nu_{\mathbf c}\), and the factorization gap \(\zeta_j\), and because the
candidate sets are not nested in \(V,M_{\rm c},K\), enlarging a cutoff moves
these three quantities in different directions. This is the mechanism behind
the nonmonotone ablation in Table~\ref{tab:3}. Note also that a small
\(\alpha_j\) is not by itself harmful: if \(\nu_{\mathbf c}=0\) and
\(\zeta_j=0\) then \(\widehat\nu_j=0\) regardless of \(\alpha_j\), so truncation can
shift the population expectation while fully preserving valid--invalid
selectivity. More generally the retained-mass certificate is informative when
\(\nu_{\mathbf c}/\alpha_j+\zeta_j<1\), which at \(\zeta_j=0\) reduces to
\(\alpha_j>\nu_{\mathbf c}\).
\end{remark}

\subsubsection{Robust selectivity}

The next lemma is the quantitative core of the guarantee: it bounds the
coefficient from above on valid proposals and from below on separated invalid
ones, allowing the supervising law to be contaminated by an \(\widehat\nu\) fraction
of off-core mass.

\begin{lemma}[Robust Spatial Selectivity]
\label{lem:app10}
Let \(Q\in\mathcal P(\mathcal B)\) satisfy
\begin{tightEq}
\[
Q\!\left(\mathcal B_{\rm core}(\mathbf c)\right)\ge1-\widehat\nu,
\qquad
\varnothing\ne\mathcal B_{\rm core}(\mathbf c)
\subseteq\mathcal B_{\rm val}(\mathbf c),
\qquad
\sup_{\substack{
b\in\mathcal B_{\rm val}(\mathbf c)\\
\widetilde b\in\mathcal B_{\rm core}(\mathbf c)
}}
d_{\rm J}(b,\widetilde b)
\le\varepsilon_{\rm core},
\]
\end{tightEq}
for \(\widehat\nu,\varepsilon_{\rm core}\in[0,1]\), fix \(\Delta\in[0,1]\), and set
\begin{tightEq}
\begin{equation}
\label{equ:app32}
\varepsilon_{\rm eff}
\coloneqq
(1-\widehat\nu)\varepsilon_{\rm core}+\widehat\nu,
\qquad
\Delta_{\rm eff}
\coloneqq
(1-\widehat\nu)\Delta .
\end{equation}
\end{tightEq}
Then \(\omega_{Q}(b)\le\varepsilon_{\rm eff}\) for every
\(b\in\mathcal B_{\rm val}(\mathbf c)\), and
\(\omega_{Q}(b)\ge\Delta_{\rm eff}\) for every
\(b\in\mathcal B_{\rm inv}(\mathbf c)\) with
\(d_{\rm val}(b)\ge\Delta\).
\end{lemma}

\begin{proof}
For \(b\in\mathcal B_{\rm val}(\mathbf c)\), split the expectation over
\(\mathcal B_{\rm core}(\mathbf c)\) and its complement and use
\(d_{\rm J}\le1\):
\begin{tightEq}
\[
\omega_{Q}(b)
\le
Q(\mathcal B_{\rm core})\varepsilon_{\rm core}
+
Q(\mathcal B_{\rm core}^{c})
=
\varepsilon_{\rm core}
+
Q(\mathcal B_{\rm core}^{c})(1-\varepsilon_{\rm core})
\le
(1-\widehat\nu)\varepsilon_{\rm core}+\widehat\nu .
\]
\end{tightEq}
If instead \(d_{\rm val}(b)\ge\Delta\), every core element is valid, so the
contribution from \(\mathcal B_{\rm core}(\mathbf c)\) alone gives
\(\omega_{Q}(b)\ge Q(\mathcal B_{\rm core})\Delta\ge
(1-\widehat\nu)\Delta\).
\end{proof}

By \eqref{equ:app32}, the clean valid-support condition of
\S\ref{sec:3.3} is the case \(\widehat\nu=0\) and
\(\varepsilon_{\rm core}=\varepsilon\), for which
\(\varepsilon_{\rm eff}=\varepsilon\) and \(\Delta_{\rm eff}=\Delta\).
Lem.~\ref{lem:app9} supplies the \(\widehat\nu=\widehat\nu_j\) needed to apply this
lemma to the practical law whenever the search succeeds.

%% file: sections/apps/app_e/app_e7.tex
\subsection{Unified Geometry-Selective Guarantee}
\label{app:E7}

We now state the implementation-level result. It applies to standard OPD and
EOPD with any sampled-log-ratio and PPO clipping, because it is proved
for \(S_j^{(\lambda_{\rm F})}\), not an analytic KL proxy.

\begin{theorem}[Implementation-Faithful Geometry-Selective Scaling]
\label{thm:app1}
Fix a rollout, a grounding context \(\mathbf c\), and a successful,
well-formed grounding span \(j\). Let its practical teacher box law
\(\widehat P_{{\rm tea},K}^{\mathcal B}\) satisfy the hypotheses of
Lem.~\ref{lem:app10} for a fixed \(\Delta\in[0,1]\), so that
\(\widehat\omega_{j,K}=\omega_{\widehat P_{{\rm tea},K}^{\mathcal B}}(b_j)\).
Let \(S_j^{(\lambda_{\rm F})}\) and \(\widetilde S_j^{(\lambda_{\rm F})}\) be
as in Def.~\ref{def:app3}, and let \(\widetilde G_j\) be the
calibrated counterpart of any selected local gradient
\(G_j=\nabla_\theta S_j^{(\lambda_{\rm F})}\), or of any
\(G_j\in\partial_{\rm C}S_j^{(\lambda_{\rm F})}\) at a PPO kink. Then
\begin{tightEq}
\[
\widetilde G_j
=
\widehat\omega_{j,K}G_j,
\qquad
\bigl|\widetilde S_j^{(\lambda_{\rm F})}\bigr|
=
\widehat\omega_{j,K}\bigl|S_j^{(\lambda_{\rm F})}\bigr|,
\qquad
\bigl\|\widetilde G_j\bigr\|
=
\widehat\omega_{j,K}\bigl\|G_j\bigr\| ,
\]
\end{tightEq}
and moreover:

\begin{enumerate}[leftmargin=*,label=(\roman*)]

\item \textbf{Valid-proposal suppression.}
If \(b_j\in\mathcal B_{\rm val}(\mathbf c)\), then
\begin{tightEq}
\begin{equation}
\label{equ:app33}
\bigl|\widetilde S_j^{(\lambda_{\rm F})}\bigr|
\le
\varepsilon_{\rm eff}
\bigl|S_j^{(\lambda_{\rm F})}\bigr|,
\qquad
\bigl\|\widetilde G_j\bigr\|
\le
\varepsilon_{\rm eff}
\bigl\|G_j\bigr\| .
\end{equation}
\end{tightEq}

\item \textbf{Separated-proposal signal retention.}
If \(b_j\in\mathcal B_{\rm inv}(\mathbf c)\) and
\(d_{\rm val}(b_j)\ge\Delta\), then
\begin{tightEq}
\begin{equation}
\label{equ:app34}
\bigl|\widetilde S_j^{(\lambda_{\rm F})}\bigr|
\ge
\Delta_{\rm eff}
\bigl|S_j^{(\lambda_{\rm F})}\bigr|,
\qquad
\bigl\|\widetilde G_j\bigr\|
\ge
\Delta_{\rm eff}
\bigl\|G_j\bigr\| .
\end{equation}
\end{tightEq}

\end{enumerate}
\end{theorem}

\begin{proof}
Under the semigradient convention \(\widehat\omega_{j,K}\) is a fixed
nonnegative scalar, so away from PPO kinks ordinary differentiation gives
\(\nabla_\theta\widetilde S_j^{(\lambda_{\rm F})}
=\widehat\omega_{j,K}\nabla_\theta S_j^{(\lambda_{\rm F})}\), and at a kink
positive homogeneity of the Clarke subdifferential gives the same identity;
the magnitude identities follow because \(\widehat\omega_{j,K}\ge0\). These
are \eqref{equ:app2}. Lem.~\ref{lem:app10} bounds
\(\widehat\omega_{j,K}\le\varepsilon_{\rm eff}\) for a valid proposal and
\(\widehat\omega_{j,K}\ge\Delta_{\rm eff}\) for an invalid proposal with
\(d_{\rm val}(b_j)\ge\Delta\); multiplying these coefficient bounds by the
exact magnitude identities proves (i) and (ii).
\end{proof}

\begin{remark}[Proposal-local reading]
\label{rem:app7}
For each realized span, the base surrogate determines the local update
direction while Spatial Divergence determines the retained magnitude through
\(\widehat\omega_{j,K}\). The bounds are pointwise in the span and hold
separately for the PPO-OPD and additive forward-KL components, since both are
multiplied by the same detached scalar. Because the bounds are pointwise and
the coefficient is nonnegative, they also hold after averaging over any
collection of successful spans that share the parameters
\(\widehat\nu,\varepsilon_{\rm core},\Delta\).
\end{remark}

\begin{remark}[When the two bounds separate]
\label{rem:app8}
Parts (i) and (ii) certify a strict magnitude gap between separated errors
and valid proposals exactly when
\begin{tightEq}
\[
\Delta_{\rm eff}>\varepsilon_{\rm eff}
\quad\Longleftrightarrow\quad
(1-\widehat\nu)(\Delta-\varepsilon_{\rm core})>\widehat\nu ,
\]
\end{tightEq}
which requires \(\widehat\nu<1\) and reduces, in the clean case \(\widehat\nu=0\), to the
main-text condition \(\Delta>\varepsilon\). If
\(\varepsilon_{\rm eff}=0\), the valid-proposal budget is eliminated outright.
\end{remark}

\begin{corollary}[Initial Unclipped Bridge to Dilution Pressure]
\label{cor:app2}
Under the conditions of Thm.~\ref{thm:app1}, Lem.~\ref{lem:app3}, and
Assumps.~\ref{ass:app2}--\ref{ass:app3}, suppose
\(b_j\in\mathcal B_{\rm val}(\mathbf c)\) and
\(M>p_0^{-1/(\delta-\beta)}\). With the auxiliary calibrated ratio
\(r_j^{\rm Mix}=\widehat\omega_{j,K}r_j^{\rm raw}\) of
\S\ref{app:A1},
\begin{tightEq}
\begin{equation}
\label{equ:app35}
0
\le
r_j^{\rm Mix}
\le
\varepsilon_{\rm eff}r_j^{\rm raw} .
\end{equation}
\end{tightEq}
If in addition \(\theta=\theta_{\rm old}\) and sampled-log-ratio clipping is
inactive at every \(t\in\mathcal I(b_j)\), then
\(
S_j^{(0)}(\theta_{\rm old})=r_j^{\rm raw}
\)
and
\(
\widetilde S_j^{(0)}(\theta_{\rm old})=r_j^{\rm Mix}
\).
\end{corollary}

\begin{proof}
Lem.~\ref{lem:app3} gives \(r_j^{\rm raw}>0\) under the stated
condition on \(M\), and robust valid-proposal selectivity gives
\(\widehat\omega_{j,K}\le\varepsilon_{\rm eff}\), which proves
\eqref{equ:app35}. Summing \eqref{equ:app17} over
\(\mathcal I(b_j)\) and applying \eqref{equ:app12} gives the two
identities. With clipping or after subsequent PPO updates, the exact
statements are instead those of Thm.~\ref{thm:app1}.
\end{proof}

\begin{corollary}[Geometry-Calibrated EOPD]
\label{cor:app3}
Under the conditions of Thm.~\ref{thm:app1}, let \(\lambda_{\rm F}>0\),
fix a gated position \(t\in\mathcal I(b_j)\) and a branch
\(\mathcal A_t\subseteq\mathcal S_t^L\) satisfying Assump.~\ref{ass:app5}, and write
\(s=p_t^\theta(\mathcal A_t)\), \(\bar r=\bar q_t^{\,L}(\mathcal A_t)\). Then the bounds of
Thm.~\ref{thm:app1} apply to the complete implemented additive surrogate
and separately to its OPD and FKL components. If furthermore
\(b_j\in\mathcal B_{\rm inv}(\mathbf c)\) and
\(d_{\rm val}(b_j)\ge\Delta\), then under a common logit shift \(a\) on
\(\mathcal A_t\):
\begin{enumerate}[leftmargin=*,label=(\roman*)]
\item the calibrated FKL component retains a recovery signal,
\begin{tightEq}
\begin{equation}
\label{equ:app36}
-\frac{\partial}{\partial a}
\left[
\operatorname{sg}(\widehat\omega_{j,K})\lambda_{\rm F}F_t
\right]
=
\widehat\omega_{j,K}\lambda_{\rm F}(\bar r-s)
\ge
\Delta_{\rm eff}\lambda_{\rm F}\gamma_t ;
\end{equation}
\end{tightEq}
\item under the noncancellation condition \eqref{equ:app24}, the
complete calibrated surrogate satisfies
\begin{tightEq}
\begin{equation}
\label{equ:app37}
-\frac{\partial}{\partial a}
\left[
\operatorname{sg}(\widehat\omega_{j,K})S_t^{(\lambda_{\rm F})}
\right]
\ge
\Delta_{\rm eff}\varkappa\lambda_{\rm F}\gamma_t ;
\end{equation}
\end{tightEq}
\item its value retains a diverging missing-mode barrier,
\begin{tightEq}
\begin{equation}
\label{equ:app38}
\operatorname{sg}(\widehat\omega_{j,K})S_t^{(\lambda_{\rm F})}
\ge
-(1+\epsilon_{\rm clip})C_A
+
\Delta_{\rm eff}\lambda_{\rm F}
\left[
\bar r\log\frac1s-h_2(\bar r)
\right]_+ ,
\end{equation}
\end{tightEq}
so any \(\Delta_{\rm eff}>0\) preserves the barrier of
Cor.~\ref{cor:app1}.
\end{enumerate}
\end{corollary}

\begin{proof}
The first claim applies Thm.~\ref{thm:app1} to the sum and either
component. Part (i) uses \eqref{equ:app21}, stop-gradient, and
\(\widehat\omega_{j,K}\ge\Delta_{\rm eff}\). Part (ii) combines
\eqref{equ:app23} and \eqref{equ:app24} with the same bound.
For part (iii),
\(\widehat\omega_{j,K}\ell_t^{\rm OPD}\ge-(1+\epsilon_{\rm clip})C_A\)
because \(\widehat\omega_{j,K}\in[0,1]\), while
\(F_t\ge[\bar r\log(1/s)-h_2(\bar r)]_+\) by \eqref{equ:app18}; apply
the spatial lower bound to the nonnegative FKL term.
\end{proof}

This is the sense in which EOPD and MixOPD compose: the FKL
component protects retained teacher-supported modes, the OPD
component carries serialization-sensitive supervision, and spatial
calibration scales both by the same coefficient, preserving their
within-span balance while suppressing magnitude on valid proposals and
retaining a controlled fraction on separated errors.

\begin{corollary}[Recovery of Theorem~\ref{thm:1}]
\label{cor:app4}
Take the clean valid-support setting of \S\ref{sec:3.3}:
\(\mathcal B_{\rm core}(\mathbf c)=\mathcal B_{\rm val}(\mathbf c)\) and
\(\widehat\nu=0\), with the valid set of Jaccard diameter at most \(\varepsilon\).
Then \(\varepsilon_{\rm eff}=\varepsilon\) and \(\Delta_{\rm eff}=\Delta\),
and Thm.~\ref{thm:app1} reduces verbatim to Thm.~\ref{thm:1}: the
implemented coordinate-position surrogate magnitude and local subgradient
norm are scaled by at most \(\varepsilon\) on a valid proposal and at least
\(\Delta\) on a \(\Delta\)-separated invalid one. If in addition
Assumps.~\ref{ass:app2}--\ref{ass:app3} hold with \(\beta=0\),
\(M>p_0^{-1/\delta}\), \(\theta=\theta_{\rm old}\), and sampled-log-ratio
clipping is inactive on \(\mathcal I(b_j)\), then by
Cor.~\ref{cor:app2} the same bound suppresses the positive raw dilution
ratio of Lem.~\ref{lem:1} in the implemented span surrogate.
\end{corollary}

\begin{proof}
Substitute \(\widehat\nu=0\), \(\varepsilon_{\rm core}=\varepsilon\) into
\eqref{equ:app32} and apply Thm.~\ref{thm:app1}; the last claim is
Cor.~\ref{cor:app2}.
\end{proof}

%% file: table/tab_app10.tex
\begingroup
  \small
  \renewcommand{\arraystretch}{1.30}
  \setlength{\tabcolsep}{5pt}
  \setlength{\LTleft}{0pt}
  \setlength{\LTright}{0pt}
  \setlength{\LTcapwidth}{0.97\textwidth}

  \begin{longtable}{
      @{}
      >{\raggedright\arraybackslash}p{0.32\textwidth}
      >{\raggedright\arraybackslash}p{0.65\textwidth}
      @{}
    }
    \label{tab:app10}\\
    \toprule
    \textbf{Notation} & \textbf{Definition} \\
    \midrule
    \endfirsthead

    \multicolumn{2}{c}{\tablename~\thetable\ (continued)}\\
    \toprule
    \textbf{Notation} & \textbf{Definition} \\
    \midrule
    \endhead

    \midrule
    \multicolumn{2}{r}{\emph{Continued on next page}}\\
    \endfoot

    \bottomrule
    \endlastfoot

    \multicolumn{2}{@{}l}{
      \textbf{Rollouts, policies, and contexts}
    }\\[-0.2ex]
    \addlinespace[0.3ex]

    \(\mathcal Q,\mathbf q\)
    &
    Training-query distribution and a sampled image--text query.
    \\

    \(\mathbf x=(x_1,\ldots,x_T),\ x_{<t}\)
    &
    Student rollout of length \(T\) and the prefix before position \(t\).
    \\

    \(\pi_\theta,\pi_{\theta_{\rm old}},\pi_{\rm tea}\)
    &
    Live student, detached rollout policy, and fixed privileged teacher.
    \\

    \(\mathbf c_t,\widetilde{\mathbf c}_t\)
    &
    Student context and privileged teacher context (\S\ref{app:B1}).
    \\

    \(\mathcal V\)
    &
    Shared token vocabulary.
    \\

    \(p_t^{\rm old},p_t^\theta,q_t\)
    &
    Rollout-policy, live-student, and teacher next-token laws at \(t\).
    \\

    \(\mathcal M,m_t\)
    &
    Policy-update minibatch and valid-response-token mask.
    \\

    \(\operatorname{sg},\mathbf 1,\operatorname{clip}\)
    &
    Stop-gradient, indicator, and interval-clipping operators.
    \\

    \(\mathcal P(\mathcal X),\ f_{\#}P\)
    &
    Probability laws on \(\mathcal X\) and the pushforward of \(P\) through \(f\).
    \\

    \addlinespace[0.7ex]
    \multicolumn{2}{@{}l}{
      \textbf{Grounding spans and box-level laws}
    }\\[-0.2ex]
    \addlinespace[0.3ex]

    \(\mathcal B\)
    &
    Canonical quantized boxes in the normalized image plane.
    \\

    \(b_j,\mathcal T(b),\tau(b)\)
    &
    Realized box of span \(j\), the serialized span of a box, and its coordinate-token trace, which excludes structural tokens.
    \\

    \(a_j,\mathcal I(b_j),J,\mathcal J_{\rm suc}\)
    &
    Opening-tag index of span \(j\), the positions of \(\tau(b_j)\) in \(\mathbf x\), the number of well-formed spans, and those whose search succeeds.
    \\

    \(g_{\mathbf c}(y_{<\ell}),K_{u,\ell}^{\mathbf c}\)
    &
    Grammar completion of a partial trace and the decision kernel it induces for \(\pi_u\).
    \\

    \(\mathcal Y_{\mathbf c},L_{\mathbf c},\mathsf P_u^{\mathbf c}\)
    &
    Raw stopped-trace space, padded stopping depth, and the raw coordinate-decision law of \(\pi_u\).
    \\

    \(\phi_{\mathbf c},\Omega_{\mathbf c},\bot\)
    &
    Canonical parser, parsed outcome space, and the absorbing malformed outcome.
    \\

    \(P_u^{\mathcal I}\)
    &
    Parsed coordinate-decision law of Def.~\ref{def:2}.
    \\

    \(\mathsf G_{\mathbf c},P_u^{\mathcal B}\)
    &
    Event that a raw trace is well formed, and \(P_u^{\mathcal I}\) conditioned on it.
    \\

    \(\mathsf P,\mathsf Q,\ P^{\mathcal I},Q^{\mathcal I}\)
    &
    Generic raw-trace and parsed coordinate-decision laws used in the decomposition results; policy subscripts are suppressed.
    \\

    \addlinespace[0.7ex]
    \multicolumn{2}{@{}l}{
      \textbf{Evidence classes, geometry, and information quantities}
    }\\[-0.2ex]
    \addlinespace[0.3ex]

    \(e(\mathbf c),\mathcal B_{\rm val}(\mathbf c),\mathcal B_{\rm inv}(\mathbf c)\)
    &
    Targeted visual evidence, the boxes that ground it, and its complement.
    \\

    \(\kappa_{\mathbf c},\mathcal Z(\mathbf c),z,\nev\)
    &
    Evidence map of Def.~\ref{def:3}, its two-point quotient space, a generic outcome in that space, and the failure outcome.
    \\

    \(P_u^{\mathcal Z}\)
    &
    Evidence-level pushforward of \(P_u^{\mathcal I}\).
    \\

    \(d_{\rm J},d_{\rm TV}\)
    &
    Jaccard distance \(d_{\rm J}=1-\operatorname{IoU}\), and total variation.
    \\

    \(\varepsilon,d_{\rm val}(b),\Delta\)
    &
    Jaccard diameter of \(\mathcal B_{\rm val}(\mathbf c)\), the distance from \(b\) to that set, and the separation level of an error.
    \\

    \(D_{\rm KL},\mathcal D_{\rm RKL},\mathcal D_{\rm FKL}\)
    &
    KL divergence and its two orientations, fixed in Def.~\ref{def:1}.
    \\

    \(H(P),\operatorname{kl}(a\|b),h_2(a),[\,\cdot\,]_+\)
    &
    Shannon entropy, Bernoulli KL, binary entropy, and positive part.
    \\

    \addlinespace[0.7ex]
    \multicolumn{2}{@{}l}{
      \textbf{Implemented OPD--EOPD objectives}
    }\\[-0.2ex]
    \addlinespace[0.3ex]

    \(A_t,\widehat A_t,C_A\)
    &
    Sampled teacher--rollout log ratio, its detached clipped form, and the clipping radius.
    \\

    \(\varrho_t(\theta),\epsilon_{\rm clip}\)
    &
    PPO probability ratio and PPO clipping radius.
    \\

    \(\ell_t^{\rm OPD}(\theta),d_t,\chi_t(\theta)\)
    &
    Implemented per-token OPD surrogate, the coefficient \(d_t=-\widehat A_t\), and the branch coefficient selected at a PPO kink.
    \\

    \(\mathcal S_t^L,Z_t^L,\bar q_t^{\,L},L\)
    &
    Teacher Top-\(L\) token set, its retained mass, the renormalized target on it, and the truncation level (not the box cutoff \(K\)).
    \\

    \(\eta_H,g_t\)
    &
    Teacher-entropy threshold and the detached gate it induces.
    \\

    \(F_t(\theta),\lambda_{\rm F}\)
    &
    Implemented truncated forward-KL term and its nonnegative weight.
    \\

    \(S_t^{(\lambda_{\rm F})}(\theta)\)
    &
    Implemented local surrogate; \(\lambda_{\rm F}\!=\!0\) gives OPD, \(\lambda_{\rm F}\!>\!0\) gives EOPD.
    \\

    \(S_j^{(\lambda_{\rm F})},\widetilde S_j^{(\lambda_{\rm F})}\)
    &
    Coordinate-span surrogate \(\sum_{t\in\mathcal I(b_j)}S_t^{(\lambda_{\rm F})}\) and its calibrated counterpart.
    \\

    \(G_j,\widetilde G_j\)
    &
    Selected base and calibrated local (sub)gradients of the span surrogate.
    \\

    \(w_t\)
    &
    Detached token weight: \(\widehat\omega_{j,K}\) inside a searched span and \(1\) elsewhere.
    \\

    \(\mathcal L_{\rm OPD},\mathcal L_{\rm MixOPD}^{(\lambda_{\rm F})}\)
    &
    Token-averaged standard OPD and spatially calibrated objectives.
    \\

    \addlinespace[0.7ex]
    \multicolumn{2}{@{}l}{
      \textbf{Teacher-forced constrained search and Spatial Divergence}
    }\\[-0.2ex]
    \addlinespace[0.3ex]

    \(P_{\rm tea}^{\mathcal B}\)
    &
    Ideal population teacher box law that \(\widehat P_{{\rm tea},K}^{\mathcal B}\) approximates.
    \\

    \(V,M_{\rm c},K,s_{\min}\)
    &
    Logit shortlist, position-wise partial-value cap, retained box cutoff, and minimum admissible side length.
    \\

    \(\mathcal D_{\rm dig},q_{j,h,r}\)
    &
    The ten digit tokens and the cached teacher law at digit \(r\) of coordinate \(h\).
    \\

    \(\ell_{j,h},t_{j,h,r}\)
    &
    Digit length of coordinate \(h\) and its digit positions in the rollout.
    \\

    \(u_j(b)\)
    &
    Factorized candidate score: cached digit-token log probabilities summed over the span template.
    \\

    \(\mathcal B_{\rm tea}^{K},\widehat P_{{\rm tea},K}^{\mathcal B}\)
    &
    Retained candidate boxes and the practical teacher box distribution.
    \\

    \(\mathcal D_{\rm spa},\delta_b,\omega_Q(b)\)
    &
    Spatial Divergence, the Dirac law at \(b\), and the coefficient \(\omega_Q(b)=\mathbb E_{\widetilde b\sim Q}[d_{\rm J}(b,\widetilde b)]\).
    \\

    \(\widehat\omega_{j,K}\)
    &
    Detached spatial coefficient applied to span \(j\), namely \(\omega_Q(b_j)\) at \(Q=\widehat P_{{\rm tea},K}^{\mathcal B}\); \(1\) when the search fails.
    \\

    \(\widehat b_j^{\rm MAP}\)
    &
    Highest-probability retained teacher proposal.
    \\

    \(r_j^{\rm raw},r_j^{\rm clip},r_j^{\rm Mix}\)
    &
    Unclipped, advantage-clipped, and calibrated coordinate log-density ratios of span \(j\) (\S\ref{app:A1}; Rem.~\ref{rem:app3}).
    \\

    \addlinespace[0.7ex]
    \multicolumn{2}{@{}l}{
      \textbf{Finite-search error and robust spatial selectivity}
    }\\[-0.2ex]
    \addlinespace[0.3ex]

    \(\alpha_j,\zeta_j,\sigma_j\)
    &
    Population teacher mass retained by the candidate set, the frozen-context factorization gap, and the resulting total-variation error.
    \\

    \(\mathcal B_{\rm core}(\mathbf c),\nu_{\mathbf c},\varepsilon_{\rm core}\)
    &
    High-mass valid box core, the population mass outside it, and the largest Jaccard distance from a valid box to the core. The main text is \(\nu_{\mathbf c}=0\).
    \\

    \(\widehat\nu_j,\widehat\nu\)
    &
    Practical-law mass outside the core and its assumed common bound.
    \\

    \(\varepsilon_{\rm eff},\Delta_{\rm eff}\)
    &
    Effective valid-proposal and separated-error factors; they reduce to \(\varepsilon\) and \(\Delta\) at \(\widehat\nu=0\).
    \\

    \addlinespace[0.7ex]
    \multicolumn{2}{@{}l}{
      \textbf{Valid-realization dilution and mode coverage}
    }\\[-0.2ex]
    \addlinespace[0.3ex]

    \(M,\{b_m\}_{m=1}^{M},\rho,\rho_{\min}\)
    &
    Number of valid coordinate realizations the teacher spreads mass over, those boxes, their total mass, and a lower bound on it.
    \\

    \(\Gamma,\delta\)
    &
    Imbalance factor and dilution exponent of Assump.~\ref{ass:1}, with \(1\le\Gamma\le M^{1-\delta}\).
    \\

    \(p_j,p_0,\beta\)
    &
    Rollout box-level mass of the realized proposal and its uniform floor \(p_j\ge p_0M^{-\beta}\); the main text is \(\beta=0\).
    \\

    \(\mathcal A_t,\gamma_t\)
    &
    Retained teacher-supported branch at a gated position and its under-coverage margin.
    \\

    \(\mathcal A,s,\bar r\)
    &
    Generic token branch and its masses under the student and truncated teacher laws.
    \\

    \(o,p_i,\bar q_i,a\)
    &
    Student logits and token probabilities; \(a\) is a common logit shift on a branch.
    \\

    \(G_t^{\rm OPD}(\mathcal A),\varkappa,q_{\min}\)
    &
    Sampled OPD derivative along the branch shift, the noncancellation fraction it may offset, and the minimum teacher probability.
    \\

  \end{longtable}
\endgroup%

%% file: sections/apps/app_f/app_f.tex
\clearpage
\section{Statements}
\label{app:F}

\subsection{Limitations and Future Work}
\label{app:F1}

Our theory is intentionally local. Lemma~\ref{lem:app3} diagnoses serialization-sensitive coordinate pressure before clipping, while Theorem~\ref{thm:app1} establishes geometry-selective scaling of the implemented local (sub)gradient for a fixed rollout. It does not characterize global training dynamics, and the finite-candidate analysis controls search and reweighting error conditional on candidate coverage, not coverage itself.
These expose a broader question: \emph{what should consider as the equivalent spans?} MixOPD uses Jaccard geometry as a tractable proxy, yet task-equivalent evidence may be spatially disjoint, while overlapping regions need not play the same functional role. Its scalar coefficient also determines how strongly OPD learns from a realization, rather than which geometric correction to make. A natural next step is to learn task-conditioned equivalence over richer evidence structures (\eg, masks, temporal trajectories, and 3D regions) and convert it into directional, structured credit assignment. This could move grounded distillation beyond exact token agreement and fixed spatial primitives while preserving dense supervision and inference-time simplicity.

\subsection{Broader Impacts}
\label{app:F2}

Our study of spatially calibrated on-policy distillation provides broader insights into the development of grounded multimodal reasoning systems. By using span-level spatial geometry to calibrate the magnitude of coordinate-level learning signals, MixOPD encourages LVLMs to expose task-relevant regions alongside their predictions, empirically improving fine-grained reasoning and making intermediate evidence directly inspectable without adding a teacher, search procedure, parameters, or model forward pass at inference. More broadly, this direction may inspire learning objectives that respect spatial equivalence rather than exact token realizations, advancing more interpretable and evidence-grounded models. Nevertheless, localized evidence does not guarantee causal faithfulness or factual correctness, and inherited data biases remain important considerations in deployment.

\subsection{AI Use Statement}
\label{app:F3}

Artificial Intelligence (AI) has become increasingly influential in scientific research, but we maintain that creativity, judgment, and responsibility remain fundamentally human. Accordingly, all core scientific contributions of this work, \eg, research ideas, methodological design, theoretical development, experimental design, analysis, interpretation, and conclusions, were conceived and developed by the authors. AI assistants were used only in an assistive role. Specifically, large language models (LLMs) were employed to refine the writing and presentation of the manuscript, including language polishing, sentence rephrasing, readability improvement, and grammar checking, and to assist in verifying the correctness and internal consistency of theoretical derivations. Coding agents were also used during implementation to assist with code debugging. These tools were not used to originate scientific ideas, formulate research claims, determine methodological choices, interpret experimental results, or draw scientific conclusions. All AI-assisted outputs were treated solely as suggestions and independently reviewed by at least two authors before incorporation. All scientific claims, theoretical arguments, experimental results, and final manuscript content underwent human verification, and the authors take full responsibility for the correctness and integrity of this work.